\documentclass[pdflatex,sn-nature]{sn-jnl}

\usepackage{graphicx}
\usepackage{multirow}
\usepackage{amsmath,amssymb,amsfonts}
\usepackage{booktabs}
\usepackage{array}
\usepackage{xcolor}
\usepackage{xurl}
\usepackage{fancyhdr}

\makeatletter
\fancypagestyle{manuscript}{%
  \fancyhf{}%
  \fancyhead[C]{\normalfont\fontsize{8}{10}\selectfont\s@title}%
  \fancyfoot[C]{\thepage}%
}
\let\ps@headings\ps@manuscript
\let\ps@titlepage\ps@manuscript
\let\ps@plain\ps@manuscript
\makeatother

\unnumbered

\begin{document}

\title{A Smartphone Photoplethysmography Foundation Model for Multidimensional Health Assessment}

\author*[1]{\fnm{Matt} \sur{Whitehill}}
\email{mwhitehill@preemptiveai.com}
\author[1]{\fnm{Ryan} \sur{Young}}
\author[1]{\fnm{Michael} \sur{Fagundo}}
\author[1]{\fnm{Sarah} \sur{Melby}}
\author[1]{\fnm{Eric} \sur{Chen}}
\author[1]{\fnm{Yash} \sur{Mishra}}
\author[1]{\fnm{Anthony} \sur{Todd}}
\author[2]{\fnm{Parisa} \sur{Farahani}}
\author[2]{\fnm{Valerie} \sur{Renard}}
\author[2]{\fnm{Lana} \sur{Wahid}}
\author[1]{\fnm{Jamien} \sur{McCullum}}
\author[1]{\fnm{Leon} \sur{Gatys}}

\affil[1]{\orgname{PreemptiveAI, Inc. (formerly Measure Labs)}, \orgaddress{\city{Seattle}, \state{Washington}, \country{USA}}}
\affil[2]{\orgname{Duke University}, \orgaddress{\city{Durham}, \state{North Carolina}, \country{USA}}}

\abstract{
Photoplethysmography (PPG) foundation models have shown that a single physiological signal can encode broad health information. However, their pretraining has relied on wearable or clinical sensors. Here we present, to our knowledge, the first foundation model of smartphone camera PPG, pretrained on 539,372 measurements from 57,740 individuals. A single representation predicted 40 health outcomes spanning medical conditions, treatments, lifestyle and demographics. For six core cardiometabolic and kidney conditions, it outperformed a model of age, sex and body mass index and existing PPG foundation models, with a mean area under the receiver operating characteristic curve (AUROC) of 0.768 (95\% CI, 0.754, 0.781) in held-out participants and 0.750 (0.711, 0.788) across the five available conditions in an independent test set excluded from model development. Discrimination was similar across skin tones (mean AUROC 0.764 for Fitzpatrick types 5--6 versus 0.776 for types 1--2) and smartphone platforms (0.717 on Android versus 0.696 on iOS after adjustment for population differences). Among participants without a hypertension diagnosis, PPG detected 56\% of those with elevated blood pressure at 89\% specificity, compared with 9\% for demographics at 96\% specificity. These results support smartphone cameras as a scalable tool for broad health assessment.
}

\maketitle

\section{Introduction}\label{sec:introduction}

Photoplethysmography (PPG), the optical measurement of blood-volume changes in peripheral tissue, is one of the most widely recorded physiological signals and is found in pulse oximeters, smartwatches and fitness trackers. Although conventionally used to measure pulse rate, oxygen saturation and cardiac rhythm, the PPG waveform reflects interactions among cardiac function, arterial stiffness, vascular resistance and autonomic regulation, and has been associated with aging and cardiovascular disease \cite{allen2007photoplethysmography,charlton2022wearable}. The signal therefore carries information about many aspects of health beyond the vital signs it is typically used to measure. Extracting this information has typically required a separate model for each outcome, each trained on a labeled dataset that is costly to assemble, limiting the range of outcomes that can be addressed.

Foundation models address this limitation by learning general-purpose representations from large unlabeled datasets, which can then be applied to many outcomes with little labeled data \cite{erturk2025beyond}. Models pretrained on Apple Watch PPG and electrocardiography predict diverse medical conditions, medication use and demographic characteristics, while wearable and fingertip PPG models capture biological aging and cardiovascular risk \cite{abbaspourazad2024large,miller2025wearable,nie2025age}. Open models, including PaPaGei, Pulse-PPG and AnyPPG, and longitudinal or multimodal models such as WavesFM, PulseOx-FM and an ECG--PPG cardiac model pretrained on 1.7 million individuals, support prediction across diverse physiological and health outcomes \cite{pillai2025papagei,saha2025pulse,nie2026anyppg,cao2026wavesfm,kohn2026pulseox,gu2026cardiac}. For individual conditions, smartwatch PPG has also been prospectively validated for calibration-free hypertension detection \cite{diachille2026opportunistically}. These models establish that a single physiological representation encodes broad health information and can be reused across many predictions, but their pretraining has relied on dedicated wearable or clinical sensors.

Smartphones could remove this constraint. By the end of 2025, 4.8 billion people worldwide (59\% of the global population) used mobile internet \cite{gsma2026connectivity}, roughly ten times the nearly 500 million active users of wrist-worn wearables estimated in 2025 \cite{omdia2025wearables}. With the fingertip placed over the rear camera and illuminated by the flash, pulsatile changes in tissue blood volume modulate the light returned to the camera, yielding a PPG signal without any additional hardware. Smartphone camera-based heart rate measurement has been prospectively validated, with a mean absolute percentage error of 1.6\% across a diverse study population \cite{bae2022prospective}, and facial video captured during everyday smartphone use supports passive measurement of heart rate and resting heart rate \cite{liao2026passive}. Beyond vital signs, smartphone PPG can detect atrial fibrillation \cite{mcmanus2016pulse,chan2016diagnostic,proesmans2019mobile,brasier2019detection,osullivan2020accuracy}, estimate vascular age \cite{dallolio2020vascular} and, with per-user cuff calibration, estimate blood pressure \cite{schoettker2020blood}. A deep-learning model developed from smartphone-derived vascular recordings in 53,870 participants detected prevalent diabetes with an AUROC of 0.766 in its primary held-out evaluation \cite{avram2020digital}.

Each of these smartphone applications, however, relied on a model developed for a single task. To our knowledge, no foundation model has been pretrained on smartphone PPG. AnyPPG, which supports phenome-wide disease prediction from clinical PPG, has been evaluated on the small public BUT PPG smartphone dataset \cite{nie2026anyppg}. Whether a single representation learned from smartphone recordings encodes the breadth of health information demonstrated with wearable and clinical sensors therefore remains unknown. Smartphone acquisition introduces additional challenges: recordings are brief and actively initiated, and they are acquired across heterogeneous camera hardware, illumination conditions and sampling rates. Skin-tone effects on PPG accuracy have been investigated directly in wearable optical heart-rate sensors across Fitzpatrick types \cite{bent2020investigating} and in smartphone-camera heart-rate validation across skin-tone groups \cite{bae2022prospective}. Such a representation must therefore also be shown to add information beyond readily available characteristics such as age, sex and body mass index (BMI), to retain discrimination across skin tones and smartphone platforms, and to generalize to populations outside model development.

Here, we present, to our knowledge, the first foundation model of smartphone PPG, pretrained without medical-condition labels on 539,372 measurements from 57,740 individuals, within a dataset recorded on 899 smartphone models from 76 manufacturers. A single frozen representation predicted 40 health-related outcomes. Across six core cardiometabolic and kidney conditions, PPG alone achieved a mean AUROC of 0.768, exceeding a demographics-only model by 0.060 (95\% CI, 0.047, 0.074) and two existing PPG foundation models \cite{pillai2025papagei,saha2025pulse}. In an independent test set excluded from model development, mean AUROC was 0.750, and adding PPG to age, sex and BMI improved mean AUROC in both evaluation sets (by 0.081 and 0.087). Discrimination was similar for darker and lighter skin (0.764 versus 0.776) and for Android and iOS after adjustment for population differences (0.717 versus 0.696). Among participants without a hypertension diagnosis, PPG detected 25 of 45 with elevated blood pressure versus 4 of 45 for Demographics at validation-selected cutoffs (specificity, 89.1\% versus 96.2\%). These findings demonstrate the potential of smartphones as a platform for PPG foundation models.

\section{Results}\label{sec:results}

\subsection{Study overview and smartphone PPG foundation model}\label{sec:study-overview}

\begin{figure}[!htb]
\centering
\includegraphics[width=\textwidth]{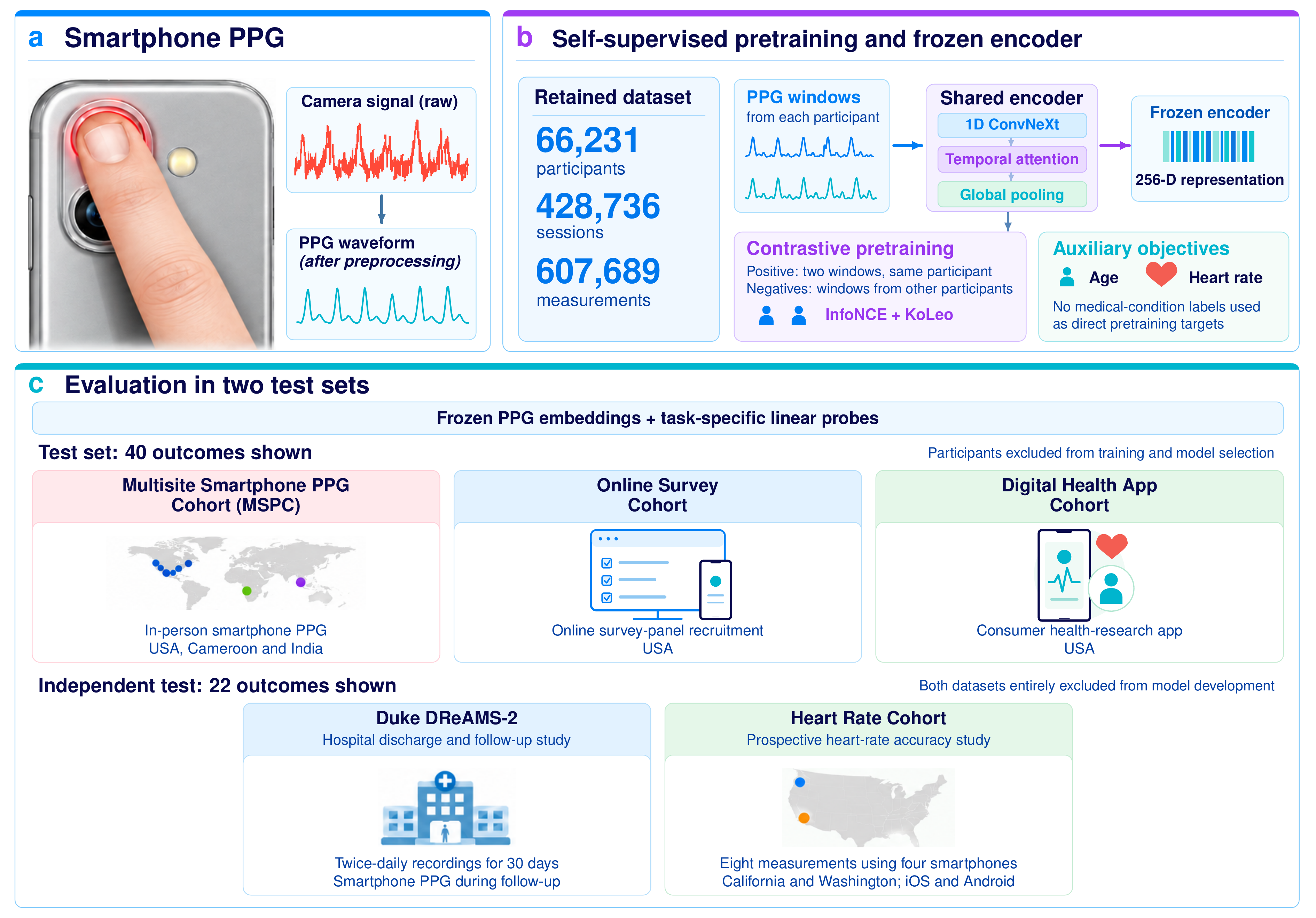}
\caption{Smartphone PPG acquisition, model development, and evaluation.
a, Fingertip PPG acquisition and preprocessing; waveform traces are illustrative.
b, Self-supervised pretraining and frozen encoder. Model development includes training and internal validation; dataset totals combine the retained training, validation, test and independent test data after cohort-specific eligibility filtering, as in Supplementary Table~S2.
c, The test set combines the Multisite Smartphone PPG Cohort (MSPC), Online Survey Cohort and Digital Health App Cohort; the independent test combines Duke DReAMS-2 and the Heart Rate Cohort, both excluded from model development. PPG: photoplethysmography.}
\label{fig:study-overview}
\end{figure}

We developed a smartphone-camera PPG foundation model pretrained without medical-condition labels and used its frozen representations to predict 40 health-related outcomes (Fig.~\ref{fig:study-overview}). For the present analysis, a session refers to a single acquisition episode, a measurement to a stored waveform segment within that episode, and a window to an excerpt provided to the neural network. Measurements lasted 20 seconds in the Multisite Smartphone PPG Cohort (MSPC) and 30 seconds in the other datasets. After cohort-specific eligibility filtering, the full study dataset from seven sources comprised 66,231 participants, 428,736 acquisition sessions and 607,689 measurements recorded on 899 smartphone models from 76 manufacturers (Supplementary Tables~S1 and S2). Participants were assigned to training (57,740), validation (3,954), test (4,265) and independent test (272) sets (Supplementary Fig.~S1). Pretraining used 539,372 measurements from the training participants. The test set combined MSPC, the Online Survey Cohort and the Digital Health App Cohort. The independent test combined Duke DReAMS-2 and the Heart Rate Cohort, both of which were entirely excluded from model development. The same frozen encoder and fitted predictors were applied to both evaluation sets without refitting. Outcome-specific sample sizes varied with label availability (Supplementary Table~S5).

Participant characteristics are summarized in Table~\ref{tab:participant-characteristics} and detailed in Supplementary Table~S3. Compared with the test set, the independent test population was older (median age, 45.5 versus 38.0 years) and had a higher prevalence of each of the five available core conditions, whereas median BMI was similar (27.2 versus 27.4\,kg/m$^2$). Smartphone hardware by operating system and participant counts by manufacturer are summarized in Supplementary Table~S4 and Supplementary Fig.~S2.

\begin{table}[!htb]
\caption{Participant characteristics by dataset split.}\label{tab:participant-characteristics}
\centering\fontsize{9}{11}\selectfont
\setlength{\tabcolsep}{2pt}
\renewcommand{\arraystretch}{1.0}
\begin{tabular*}{\linewidth}{@{\extracolsep{\fill}}>{\raggedright\arraybackslash}p{42mm}*{4}{>{\centering\arraybackslash}p{\dimexpr(\linewidth-42mm-8\tabcolsep)/4\relax}}@{}}
\toprule
\textbf{Characteristic} & \shortstack{\textbf{Training}\\$N=57{,}740$} & \shortstack{\textbf{Validation}\\$N=3{,}954$} & \shortstack{\textbf{Test set}\\$N=4{,}265$} & \shortstack{\textbf{Independent}\\\textbf{test}\\$N=272$} \\
\midrule
\raisebox{4pt}{Age, years} & \shortstack{37.0\\{[28.0--48.0]}} & \shortstack{38.0\\{[28.0--51.0]}} & \shortstack{38.0\\{[28.0--52.0]}} & \shortstack{45.5\\{[33.0--59.0]}} \\
\addlinespace[2pt]
\raisebox{4pt}{BMI, kg/m$^2$} & \shortstack{26.6\\{[22.8--32.2]}} & \shortstack{27.3\\{[23.3--32.6]}} & \shortstack{27.4\\{[23.2--32.7]}} & \shortstack{27.2\\{[23.7--33.6]}} \\
\addlinespace[2pt]
\multicolumn{5}{@{}l}{\textbf{Sex, $n$ (\%)}} \\
\quad Female & 32,632 (59.0\%) & 2,414 (61.1\%) & 2,645 (62.0\%) & 138 (50.7\%) \\
\quad Male & 22,667 (41.0\%) & 1,540 (38.9\%) & 1,620 (38.0\%) & 134 (49.3\%) \\
\addlinespace[2pt]
\multicolumn{5}{@{}l}{\textbf{Core conditions, positive (\%)}} \\
\quad Hypertension & 26.2\% & 28.5\% & 27.8\% & 38.2\% \\
\quad Diabetes & 10.3\% & 10.0\% & 10.2\% & 23.9\% \\
\quad Heart disease & 5.1\% & 4.8\% & 5.4\% & 21.0\% \\
\quad High cholesterol & 17.4\% & 18.0\% & 18.3\% & 28.0\% \\
\quad Kidney disease & 3.0\% & 2.9\% & 2.8\% & 12.1\% \\
\quad High BP status & 32.0\% & 29.9\% & 27.4\% & --- \\
\addlinespace[2pt]
\multicolumn{5}{@{}l}{\textbf{Recording exposure, median [IQR]}} \\
\raisebox{4pt}{\quad\shortstack[l]{Sessions per\\participant}} & \shortstack{1.0\\{[1.0--1.0]}} & \shortstack{1.0\\{[1.0--2.0]}} & \shortstack{1.0\\{[1.0--2.0]}} & \shortstack{8.0\\{[5.0--17.0]}} \\
\addlinespace[2pt]
\raisebox{4pt}{\quad\shortstack[l]{Measurements per\\participant}} & \shortstack{1.0\\{[1.0--2.0]}} & \shortstack{1.0\\{[1.0--3.0]}} & \shortstack{1.0\\{[1.0--6.0]}} & \shortstack{8.0\\{[5.0--17.0]}} \\
\addlinespace[2pt]
\bottomrule
\end{tabular*}
\par\smallskip
\begin{minipage}{\linewidth}
\fontsize{8}{9.5}\selectfont
Continuous summaries are median [IQR] (25th--75th percentiles). BMI: body mass index; BP: blood pressure; IQR: interquartile range. Characteristics describe retained participants after cohort-specific eligibility filtering (Supplementary Fig.~S1). Training required a usable training pair; signal-quality filtering was applied to validation and test populations. Percentages use participants with available data. Test-set and independent-test condition counts use the evaluated outcome labels. Dashes indicate unavailable data.
Detailed denominators are provided in Supplementary Table~S3.
\end{minipage}
\end{table}

\subsection{Smartphone PPG predicts diverse health outcomes beyond demographics}\label{sec:phenotype-prediction}

\begin{figure}[htb]
\centering
\includegraphics[width=\textwidth]{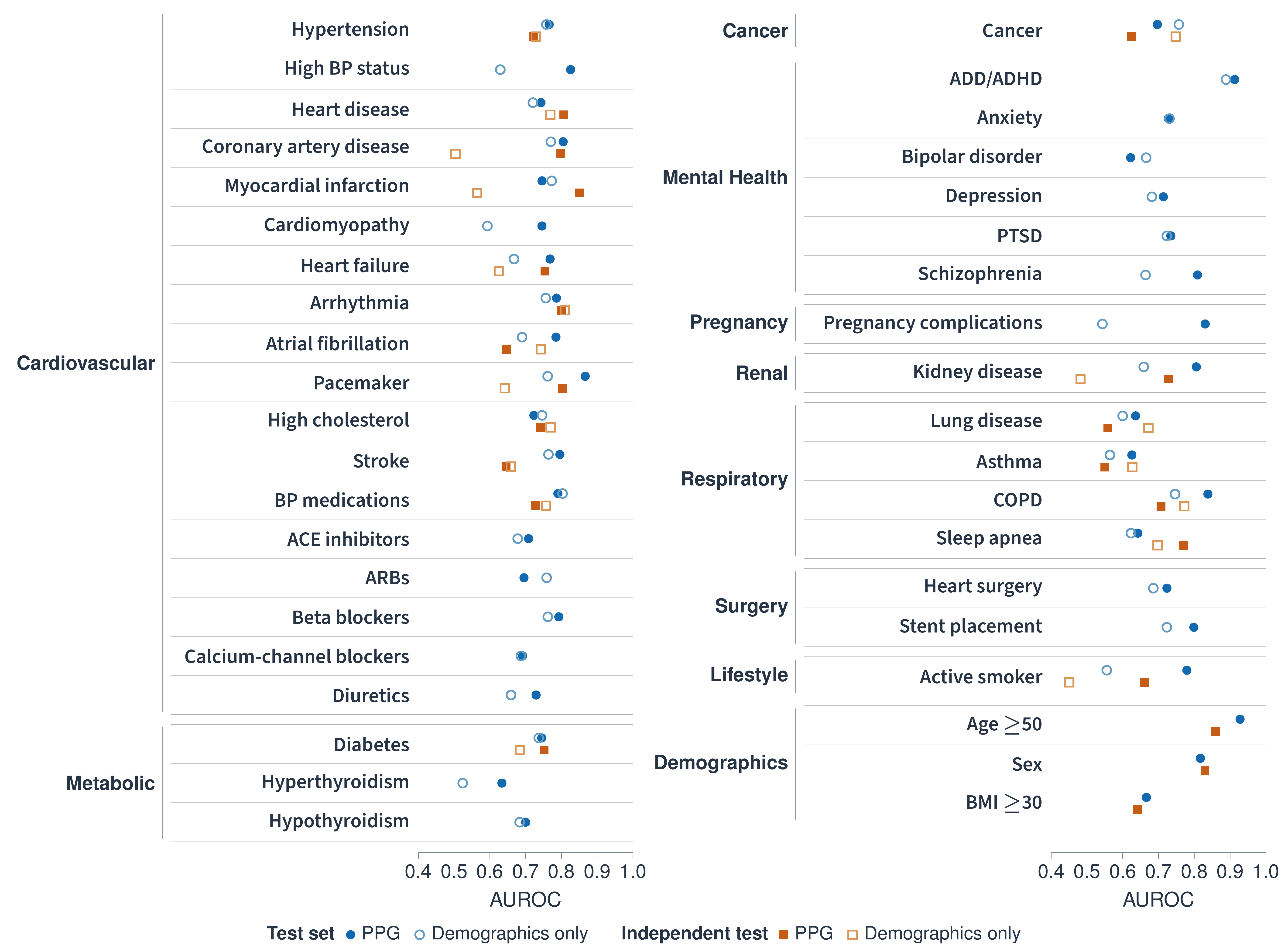}
\caption{Prediction of 40 health-related outcomes.
AUROC point estimates for PPG and Demographics (age, sex and BMI) in the test set and independent test. Demographics estimates are omitted for the three demographic prediction tasks. Estimates require at least five positive participants per outcome and evaluation set. Pregnancy complications refer to reported complications in past pregnancies. AUROC: area under the receiver operating characteristic curve; BMI: body mass index; BP: blood pressure; PPG: photoplethysmography. ACE: angiotensin-converting enzyme; ADD: attention-deficit disorder; ADHD: attention-deficit hyperactivity disorder; ARBs: angiotensin receptor blockers; COPD: chronic obstructive pulmonary disease; PTSD: post-traumatic stress disorder.}
\label{fig:phenotype-prediction}
\end{figure}

The 40 outcomes spanned cardiovascular, metabolic, renal, respiratory and mental health conditions; cancer; pregnancy complications; medical procedures; medication use; smoking status; and demographic characteristics (Fig.~\ref{fig:phenotype-prediction}). Across the 37 non-demographic outcomes in the test set, mean AUROC was 0.750 for PPG and 0.695 for Demographics (age, sex and BMI), and PPG exceeded Demographics for 30 of these 37 outcomes (81.1\%).

Test-set PPG AUROCs included 0.790 (95\% CI, 0.770, 0.809) for blood pressure medication use, 0.796 (0.739, 0.855) for stroke, 0.838 (0.802, 0.872) for chronic obstructive pulmonary disease and 0.779 (0.763, 0.796) for active smoking. Estimates for atrial fibrillation (0.785; 0.650, 0.901), pacemaker status (0.867; 0.790, 0.943) and attention-deficit disorder/attention-deficit hyperactivity disorder (ADD/ADHD; 0.913; 0.825, 0.971) were based on 11, 11 and 7 positive cases, respectively, and are thus less precise. Estimates for cancer, thyroid conditions, pregnancy complications and the remaining outcomes are provided in Supplementary Tables~S6 and S7. For demographic outcomes, PPG AUROCs were 0.928 and 0.859 for age $\geq 50$ years in the test set and independent test, 0.817 and 0.830 for sex, and 0.666 and 0.641 for BMI $\geq 30$\,kg/m$^2$. These three outcomes were excluded from comparisons with Demographics.

Across the six core conditions (hypertension, diabetes, heart disease, high cholesterol, kidney disease and high blood pressure status), PPG alone achieved a mean AUROC of 0.768 (95\% CI, 0.754, 0.781) in the test set and 0.750 (0.711, 0.788) across the five available conditions in the independent test (Table~\ref{tab:core-conditions}). Paired mean AUROC gains over Demographics were +0.060 (95\% CI, 0.047, 0.074; $P<0.002$) in the test set and +0.063 (0.018, 0.106; $P=0.010$) in the independent test. Across the 19 non-demographic outcomes reported in the independent test, mean PPG AUROC was 0.718, compared with 0.755 for the same outcomes in the test set and 0.669 for Demographics; PPG exceeded Demographics for 9 of these 19 outcomes (47.4\%). Results for each of the five evaluation cohorts are provided in Supplementary Table~S8. In within-cohort analyses of the core conditions, the mean AUROC difference between PPG and Demographics was 0.069 (95\% CI, 0.055, 0.085) in the test set and 0.039 ($-0.007$, 0.084) in the independent test (Supplementary Table~S9). PPG alone showed its largest advantages over Demographics for kidney disease and measured high blood pressure status, with smaller differences for the other core conditions. In the independent test, the Demographics estimate for kidney disease was imprecise (AUROC, 0.482; 95\% CI, 0.377, 0.594), possibly because nearly all cases came from Duke DReAMS-2, in which every participant had recently been hospitalized.

\begingroup
\begin{table}[!htb]
\caption{Prediction of core health conditions in the test set and independent test.}\label{tab:core-conditions}
\centering
\fontsize{9}{10}\selectfont
\setlength{\tabcolsep}{2pt}
\renewcommand{\arraystretch}{1.05}
\begin{tabular}{@{}>{\raggedright\arraybackslash}m{29mm}*{5}{>{\centering\arraybackslash}m{\dimexpr(\linewidth-29mm-10\tabcolsep)/5\relax}}@{}}
\toprule
Condition & \multicolumn{5}{c}{AUROC (95\% CI)} \\
\cmidrule(lr){2-6}
 & Demo & PaPaGei & Pulse-PPG & PPG & Demo + PPG \\
\midrule
\multicolumn{6}{@{}l}{\textbf{Test set}} \\*
\addlinespace[2pt]
\quad Hypertension & \shortstack{$0.758$\\{\fontsize{8}{9.5}\selectfont$(0.743,\,0.774)$}} & \shortstack{$0.697$\\{\fontsize{8}{9.5}\selectfont$(0.679,\,0.715)$}} & \shortstack{$0.719$\\{\fontsize{8}{9.5}\selectfont$(0.702,\,0.736)$}} & \shortstack{$0.766$\\{\fontsize{8}{9.5}\selectfont$(0.749,\,0.781)$}} & \shortstack{$\mathbf{0.793}$\\{\fontsize{8}{9.5}\selectfont$(0.778,\,0.808)$}} \\
\addlinespace[2pt]
\quad Diabetes & \shortstack{$0.737$\\{\fontsize{8}{9.5}\selectfont$(0.714,\,0.757)$}} & \shortstack{$0.698$\\{\fontsize{8}{9.5}\selectfont$(0.674,\,0.723)$}} & \shortstack{$0.692$\\{\fontsize{8}{9.5}\selectfont$(0.670,\,0.717)$}} & \shortstack{$0.745$\\{\fontsize{8}{9.5}\selectfont$(0.722,\,0.767)$}} & \shortstack{$\mathbf{0.777}$\\{\fontsize{8}{9.5}\selectfont$(0.755,\,0.798)$}} \\
\addlinespace[2pt]
\quad Heart disease & \shortstack{$0.720$\\{\fontsize{8}{9.5}\selectfont$(0.684,\,0.756)$}} & \shortstack{$0.697$\\{\fontsize{8}{9.5}\selectfont$(0.661,\,0.734)$}} & \shortstack{$0.707$\\{\fontsize{8}{9.5}\selectfont$(0.671,\,0.744)$}} & \shortstack{$0.743$\\{\fontsize{8}{9.5}\selectfont$(0.708,\,0.778)$}} & \shortstack{$\mathbf{0.757}$\\{\fontsize{8}{9.5}\selectfont$(0.721,\,0.793)$}} \\
\addlinespace[2pt]
\quad High cholesterol & \shortstack{$0.746$\\{\fontsize{8}{9.5}\selectfont$(0.727,\,0.765)$}} & \shortstack{$0.683$\\{\fontsize{8}{9.5}\selectfont$(0.662,\,0.705)$}} & \shortstack{$0.690$\\{\fontsize{8}{9.5}\selectfont$(0.669,\,0.712)$}} & \shortstack{$0.723$\\{\fontsize{8}{9.5}\selectfont$(0.702,\,0.743)$}} & \shortstack{$\mathbf{0.758}$\\{\fontsize{8}{9.5}\selectfont$(0.740,\,0.777)$}} \\
\addlinespace[2pt]
\quad Kidney disease & \shortstack{$0.659$\\{\fontsize{8}{9.5}\selectfont$(0.609,\,0.707)$}} & \shortstack{$0.746$\\{\fontsize{8}{9.5}\selectfont$(0.703,\,0.787)$}} & \shortstack{$0.733$\\{\fontsize{8}{9.5}\selectfont$(0.687,\,0.778)$}} & \shortstack{$0.806$\\{\fontsize{8}{9.5}\selectfont$(0.765,\,0.845)$}} & \shortstack{$\mathbf{0.820}$\\{\fontsize{8}{9.5}\selectfont$(0.775,\,0.860)$}} \\
\addlinespace[2pt]
\quad High BP status & \shortstack{$0.629$\\{\fontsize{8}{9.5}\selectfont$(0.587,\,0.670)$}} & \shortstack{$0.722$\\{\fontsize{8}{9.5}\selectfont$(0.675,\,0.762)$}} & \shortstack{$0.761$\\{\fontsize{8}{9.5}\selectfont$(0.721,\,0.800)$}} & \shortstack{$0.826$\\{\fontsize{8}{9.5}\selectfont$(0.788,\,0.860)$}} & \shortstack{$\mathbf{0.830}$\\{\fontsize{8}{9.5}\selectfont$(0.793,\,0.864)$}} \\
\addlinespace[2pt]
\midrule
\addlinespace[2pt]
\quad \textbf{Average} & \shortstack{$0.708$\\{\fontsize{8}{9.5}\selectfont$(0.693,\,0.723)$}} & \shortstack{$0.707$\\{\fontsize{8}{9.5}\selectfont$(0.691,\,0.723)$}} & \shortstack{$0.717$\\{\fontsize{8}{9.5}\selectfont$(0.702,\,0.732)$}} & \shortstack{$0.768$\\{\fontsize{8}{9.5}\selectfont$(0.754,\,0.781)$}} & \shortstack{$\mathbf{0.789}$\\{\fontsize{8}{9.5}\selectfont$(0.774,\,0.802)$}} \\
\addlinespace[2pt]
\midrule
\addlinespace[2pt]
\multicolumn{6}{@{}l}{\textbf{Independent test}} \\*
\addlinespace[2pt]
\quad Hypertension & \shortstack{$0.729$\\{\fontsize{8}{9.5}\selectfont$(0.670,\,0.784)$}} & \shortstack{$0.661$\\{\fontsize{8}{9.5}\selectfont$(0.593,\,0.721)$}} & \shortstack{$0.666$\\{\fontsize{8}{9.5}\selectfont$(0.598,\,0.727)$}} & \shortstack{$0.723$\\{\fontsize{8}{9.5}\selectfont$(0.664,\,0.780)$}} & \shortstack{$\mathbf{0.766}$\\{\fontsize{8}{9.5}\selectfont$(0.710,\,0.825)$}} \\
\addlinespace[2pt]
\quad Diabetes & \shortstack{$0.684$\\{\fontsize{8}{9.5}\selectfont$(0.613,\,0.753)$}} & \shortstack{$0.644$\\{\fontsize{8}{9.5}\selectfont$(0.571,\,0.717)$}} & \shortstack{$0.668$\\{\fontsize{8}{9.5}\selectfont$(0.597,\,0.741)$}} & \shortstack{$0.751$\\{\fontsize{8}{9.5}\selectfont$(0.693,\,0.805)$}} & \shortstack{$\mathbf{0.784}$\\{\fontsize{8}{9.5}\selectfont$(0.726,\,0.840)$}} \\
\addlinespace[2pt]
\quad Heart disease & \shortstack{$0.769$\\{\fontsize{8}{9.5}\selectfont$(0.702,\,0.838)$}} & \shortstack{$0.712$\\{\fontsize{8}{9.5}\selectfont$(0.637,\,0.788)$}} & \shortstack{$0.706$\\{\fontsize{8}{9.5}\selectfont$(0.633,\,0.782)$}} & \shortstack{$0.807$\\{\fontsize{8}{9.5}\selectfont$(0.743,\,0.869)$}} & \shortstack{$\mathbf{0.825}$\\{\fontsize{8}{9.5}\selectfont$(0.764,\,0.884)$}} \\
\addlinespace[2pt]
\quad High cholesterol & \shortstack{$0.770$\\{\fontsize{8}{9.5}\selectfont$(0.703,\,0.836)$}} & \shortstack{$0.665$\\{\fontsize{8}{9.5}\selectfont$(0.588,\,0.740)$}} & \shortstack{$0.678$\\{\fontsize{8}{9.5}\selectfont$(0.603,\,0.747)$}} & \shortstack{$0.741$\\{\fontsize{8}{9.5}\selectfont$(0.674,\,0.805)$}} & \shortstack{$\mathbf{0.795}$\\{\fontsize{8}{9.5}\selectfont$(0.732,\,0.851)$}} \\
\addlinespace[2pt]
\quad Kidney disease & \shortstack{$0.482$\\{\fontsize{8}{9.5}\selectfont$(0.377,\,0.594)$}} & \shortstack{$0.586$\\{\fontsize{8}{9.5}\selectfont$(0.477,\,0.693)$}} & \shortstack{$0.646$\\{\fontsize{8}{9.5}\selectfont$(0.538,\,0.742)$}} & \shortstack{$\mathbf{0.728}$\\{\fontsize{8}{9.5}\selectfont$(0.640,\,0.808)$}} & \shortstack{$0.701$\\{\fontsize{8}{9.5}\selectfont$(0.613,\,0.790)$}} \\
\addlinespace[2pt]
\midrule
\addlinespace[2pt]
\quad \textbf{Average} & \shortstack{$0.687$\\{\fontsize{8}{9.5}\selectfont$(0.644,\,0.733)$}} & \shortstack{$0.654$\\{\fontsize{8}{9.5}\selectfont$(0.601,\,0.706)$}} & \shortstack{$0.673$\\{\fontsize{8}{9.5}\selectfont$(0.624,\,0.719)$}} & \shortstack{$0.750$\\{\fontsize{8}{9.5}\selectfont$(0.711,\,0.788)$}} & \shortstack{$\mathbf{0.774}$\\{\fontsize{8}{9.5}\selectfont$(0.738,\,0.811)$}} \\
\addlinespace[2pt]
\bottomrule
\end{tabular}
\par\smallskip
\begin{minipage}{\linewidth}\fontsize{8}{9.5}\selectfont
Values are participant-level AUROCs (95\% CI). AUROC: area under the receiver operating characteristic curve; CI: confidence interval; BMI: body mass index; BP: blood pressure; MSPC: Multisite Smartphone PPG Cohort; PPG: photoplethysmography. Demo uses age, sex and BMI; PPG uses the smartphone PPG foundation model; Demo + PPG combines demographics and PPG. PaPaGei denotes PaPaGei-S; PaPaGei and Pulse-PPG use frozen public pretrained encoders and the same linear-probe fitting procedure. The test set combines MSPC, Online Survey and Digital Health App participants; the independent test combines Duke DReAMS-2 and Heart Rate Cohort participants. Average is the unweighted mean across six conditions in the test set and five in the independent test. High BP status uses measured reference blood pressure and is available only in MSPC. Bold marks the highest displayed model AUROC in each row, including ties.
\end{minipage}
\end{table}
\endgroup

To assess whether PPG encoded health information beyond age, sex and BMI, we compared a combined Demographics and PPG model with Demographics. Adding PPG increased mean AUROC from 0.708 to 0.789 across the six core conditions in the test set (paired $\Delta$, +0.081; 95\% CI, 0.068, 0.093; $P<0.002$) and from 0.687 to 0.774 across the five available conditions in the independent test ($\Delta$, +0.087; 0.056, 0.117; $P<0.002$; Table~\ref{tab:core-conditions}). Improvements persisted within groups stratified by age, sex and BMI, with mean AUROC gains of 0.140 (0.115, 0.163) in the test set and 0.125 (0.032, 0.234) in the independent test (Supplementary Table~S10). Prevalence, partial AUROC and average precision for the core conditions are reported in Supplementary Table~S11.

The smartphone PPG representation also outperformed the public PaPaGei and Pulse-PPG foundation models (Table~\ref{tab:core-conditions}). Across the six core conditions in the test set, mean AUROC was 0.768 for PPG, compared with 0.707 for PaPaGei (paired $\Delta$, +0.061; 95\% CI, 0.047, 0.074) and 0.717 for Pulse-PPG ($\Delta$, +0.051; 0.039, 0.062). In the independent test, mean AUROC across the five core conditions was 0.750 for PPG, compared with 0.654 for PaPaGei ($\Delta$, +0.096; 0.056, 0.140) and 0.673 for Pulse-PPG ($\Delta$, +0.077; 0.041, 0.115).

\subsection{Application of the learned representation to risk stratification}\label{sec:calibration}

We evaluated whether scores from the same frozen encoder and linear probes could support risk stratification for the core conditions, examining performance at fixed operating points, calibration, net benefit and detection of elevated blood pressure in participants without a hypertension diagnosis.

At condition-specific PPG cutoffs selected in the validation set to target 90\% specificity, sensitivity ranged from 31.2\% to 49.1\% in the test set and from 26.2\% to 42.1\% in the independent test, with achieved specificity of 88.7\% to 92.0\% and 83.3\% to 90.7\%, respectively (Supplementary Table~S12, which also reports positive and negative predictive values). At these cutoffs, the prevalence of each condition among participants classified as positive was 2.1 to 4.1 times that of the test set and 1.5 to 2.6 times that of the independent test. In the test set, this reduced the estimated number of participants requiring confirmatory testing to identify one case from 9.8 to 3.7 for diabetes, 18.4 to 5.6 for heart disease and 35.9 to 8.8 for kidney disease, relative to testing everyone. At cutoffs selected within each evaluation population to achieve 90\% specificity, Demographics + PPG had higher sensitivity than Demographics for every core condition in the test set, including 50.9\% versus 25.0\% for kidney disease and 52.0\% versus 14.9\% for high blood pressure status (Supplementary Table~S13). In the independent test, sensitivity was higher for four of five conditions, including 27.3\% versus 12.1\% for kidney disease and 33.8\% versus 10.8\% for diabetes, and slightly lower for high cholesterol. ROC and precision--recall curves and results for individual cohorts are provided in Supplementary Table~S14 and Supplementary Fig.~S3.

\begin{figure}[htb]
\centering
\includegraphics[width=0.94\textwidth]{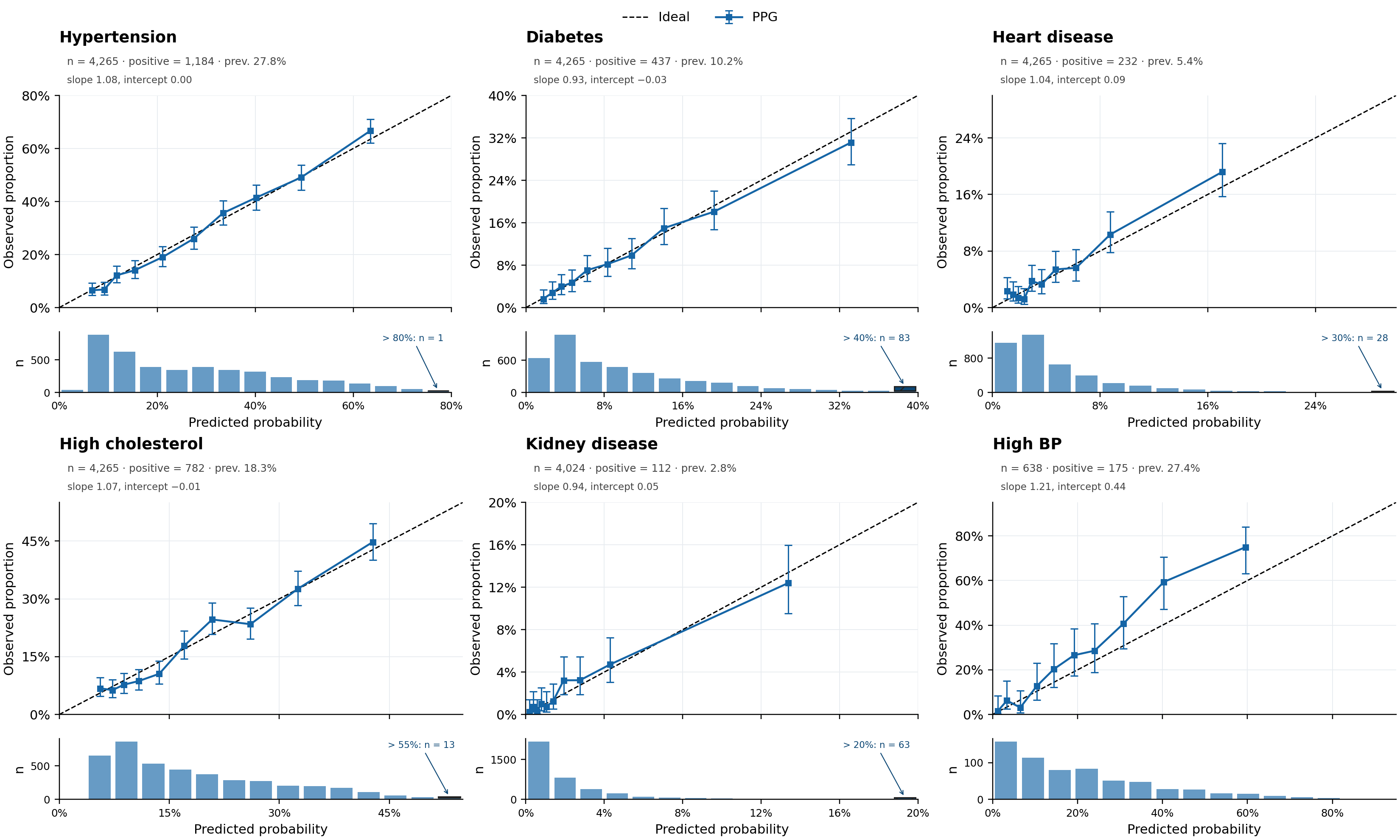}
\caption{Calibration of PPG probabilities for six core conditions in the test set.
Probabilities were not recalibrated. Blue points show observed proportions versus mean predicted probabilities in ten equal-count bins; error bars indicate 95\% Wilson confidence intervals. Dashed lines indicate ideal calibration. Histograms show predicted-probability distributions; outlined terminal bars summarize predictions above the displayed range. High-BP labels were available only in MSPC. prev.: prevalence. CI: confidence interval; BP: blood pressure; MSPC: Multisite Smartphone PPG Cohort; PPG: photoplethysmography.}
\label{fig:calibration}
\end{figure}

Probabilities derived from the PPG representation closely tracked observed outcome frequencies for the five history-based core conditions in the test set (Fig.~\ref{fig:calibration}). Calibration slopes across all six core conditions ranged from 0.93 to 1.21. Intercepts ranged from $-0.03$ to 0.09 for the history-based conditions; high blood pressure status had an intercept of 0.44 (95\% CI, 0.25, 0.64), indicating that its frequency was underestimated.

Decision curves used probabilities recalibrated in the validation set to compare Demographics, PPG and Demographics + PPG across threshold probabilities of 1\% to 30\% (Supplementary Fig.~S4). At a 10\% threshold, the incremental net benefit of Demographics + PPG over Demographics ranged from 0.13 to 2.09 net true-positive equivalents per 100 people, including 0.58 (95\% CI, 0.25, 0.89) for kidney disease and 2.09 (1.26, 2.82) for high blood pressure status; confidence intervals included zero for hypertension, diabetes and high cholesterol. Point-estimate net benefit for Demographics + PPG exceeded that of Demographics, testing everyone and testing no one at every evaluated threshold from 2\% to 10\% and from 13\% to 29\% for all six conditions.

\begin{figure}[htb]
\centering
\includegraphics[width=\textwidth]{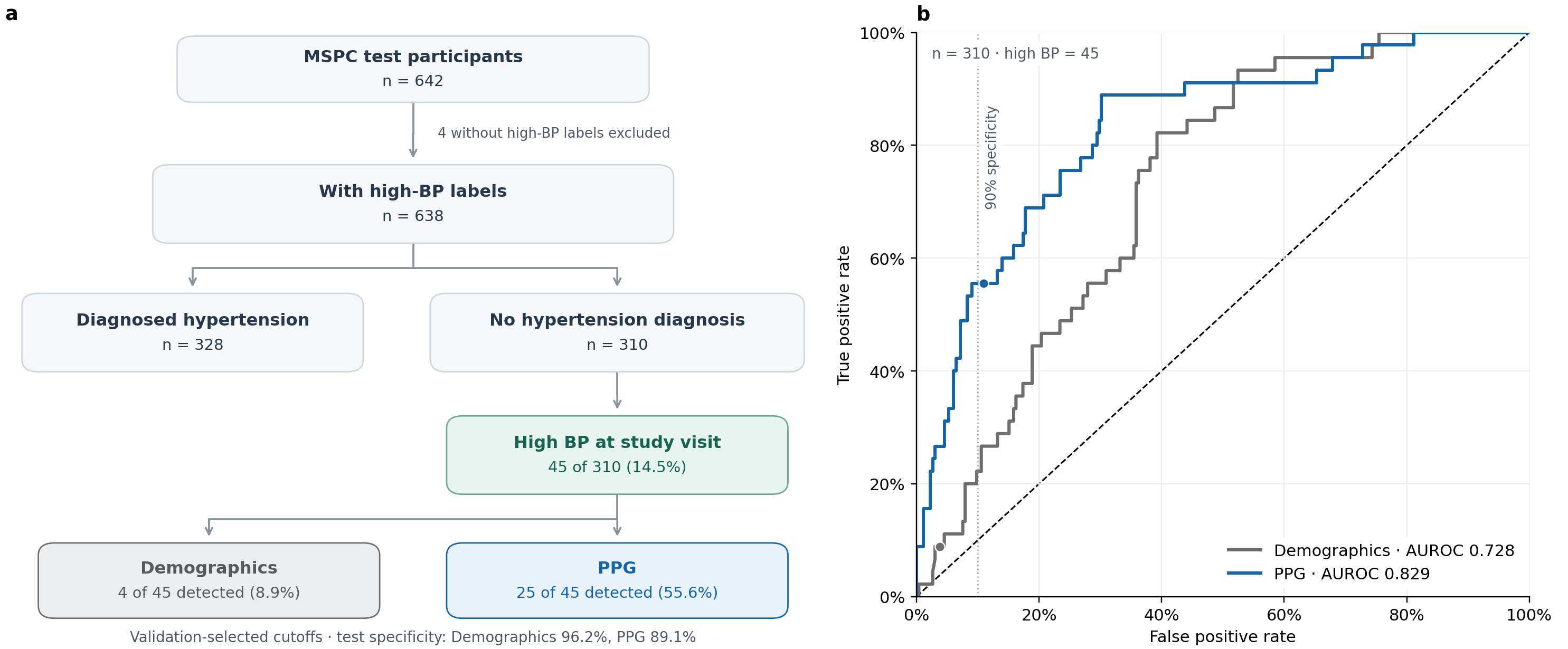}
\caption{Elevated blood pressure without a prior self-reported hypertension diagnosis.
a, Participant selection and case detection using cutoffs selected in the validation set to target 90\% specificity.
b, ROC curves; dashed diagonal, chance discrimination; dotted vertical line, 90\% specificity; circles, validation-selected cutoffs. AUROC: area under the receiver operating characteristic curve; ROC: receiver operating characteristic; BP: blood pressure; MSPC: Multisite Smartphone PPG Cohort; PPG: photoplethysmography.}
\label{fig:undiagnosed-bp}
\end{figure}

We then considered an outcome defined by measurement rather than reported history. Among participants without a prior hypertension diagnosis, we compared detection of elevated blood pressure by PPG and Demographics using validation-selected cutoffs (Fig.~\ref{fig:undiagnosed-bp}). Of 310 MSPC test participants with no self-reported hypertension diagnosis, 45 (14.5\%) had mean reference systolic blood pressure $\geq 140$\,mmHg or mean reference diastolic blood pressure $\geq 90$\,mmHg at the study visit. PPG achieved an AUROC of 0.829 (95\% CI, 0.757, 0.890), compared with 0.728 (0.662, 0.789) for Demographics. Model-specific cutoffs were selected in the validation set to target 90\% specificity and applied unchanged to this subgroup; achieved specificity was 89.1\% for PPG and 96.2\% for Demographics. At these cutoffs, PPG detected 25 of 45 cases (sensitivity, 55.6\%; 95\% CI, 41.2, 69.1), compared with 4 of 45 (8.9\%; 3.5, 20.7) for Demographics. The paired sensitivity difference was 46.7 percentage points (95\% CI, 32.5, 61.7). Nearly half of participants classified as positive by PPG had elevated reference blood pressure (positive predictive value, 46.3\%; 95\% CI, 33.7, 59.4), a 3.19-fold enrichment over the subgroup prevalence (2.45, 4.13; Supplementary Table~S15).

\subsection{Discrimination across participant groups and smartphone platforms}\label{sec:subgroup-performance}

We next compared discrimination across participant characteristics, including skin tone, and across smartphone platforms. Table~\ref{tab:subgroup-performance} summarizes mean PPG AUROC across core conditions by age, BMI, sex, race/ethnicity and skin tone, using a fixed set of eligible conditions within each subgroup axis and evaluation set. Condition-specific estimates, grouped skin-tone results and confidence intervals are provided in Supplementary Tables~S16 and S17.

Mean AUROCs within age bands ranged from 0.598 to 0.655 in the test set and from 0.548 to 0.760 in the independent test; test-set estimates were lower than the overall AUROC. This is expected: restricting evaluation to a single age band removes the age-related differences in disease prevalence that contribute to the overall separation of cases and controls. In the independent test, however, mean AUROC declined with age, from 0.760 in participants aged 18--34 years to 0.548 (95\% CI, 0.429, 0.659) in those aged 65 years or older (difference, $-0.212$; $-0.360$, $-0.063$; $n=39$), whereas the test set showed no such trend (0.635 at 65 years or older; $n=397$). Mean AUROC differed little by sex: the male-minus-female difference was +0.016 (95\% CI, $-0.014$, 0.044) in the test set and $-0.016$ ($-0.096$, 0.063) in the independent test. Relative to BMI $[0, 25)$\,kg/m$^2$, mean AUROC differences for BMI $[30, \infty)$\,kg/m$^2$ were $-0.026$ ($-0.063$, 0.011) and $-0.114$ ($-0.210$, $-0.020$), respectively.

Black-minus-White mean AUROC differences were +0.045 (95\% CI, 0.005, 0.079) in the test set and $-0.032$ ($-0.130$, 0.072) in the independent test. Hispanic-minus-White differences were +0.067 (0.030, 0.100) and +0.067 ($-0.147$, 0.209), respectively. The Asian-minus-White difference was +0.085 (0.025, 0.133) in the test set; the corresponding independent-test mean was not reportable. Mean AUROC across individual Fitzpatrick skin types ranged from 0.725 to 0.781 in the test set and from 0.729 to 0.783 in the independent test, compared with 0.765 and 0.738 for all participants on the same conditions, without a monotonic decrease across types. For grouped Fitzpatrick skin types 5--6 versus 1--2, which allowed all core conditions to be included, mean AUROC was 0.764 versus 0.776 in the test set. Mean AUROC differences were $-0.012$ (95\% CI, $-0.067$, 0.047) in the test set and +0.032 ($-0.068$, 0.129) in the independent test (Supplementary Tables~S16 and S17).

\begingroup
\begin{table}[!htb]
\caption{PPG discrimination across participant subgroups.}\label{tab:subgroup-performance}
\centering
\fontsize{9}{10}\selectfont
\setlength{\tabcolsep}{0pt}
\renewcommand{\arraystretch}{1.08}
\begin{tabular}{@{}p{0.24\linewidth}>{\centering\arraybackslash}p{0.10\linewidth}>{\centering\arraybackslash}p{0.28\linewidth}>{\centering\arraybackslash}p{0.10\linewidth}>{\centering\arraybackslash}p{0.28\linewidth}@{}}
\toprule
Subgroup & \multicolumn{2}{c}{\textbf{Test set}} & \multicolumn{2}{c}{\textbf{Independent test}} \\
\cmidrule(lr){2-3}\cmidrule(lr){4-5}
 & $N$ & \shortstack[b]{Mean AUROC\\(95\% CI)} & $N$ & \shortstack[b]{Mean AUROC\\(95\% CI)} \\
\midrule
\textbf{Overall} & 4,265 & $0.768\;(0.754,\,0.781)$ & 272 & $0.750\;(0.711,\,0.788)$ \\
\addlinespace[2pt]
\multicolumn{5}{@{}l}{\textbf{Age (years)\textsuperscript{a}}} \\*
\quad $[18,35)$ & 1,713 & $0.598\;(0.540,\,0.650)$ & 80 & $0.760\;(0.659,\,0.851)$ \\
\quad $[35,50)$ & 1,351 & $0.655\;(0.627,\,0.683)$ & 74 & $0.758\;(0.649,\,0.842)$ \\
\quad $[50,65)$ & 804 & $0.643\;(0.613,\,0.672)$ & 79 & $0.631\;(0.545,\,0.713)$ \\
\quad $[65,\infty)$ & 397 & $0.635\;(0.597,\,0.672)$ & 39 & $0.548\;(0.429,\,0.659)$ \\
\addlinespace[2pt]
\multicolumn{5}{@{}l}{\textbf{BMI (kg/m$^2$)}} \\*
\quad $[0,25)$ & 1,558 & $0.769\;(0.738,\,0.799)$ & 92 & $0.810\;(0.743,\,0.867)$ \\
\quad $[25,30)$ & 1,174 & $0.776\;(0.750,\,0.800)$ & 80 & $0.756\;(0.678,\,0.832)$ \\
\quad $[30,\infty)$ & 1,533 & $0.743\;(0.722,\,0.761)$ & 100 & $0.696\;(0.624,\,0.761)$ \\
\addlinespace[2pt]
\multicolumn{5}{@{}l}{\textbf{Sex}} \\*
\quad Female & 2,645 & $0.763\;(0.747,\,0.781)$ & 138 & $0.761\;(0.706,\,0.812)$ \\
\quad Male & 1,620 & $0.779\;(0.754,\,0.800)$ & 134 & $0.745\;(0.684,\,0.799)$ \\
\addlinespace[2pt]
\multicolumn{5}{@{}l}{\textbf{Race/ethnicity\textsuperscript{b}}} \\*
\quad White & 2,489 & $0.744\;(0.726,\,0.764)$ & 126 & $0.759\;(0.688,\,0.824)$ \\
\quad Black & 972 & $0.789\;(0.756,\,0.820)$ & 100 & $0.727\;(0.646,\,0.804)$ \\
\quad Hispanic & 625 & $0.812\;(0.781,\,0.839)$ & 18 & $0.826\;(0.632,\,0.945)$ \\
\quad Asian & 268 & $0.829\;(0.774,\,0.875)$ & 24 & --- \\
\quad Other & 278 & $0.749\;(0.691,\,0.799)$ & 15 & --- \\
\addlinespace[2pt]
\multicolumn{5}{@{}l}{\textbf{Skin tone\textsuperscript{c}}} \\*
\quad 1 & 51 & $0.767\;(0.683,\,0.855)$ & 58 & $0.734\;(0.634,\,0.824)$ \\
\quad 2 & 165 & $0.776\;(0.728,\,0.819)$ & 72 & $0.744\;(0.645,\,0.833)$ \\
\quad 3 & 88 & $0.767\;(0.702,\,0.830)$ & 27 & $0.738\;(0.611,\,0.854)$ \\
\quad 4 & 78 & $0.781\;(0.716,\,0.834)$ & 30 & $0.754\;(0.609,\,0.877)$ \\
\quad 5 & 191 & $0.725\;(0.675,\,0.773)$ & 48 & $0.783\;(0.667,\,0.886)$ \\
\quad 6 & 69 & $0.758\;(0.682,\,0.832)$ & 31 & $0.729\;(0.575,\,0.861)$ \\
\bottomrule
\end{tabular}
\par\smallskip
\begin{minipage}{\linewidth}\fontsize{8}{9.5}\selectfont
Values are unweighted means of per-condition PPG AUROCs (95\% CI). AUROC: area under the receiver operating characteristic curve; CI: confidence interval; BMI: body mass index; BP: blood pressure; MSPC: Multisite Smartphone PPG Cohort; PPG: photoplethysmography. Unless noted, means include six conditions in the test set and five in the independent test (no high BP). Condition sets are fixed for each subgroup comparison within an evaluation set; each condition requires $\geq$5 positives, and a mean requires $\geq$4 conditions (test set) or $\geq$3 (independent test); ---, not reportable. $N$ is the largest condition-specific participant count within each subgroup; denominators may differ by condition.
\par\smallskip
\textsuperscript{a}Excludes high BP.
\par
\textsuperscript{b}Race/ethnicity means include all six conditions in the test set, and hypertension, heart disease and high cholesterol in the independent test. Asian includes South and East Asian. Race/ethnicity data are available from all three test cohorts and both independent cohorts.
\par
\textsuperscript{c}Hypertension, diabetes and high cholesterol, plus high BP in the test set. On this condition set, mean AUROC for all participants was 0.765 in the test set and 0.738 in the independent test. Skin tone uses the Fitzpatrick scale (1--6), available only from MSPC in the test set, and Duke DReAMS-2 and Heart Rate Cohort in the independent test. Grouped skin types (1--2, 3--4, 5--6) in Supplementary Tables~S16 and S17 use all core conditions, a different condition set.
\end{minipage}
\end{table}
\endgroup

Platform comparisons in the test set were restricted to the Online Survey and Digital Health App cohorts, which both enrolled iOS and Android users (Table~\ref{tab:platform-performance-main}). Android users were older than iOS users (median age 42 versus 33 years) and had a higher prevalence of each core condition (for example, hypertension 32.2\% versus 20.1\%; Supplementary Table~S18), differences that can affect AUROC independently of platform. Across the five core conditions excluding high blood pressure status, the unweighted Android-minus-iOS mean AUROC difference was $-0.028$ (95\% CI, $-0.062$, 0.009), and $+0.021$ ($-0.015$, 0.057) after overlap weighting to balance these characteristics, suggesting that differences in participant characteristics may have contributed to the lower unweighted Android AUROC. Condition-level weighted differences ranged from $-0.046$ (diabetes) to +0.077 (kidney disease), all with confidence intervals including zero. Because the Heart Rate Cohort protocol recorded each participant on both iOS and Android, it allowed a comparison of the same participants across platforms. With matched measurement counts, mean AUROC across hypertension, diabetes, heart disease and high cholesterol was 0.778 (0.711, 0.837) on iOS and 0.755 (0.689, 0.821) on Android (difference, $-0.022$; $-0.075$, 0.032), although AUROC for heart disease was lower on Android (difference, $-0.069$; 95\% CI, $-0.118$, $-0.026$). Condition-specific results for the test-set platform comparison and the matched Heart Rate Cohort analysis are reported in Supplementary Tables~S19 and S20, respectively. These subgroup and platform comparisons are descriptive.

\begingroup
\begin{table}[!htb]
\caption{PPG discrimination by smartphone platform.}\label{tab:platform-performance-main}
\centering\fontsize{9}{10}\selectfont
\setlength{\tabcolsep}{2pt}\renewcommand{\arraystretch}{1.12}
\begin{tabular}{@{}>{\raggedright\arraybackslash}m{20mm}>{\raggedright\arraybackslash}m{28mm}>{\centering\arraybackslash}m{22mm}*{3}{>{\centering\arraybackslash}m{\dimexpr(\linewidth-70mm-10\tabcolsep)/3\relax}}@{}}
\toprule
\shortstack[l]{Evaluation\\set} & Analysis & \shortstack{$n$\\iOS / Android} & \shortstack{iOS mean\\AUROC (95\% CI)} & \shortstack{Android mean\\AUROC (95\% CI)} & \shortstack{$\Delta$ Android $-$ iOS\\(95\% CI)} \\
\midrule
Online Survey + Digital Health App\textsuperscript{a} & Unweighted & 2,552 / 1,073 & \shortstack{$0.725$\\{\fontsize{8}{9}\selectfont $(0.700,\,0.749)$}} & \shortstack{$0.698$\\{\fontsize{8}{9}\selectfont $(0.671,\,0.724)$}} & \shortstack{$-0.028$\\{\fontsize{8}{9}\selectfont $(-0.062,\,0.009)$}} \\
\addlinespace[3pt]
 & \shortstack[l]{Overlap-\\weighted} & 2,552 / 1,073 & \shortstack{$0.696$\\{\fontsize{8}{9}\selectfont $(0.663,\,0.725)$}} & \shortstack{$0.717$\\{\fontsize{8}{9}\selectfont $(0.692,\,0.740)$}} & \shortstack{$+0.021$\\{\fontsize{8}{9}\selectfont $(-0.015,\,0.057)$}} \\
\addlinespace[3pt]
\midrule
Heart Rate Cohort\textsuperscript{b} & \shortstack[l]{Within-participant,\\matched} & 106 / 106 & \shortstack{$0.778$\\{\fontsize{8}{9}\selectfont $(0.711,\,0.837)$}} & \shortstack{$0.755$\\{\fontsize{8}{9}\selectfont $(0.689,\,0.821)$}} & \shortstack{$-0.022$\\{\fontsize{8}{9}\selectfont $(-0.075,\,0.032)$}} \\
\addlinespace[3pt]
\bottomrule\end{tabular}
\par\smallskip
\begin{minipage}{\linewidth}\fontsize{8}{9.5}\selectfont
Mean AUROC averages hypertension, diabetes, heart disease and high cholesterol, plus kidney disease in the Online Survey and Digital Health App cohorts. AUROC: area under the receiver operating characteristic curve; CI: confidence interval; MSPC: Multisite Smartphone PPG Cohort; OS: operating system; PPG: photoplethysmography. $\Delta=\mathrm{Android}-\mathrm{iOS}$; CIs for means and paired differences were estimated by participant bootstrap, keeping each participant's platform observations together. $n$ is the largest condition-specific participant count, not the effective sample size. Comparisons are descriptive.
\par\smallskip
\textsuperscript{a}Online Survey and Digital Health App participants are from the test set. MSPC enrolled iOS only. The iOS and Android groups contained 2,552 and 1,073 participants, respectively, including two participants represented in both groups (3,623 unique participants). Each participant contributed one mean prediction per platform used. Complete-case requirements excluded no participants for the five conditions, so unweighted and overlap-weighted counts are identical. Unknown-OS recordings were excluded; participants who used both platforms were retained. Platform characteristics and condition-specific test results are in Supplementary Tables~S18 and S19.
\par
\textsuperscript{b}The same Heart Rate Cohort participants were compared on both platforms with matched measurement counts. Kidney disease was excluded from the mean because it had one positive participant. Condition-specific matched results are in Supplementary Table~S20.
\end{minipage}\end{table}\endgroup

\subsection{A single measurement retains most predictive performance}\label{sec:measurement-count}

\begin{figure}[!htb]
\centering
\includegraphics[width=0.85\textwidth]{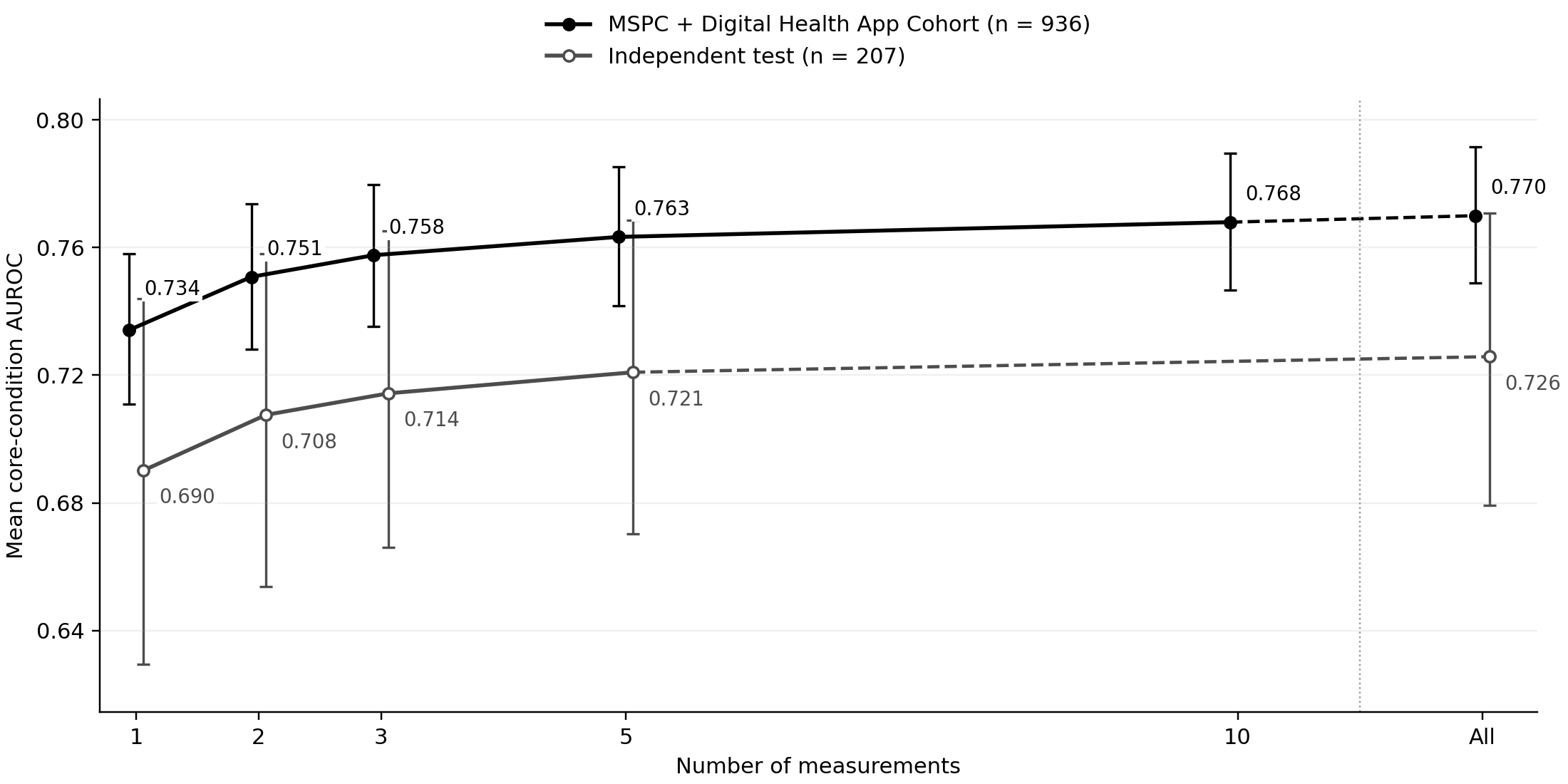}
\caption{Mean AUROC by number of measurements.
Participant-level AUROC averaged across six core conditions in MSPC + Digital Health App (black, filled circles; $n=936$) and five in the independent test (gray, open circles; $n=207$). Participants had at least ten and five eligible measurements, respectively. $n$ is the largest condition-specific participant count. Error bars show 95\% participant bootstrap confidence intervals. The same participants and conditions were evaluated at every measurement count within each population. \textit{All} denotes all available measurements per participant. AUROC: area under the receiver operating characteristic curve; MSPC: Multisite Smartphone PPG Cohort; PPG: photoplethysmography.}
\label{fig:measurement-count}
\end{figure}

To assess how performance changes with the number of measurements, we compared predictions from selected numbers of measurements with those using all available measurements in MSPC + Digital Health App and the independent test (Fig.~\ref{fig:measurement-count}). The Online Survey Cohort was excluded because most participants had only one or two measurements. In MSPC + Digital Health App, one measurement yielded a mean AUROC of 0.734, an absolute decrease of 0.036 from 0.770 using all available measurements. Two measurements increased mean AUROC to 0.751, recovering 47\% of this difference; three, five and ten measurements yielded 0.758, 0.763 and 0.768, respectively. In the independent test, one measurement yielded a mean AUROC of 0.690, an absolute decrease of 0.036 from 0.726 using all measurements. Two measurements increased the mean to 0.708, recovering 49\% of the difference; three and five measurements yielded 0.714 and 0.721, respectively. Results for each cohort and measurement count are provided in Supplementary Table~S21.

\section{Discussion}\label{sec:discussion}

In this study, we show that a single representation learned from smartphone-camera PPG encodes broad health information, predicting 40 health-related outcomes. Across the core conditions, PPG alone exceeded a model of age, sex and BMI in mean AUROC by 0.060 in the test set (six conditions) and by 0.063 in an independent population excluded from model development (five available conditions), and outperformed two existing PPG foundation models in both.

Our findings unite two previously separate lines of research. Smartphone PPG has been used to measure heart rate and to detect individual conditions such as atrial fibrillation and diabetes, each with its own dedicated model \cite{mcmanus2016pulse,chan2016diagnostic,proesmans2019mobile,avram2020digital}. In parallel, foundation models trained on wearable and clinical PPG have shown that a shared representation can support many downstream predictions \cite{abbaspourazad2024large,miller2025wearable,pillai2025papagei,saha2025pulse,cao2026wavesfm}. Here, a single frozen encoder with simple linear probes supported prediction across 40 outcomes from brief, actively initiated fingertip recordings acquired on heterogeneous consumer devices. These findings indicate that health-related information captured by clinical and wearable PPG is also accessible through smartphone cameras, despite variation in camera hardware, frame rates and illumination. This breadth did not sacrifice task-specific performance. For diabetes, AUROCs were similar to those of a prior dedicated smartphone model \cite{avram2020digital}: 0.701 versus its recording-level AUROC of 0.680 in the Online Survey Cohort, where most participants contributed a single recording, and 0.759 versus its user-level AUROC of 0.766 in the Digital Health App Cohort, where participants contributed many recordings.

The smartphone representation also outperformed existing foundation models evaluated on the same recordings with the same linear-probe fitting procedure. In the test set, mean AUROC across the core conditions exceeded PaPaGei by 0.061 and Pulse-PPG by 0.051; in the independent test set, the corresponding gains across the five available conditions were 0.096 and 0.077. PaPaGei's AUROCs on our recordings (0.697 for hypertension and 0.698 for diabetes in the test set) were comparable to or higher than those reported for its embeddings on UK Biobank fingertip PPG (0.67 and 0.64) \cite{searle2025ppg}, providing an outside reference point for these baseline estimates.

The breadth of predicted outcomes is consistent with the physiology encoded in the pulse waveform. Peripheral pulse morphology reflects cardiac function, arterial stiffness, vascular resistance and autonomic regulation, each of which can be altered by cardiovascular, metabolic and renal disease \cite{allen2007photoplethysmography,charlton2022wearable}. PPG showed notable gains over demographics for kidney disease (AUROC, 0.806 versus 0.659), measured high blood pressure status (0.826 versus 0.629) and chronic obstructive pulmonary disease (0.838 versus 0.746); the result for measured high blood pressure status may partly reflect the quality of MSPC's repeated, standardized auscultatory reference measurements. The underlying relationships are likely multifactorial, reflecting vascular and autonomic changes, comorbidities and treatment effects rather than isolated disease-specific signatures.

While PPG alone did not always outperform demographics, it captured health information that demographics did not. Because age, sex and BMI are strong risk factors for many chronic conditions, demographics are a demanding baseline. Although PPG exceeded demographics for 30 of 37 non-demographic outcomes in the test set (mean AUROC, 0.750 versus 0.695) and had a higher mean AUROC in the independent test (0.718 versus 0.669), it exceeded demographics for only 9 of the 19 outcomes in the independent test, and in the test set demographics performed better for high cholesterol (difference, $-0.023$). Still, adding PPG to age, sex and BMI improved AUROC for every core condition in both evaluation sets. These consistent gains indicate that PPG encodes predictive information beyond age, sex and BMI. Further, within groups stratified by age, sex and BMI, where demographics performed close to chance (mean AUROC, 0.521 and 0.508), PPG reached 0.652 and 0.635. PPG therefore separates people with and without a condition among those of similar age, sex and BMI, where demographics offer little information.

The learned representations generalized beyond the populations used for model development. The independent test combined a post-discharge hospital cohort and an in-person multisite study, both entirely excluded from pretraining, model selection and predictor fitting. These participants were older, had a substantially higher prevalence of each of the five available core conditions and were recruited and recorded in different settings, yet PPG retained a higher mean AUROC than demographics (gain, 0.060 across six conditions in the test set and 0.063 across the five available conditions in the independent test). Performance varied across outcomes, with lower point estimates for kidney disease and some respiratory conditions and higher estimates for heart disease, and also varied among individual cohorts (Supplementary Table~S8). Nevertheless, preserving the gain over demographics in a population this different from the development data supports the transferability of the learned representations across populations.

Subgroup analyses also examined groups for which optical sensing has historically been less reliable. Pulse oximetry has been shown to overestimate oxygen saturation in patients with darker skin, leading to undetected hypoxemia \cite{sjoding2020racial,fawzy2022racial}, and skin pigmentation remains a central concern for any light-based physiological measurement. MSPC deliberately enrolled participants with darker skin, with 41.5\% having Fitzpatrick skin types 5 or 6 and 13.0\% type 6. We found no evidence that discrimination declined with darker skin. Mean AUROC showed no monotonic trend across the six Fitzpatrick types, and the grouped comparison of types 5--6 with 1--2 had point estimates near zero in both evaluation sets ($-0.012$ and +0.032). Black--White differences were +0.045 (95\% CI, 0.005, 0.079) and $-0.032$ ($-0.130$, 0.072) in the test set and independent test, respectively, with only the latter interval spanning zero. The acquisition and pretraining design may contribute: per-measurement camera calibration targeted a specified light intensity and contrastive positive pairs were preferentially drawn from different smartphone models. Discrimination was lower in participants with higher BMI, particularly in the independent test, which may reflect differences in the clinical profiles of cases and controls.

We found no clear evidence of lower mean discrimination on Android, despite differences from iOS in camera hardware and acquisition frame rate (120 frames per second on iOS versus 30 or 60 on Android). Our database contained more iOS than Android measurements (Supplementary Table~S4). After overlap weighting, the estimated Android-minus-iOS difference was +0.021 (95\% CI, $-0.015$, 0.057). A comparison of the same participants across platforms in the Heart Rate Cohort also showed no clear difference in mean AUROC ($-0.022$; $-0.075$, 0.032), with a wider interval reflecting its 106 participants, although AUROC for heart disease was lower on Android (difference, $-0.069$; 95\% CI, $-0.118$, $-0.026$; Supplementary Table~S20). This is important for deployment: 855 of the 899 smartphone models in this study ran Android, and these results suggest that comparable discrimination can be achieved despite differences in camera hardware and acquisition frame rates.

The representation also performed well with limited recording. A single measurement retained most of the discrimination obtained with all available measurements, with mean AUROC decreasing by 0.036 in both the MSPC + Digital Health App cohorts and the independent test. This distinguishes smartphone PPG from wearable approaches that draw on continuous monitoring over days or weeks \cite{cao2026wavesfm,diachille2026opportunistically}: assessment requires only a brief measurement with a device the user already owns. With 4.8 billion mobile internet users worldwide at the end of 2025 \cite{gsma2026connectivity}, roughly ten times the number of active users of wrist-worn wearables \cite{omdia2025wearables}, camera-based PPG could make broad health assessment available to populations without access to wearables.

Risk stratification represents a potential clinical application of these representations. For kidney disease, for example, PPG-based selection increased the estimated yield of follow-up testing approximately fourfold (from 2.8\% to 11.3\%), although only 49.1\% of participants with a recorded diagnosis were identified at the validation-selected threshold targeting 90\% specificity. Rather than ruling out disease, smartphone PPG may therefore be most useful for prioritizing individuals for further assessment, particularly those who are unaware of their condition. The potential of this approach was illustrated by the detection of elevated blood pressure among participants without a reported hypertension diagnosis. At validation-selected cutoffs, PPG achieved a sensitivity 46.7 percentage points higher than Demographics (95\% CI, 32.5, 61.7), with specificity of 89.1\% and 96.2\%, respectively. Nearly half of those flagged by PPG had elevated reference blood pressure. By enabling initial risk assessment at home, smartphone PPG could help direct individuals who might otherwise remain unscreened toward appropriate confirmatory testing.

Decision-curve analysis supported the potential clinical value of this approach by accounting for the trade-off between identifying cases and unnecessary testing. Incorporating PPG into demographics-based risk assessment improved point estimates of net benefit across a range of testing thresholds. At a threshold probability of 10\%, adding PPG to demographics yielded 1 to 21 additional net true-positive equivalents per 1,000 individuals. Although the magnitude and certainty of this benefit varied by condition, these findings suggest that smartphone PPG could complement existing screening pathways without requiring additional sensing hardware.

Translating these findings into clinical practice also requires reliable probability estimates. Well-calibrated predictions allow testing thresholds to reflect the estimated probability of a condition, taking into account the cost, burden and potential benefit of further assessment. The close agreement between predicted probabilities and observed frequencies for the five history-based core conditions, with calibration intercepts ranging from $-0.03$ to 0.09, suggests that the learned representation can support probabilistic risk assessment rather than simply ranking individuals by relative risk. However, the underestimation of measured high blood pressure status (calibration intercept, 0.44; 95\% CI, 0.25, 0.64; Fig.~\ref{fig:calibration}) highlights the importance of assessing calibration in the intended population, particularly when disease prevalence and participant characteristics differ from those of the development cohorts.

Several limitations should be considered. Representations were evaluated only with a frozen encoder and linear probes, so performance with fine-tuning or other downstream models is unknown. Encoder checkpoints were selected by minimizing validation mean absolute error (MAE) for age prediction, without using health-condition labels. The auxiliary age objective and this selection criterion may contribute to prediction of age-associated outcomes, although PPG retained discrimination within groups stratified by age, sex and BMI. PaPaGei and Pulse-PPG were applied to smartphone recordings without adapting their encoders, and their preprocessing was adapted to these recordings; the comparison therefore does not establish how they would perform after pretraining or fine-tuning on smartphone PPG. Pulse-PPG was pretrained on four-minute wrist PPG segments at 50\,Hz \cite{saha2025pulse}, so our 10-second windows (500 samples) may have limited its performance.

Most outcomes were based on self-reported histories or electronic health records rather than contemporaneous diagnostic testing, and differences in ascertainment contribute to variation across cohorts. The analyses evaluated prevalent conditions and medical histories rather than incident disease. The range of outcomes was limited by label availability: our questionnaires covered fewer conditions than the larger labeled cohorts used for some wearable foundation models \cite{erturk2025beyond,cao2026wavesfm}, and only 19 non-demographic outcomes had enough positive cases in the independent test. Larger label sets in the future would allow broader evaluation. Measured high blood pressure status was available only in MSPC and was based on a single study visit rather than 24-hour ambulatory monitoring, the reference standard used in recent prospective validation of wearable hypertension detection \cite{diachille2026opportunistically}. Elevated blood pressure at one visit does not establish undiagnosed hypertension, and MSPC's controlled setting and substantially longer recording time may limit generalizability to typical remote smartphone measurements. The independent test set was modest in size, limiting precision for less common conditions and for some demographic subgroups. Discrimination was lower among older participants in the independent test, although this estimate rested on 39 participants and was not seen in the test set. Skin-tone comparisons relied on Fitzpatrick types recorded in MSPC and the two independent cohorts; with 260 and 79 participants with types 5--6, they could not rule out a reduction in AUROC of approximately 0.07 for darker skin. The full study dataset included 855 Android models; platform comparisons grouped participants by operating system, and we did not assess manufacturer or model subgroups because positive-case counts were insufficient for analysis. Future work should evaluate the model prospectively with clinically confirmed outcomes, alongside established risk factors, at prespecified clinical thresholds, and in longitudinal settings to determine whether smartphone PPG can detect physiological change or identify people at risk before conventional diagnosis.

In summary, a foundation model trained on smartphone PPG predicts a broad range of health outcomes, adds information beyond basic demographics, outperforms existing PPG foundation models on smartphone recordings, generalizes to an independent population, and shows similar discrimination across skin tones and smartphone platforms, using brief measurements from a device that billions of people already carry. By extending physiological foundation models to ubiquitous consumer hardware, this work lays the foundation for scalable, low-cost and accessible health assessment beyond the reach of clinical and wearable sensing.

\section{Methods}\label{sec:methods}

\subsection{Data sources and study populations}\label{sec:data-governance}

We combined smartphone photoplethysmography (PPG) recordings from seven datasets: the Multisite Smartphone PPG Cohort (MSPC), Digital Health App Cohort, Online Survey Cohort, Employer Health Program Cohort, Clinic Cohort, Duke DReAMS-2 and Heart Rate Cohort (Supplementary Table~S1). After cohort-specific eligibility filtering, these datasets comprised 66,231 participants, 428,736 acquisition sessions and 607,689 measurements across the training, validation, test and independent test sets (Supplementary Table~S2). Across datasets, the median number of measurements per participant ranged from 1 (IQR, 1--1) in the Online Survey Cohort to 104 (IQR, 54--159) in the Clinic Cohort (Supplementary Table~S2). All participants were adults aged at least 18 years.

Participants were assigned to training (57,740), validation (3,954), test (4,265) or independent test (272), with all recordings from an individual restricted to one split (Supplementary Fig.~S1). Five datasets contributed to model development. MSPC, the Digital Health App Cohort and the Online Survey Cohort provided disjoint training, validation and test subsets; their labeled development participants were used for downstream predictor fitting and selection while held-out test participants were excluded from pretraining, predictor fitting and model selection. The Employer Health Program and Clinic cohorts contributed PPG recordings only to pretraining because health-outcome labels were unavailable for model development.  Duke DReAMS-2 and the Heart Rate Cohort formed the independent test set and were entirely excluded from pretraining, downstream predictor fitting, and model and checkpoint selection.

We selected validation and test participants to balance clinical and demographic characteristics within each cohort. For MSPC, selection was limited to US participants with quality-controlled reference blood pressure and complete required metadata. US-only testing reflected intended future use in the US population. An optimization procedure selected participants to balance the distributions of collection site, blood pressure, age, sex, skin tone, and race/ethnicity. Selected participants were randomly divided between validation and test within groups defined by collection site, systolic blood pressure and skin tone. For the Online Survey and Digital Health App cohorts, selection required an acceptable-quality PPG window, the required demographics, and complete labels for hypertension, diabetes, heart disease, high cholesterol and kidney disease. Eligible participants were split separately within their predominant iOS or Android group. Within each cohort's eligible selection pool, participants were split into training, validation and test subsets in proportions of 80/10/10 for the Online Survey Cohort and 70/10/20 for the Digital Health App Cohort. Participants outside these selection pools were assigned to training. Iterative multilabel stratification \cite{sechidis2011stratification} balanced the core conditions and age--sex groups, with race and BMI as secondary criteria. Digital Health App selection also considered the number of eligible recording sessions since participants had greater variation in the number of measurements.

MSPC was an in-person multisite study in the USA, Cameroon and India (June 2021 to November 2022) that paired smartphone PPG with auscultatory reference blood pressure measured following ISO 81060-2:2018 \cite{iso2018bloodpressure}; 41.5\% of participants had Fitzpatrick skin types 5 or 6. The Online Survey and Digital Health App cohorts enrolled US adults remotely through a survey-respondent platform and a consumer health-research app. The Employer Health Program and Clinic cohorts contributed recordings to pretraining only. In the independent test, Duke DReAMS-2 (NCT06099756) asked patients discharged after hospitalization for diverse diagnoses to record PPG twice daily for 30 days, and the Heart Rate Cohort (NCT06696339) recorded each participant on two iOS and two Android smartphones at five US sites. Full cohort descriptions are given in Supplementary Methods~1.

\subsection{Smartphone PPG acquisition}\label{sec:ppg-acquisition}

\begin{figure}[htbp]
\centering
\includegraphics[width=0.5\textwidth]{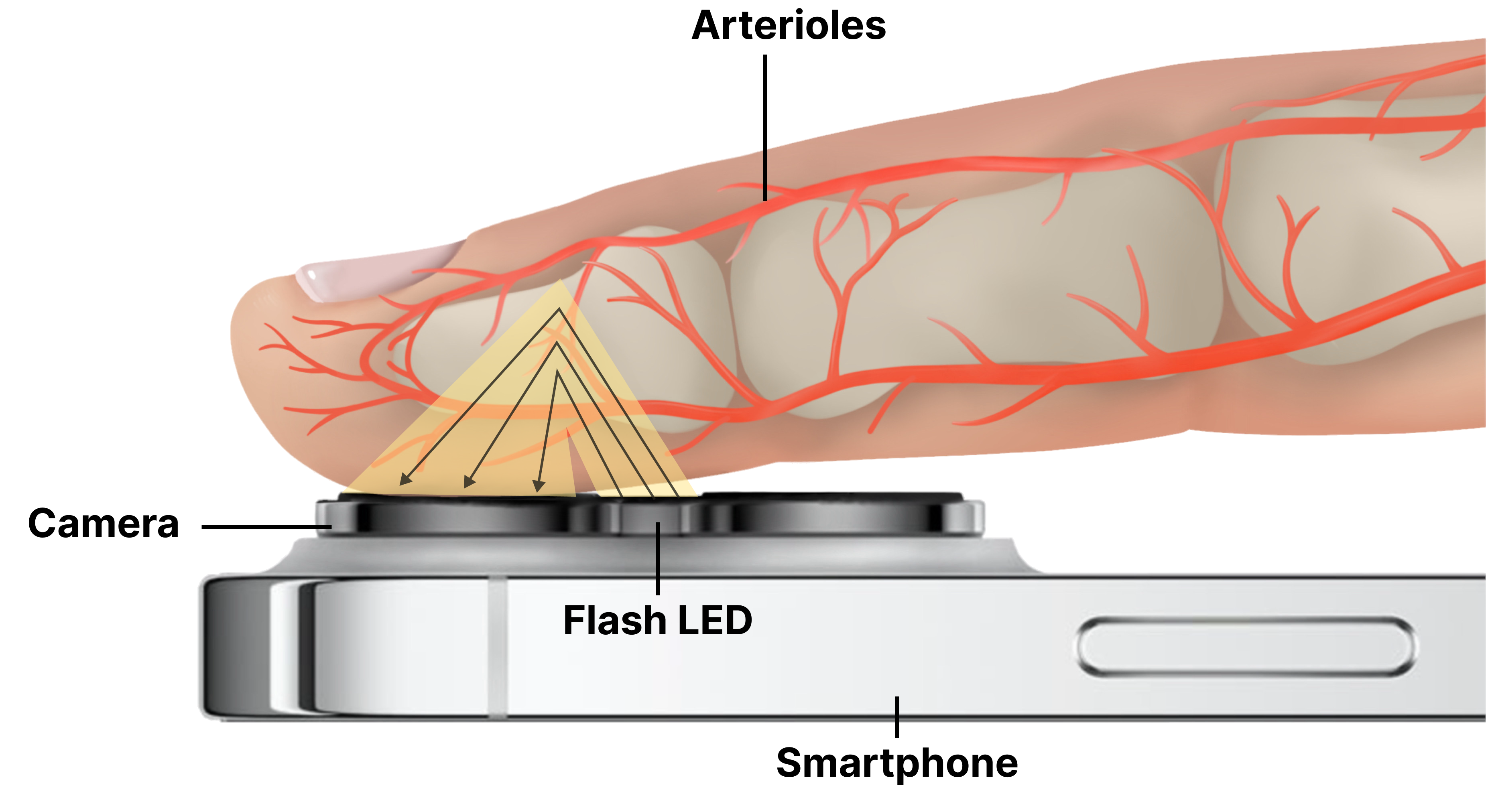}
\caption{Optical acquisition of fingertip PPG with a smartphone. The flash LED illuminates the fingertip, and the adjacent camera detects light returning from the tissue. Pulsatile changes in blood volume modulate the detected intensity, enabling extraction of the PPG waveform. LED: light-emitting diode; PPG: photoplethysmography.}
\label{fig:smartphone-ppg}
\end{figure}

In smartphone PPG, the fingertip is placed over the rear camera with the flash LED turned on, which illuminates the underlying tissue (Fig.~\ref{fig:smartphone-ppg}). Pulsatile changes in blood volume during the cardiac cycle alter light absorption and scattering within the tissue, modulating the light that returns to the camera. Proprietary iOS and Android apps were developed to acquire PPG signals on a smartphone. A single-channel PPG waveform was obtained by averaging the red-channel pixel intensities in each video frame and tracking their variation over time. The acquisition systems collected video at nominal rates of 120 frames per second on iOS and 30 or 60 frames per second on Android, depending on the capabilities of the device (Supplementary Table~S4). 

Acquiring high-quality PPG signals in real-world settings can be challenging due to differences in smartphone models, skin tone, ambient lighting, and hand positioning. To account for this variability, a proprietary camera calibration algorithm was developed to adjust camera settings such as exposure duration, light sensitivity (ISO), and flash brightness for each measurement, to achieve a predefined light intensity at the camera. This calibration supported consistent acquisition of high-quality PPG signals across smartphone models and measurement conditions.

In MSPC, repeated reference blood pressure measurements were interleaved with three approximately two-minute smartphone recordings, each acquired using a different iPhone. Each session yielded six or seven approximately 20-second measurements acquired under successive camera-sensitivity settings, allowing up to 21 measurements across the three sessions. Reference blood pressure for each recording was obtained from the adjacent auscultatory measurements. For all other datasets, measurements were 30-second recordings. Multiple measurements could be collected consecutively within the same session.

\subsection{Signal preprocessing and quality control}\label{sec:preprocessing}

Waveforms were resampled to 120\,Hz when required, aligned to a common pulse polarity, and processed with a fourth-order zero-phase Butterworth bandpass filter (0.5--15\,Hz). Ten-second windows were extracted at one-second intervals and standardized to zero mean and unit variance before representation extraction. Signal quality was assessed using autocorrelation-based measures of pulse periodicity.

The same signal-quality threshold was applied to all validation and test splits. Windows failing this threshold were excluded from validation and testing, recordings with no passing windows were omitted from those splits, and participants with no passing window were excluded. Participants in the test and independent test sets were additionally required to have age, sex and BMI available, so that the Demographics, PPG and Demographics + PPG models were evaluated on the same participants.

Pretraining samples were not excluded by the signal-quality threshold. We used the same signal quality score to derive quality weights for windows, recordings, and participants, preferentially sampling higher-quality data while retaining lower-quality eligible examples. Training began with pairs of high-quality windows and progressively transitioned to the full quality-weighted sampling distribution. This curriculum gradually introduced noisier examples while maintaining a preference for cleaner signals throughout training.

Pretraining participants were required to have sufficient eligible waveform data to form two distinct views. When only one eligible parent measurement was available, positive-pair windows were required to be non-overlapping. Label availability did not determine eligibility for contrastive pretraining. When auxiliary task labels were unavailable, the corresponding terms were excluded from the batch loss calculation.

\subsection{Foundation-model architecture and pretraining}\label{sec:ssl-pretraining}

The representation model consisted of one-dimensional ConvNeXt-style convolutional layers \cite{liu2022convnet}, temporal self-attention, and global temporal pooling. Each input window was mapped to a 256-dimensional representation, which was passed through a projection network to a 128-dimensional space for contrastive learning. Downstream prediction used the representation preceding the projection network.

The principal pretraining objective was participant-level contrastive learning. Positive pairs consisted of windows from the same participant, preferentially sampled from different smartphone models or distinct measurements; windows from different participants formed the negative examples. Participant sampling was stratified across development sources to limit domination by individuals contributing many recordings. Independent signal augmentations, including stochastic temporal masking, were applied to the paired inputs during training.

The objective combined symmetric InfoNCE contrastive loss \cite{oord2018representation} and Kozachenko--Leonenko (KoLeo) regularization \cite{kozachenko1987sample,sablayrolles2019spreading}. An exponential-moving-average target network provided representations for the contrastive objective \cite{he2020momentum}. Auxiliary age and waveform-derived heart-rate prediction losses were included during pretraining; the age objective used reported age, and the heart-rate target was derived from the waveform itself. No health-condition labels were used during pretraining. Training used the AdamW optimizer \cite{loshchilov2019decoupled} for 25,000 updates with minibatches of 256 participant pairs.

Checkpoints were selected by minimizing mean absolute error (MAE) for age prediction in the internal validation subset of the development cohort, comprising MSPC, Online Survey and Digital Health App participants. The selected online encoder was frozen for downstream evaluation. No results from Duke DReAMS-2 or the Heart Rate Cohort were used to select the representation model or its downstream predictors.

\subsection{Outcome definitions}\label{sec:phenotype-definitions}

We evaluated 40 binary outcomes, including medical conditions, procedures, medication use, smoking status and three demographic characteristics (Supplementary Table~S5). Medical histories came from study questionnaires in MSPC, the Heart Rate Cohort, the Online Survey Cohort and the Digital Health App Cohort, and from electronic health records (EHRs) in Duke DReAMS-2; the Employer Health Program and Clinic cohorts contributed no labels. A history-based label was positive if a prior diagnosis was reported or documented in the EHR, and unavailable outcomes were treated as missing. Heart disease was a composite of coronary artery disease, myocardial infarction (MI), cardiomyopathy, heart failure, arrhythmia or atrial fibrillation. High blood pressure status, available only in MSPC, was defined as mean reference systolic blood pressure $\geq 140$\,mmHg or diastolic $\geq 90$\,mmHg across eligible observations. Additional details on outcome definitions are given in Supplementary Methods~2.

\subsection{Downstream prediction and baseline models}\label{sec:downstream-probing}

The frozen encoder produced one representation for each eligible 10-second window. Representations were averaged within each measurement, session, or participant to create a single feature vector for prediction. Only windows passing the same autocorrelation threshold were used for probe fitting and evaluation, with equal participant weights.

For binary outcomes, separate L2-regularized logistic regression models were fitted to the participant representations. For chronological age, a ridge regression model was fitted and its predictions were used to evaluate discrimination of age at least 50 years. Features were standardized using development participants. The inverse regularization strength was selected separately for each outcome and model by maximizing AUROC in the pooled internal validation subset. Final models were refitted using labeled MSPC development, Online Survey and Digital Health App participants in the combined development cohort and applied unchanged to the test and independent test sets, without test-set-specific fitting.

Three primary models were compared for each outcome. The Demographics model used age, sex, and body mass index (BMI) to predict medical and lifestyle outcomes. The PPG model used the participant representation alone, and the Demographics + PPG model used age, sex and BMI concatenated with the participant representation. All three used L2-regularized logistic regression with the same standardization, regularization grid, selection procedure and internal training and validation subsets of the development cohort. Demographic comparisons excluded the age, sex, and BMI prediction tasks. Participants with missing outcomes or required demographic covariates were excluded from the corresponding analysis; no missing covariates were imputed.

We compared the smartphone PPG representation with PaPaGei-S (reported as PaPaGei) and Pulse-PPG \cite{pillai2025papagei,saha2025pulse}. Both baselines used frozen public pretrained weights, the same selected 10-second smartphone windows and the same linear-probe fitting procedure as our PPG model. Preprocessing details are given in Supplementary Methods~3.

\subsection{Statistical analysis}\label{sec:statistical-methods}

The primary metric was participant-level AUROC, calculated from one prediction score per participant and outcome, separately for the test set and the independent test. AUROC and sensitivity estimates required at least five positive participants per outcome and evaluation population. Performance across outcomes was summarized as the unweighted mean of AUROCs. Comparisons with the Demographics model excluded the three demographic outcomes, leaving 37 non-demographic outcomes in the test set and 19 in the independent test; cross-population comparisons used the same 19 outcomes in both. The six core conditions (hypertension, diabetes, heart disease, high cholesterol, kidney disease and high blood pressure status) were prespecified as primary outcomes based on their prevalence and contribution to morbidity and mortality \cite{gbd2019diseases,gbd2019riskfactors}; high blood pressure status was available only in the test set. Comparisons with PaPaGei and Pulse-PPG used the same six core conditions in the test set and five in the independent test. Two-sided, unadjusted $P$ values for the primary core-mean comparisons were calculated as twice the smaller proportion of paired bootstrap mean AUROC differences on either side of zero, using 2,000 valid participant-level draws without an add-one correction. Zero-tail results were conservatively reported as $P<0.002$. No multiplicity adjustment was applied across secondary outcomes.

All bootstrap confidence intervals were 95\% percentile intervals from 2,000 participant-level resamples, with the encoder and prediction models held fixed. Resamples were shared across conditions and models, so means and paired differences between models were recalculated within each resample, preserving within-participant correlation. For the core conditions, we also report the McClish-standardized partial AUROC \cite{mcclish1989analyzing} over false-positive rates of 0--0.10 and average precision (Supplementary Table~S11).

Cohort-stratified AUROC was calculated within each contributing cohort and combined across cohorts weighted by the number of positive participants. Confidence intervals for this analysis used participant bootstrap resamples stratified by cohort, paired across models (Supplementary Table~S9). To assess discrimination beyond demographic composition, participants were grouped jointly by five-year age band from 18 years, sex, and BMI ($[0, 25)$, $[25, 30)$, $[30, \infty)$\,kg/m$^2$). AUROC was calculated within each group containing both positive and negative participants and combined across groups weighted by the number of positives (Supplementary Table~S10).

Subgroup analyses examined age, sex, BMI, race/ethnicity and skin tone (Fitzpatrick skin-type scale \cite{fitzpatrick1988validity}). Subgroup means used a fixed set of core conditions within each subgroup axis and evaluation set, requiring at least five positives per condition in each level and at least four conditions in the test set or three in the independent test. Differences from the reference level used bootstrap resampling stratified within levels (Supplementary Tables~S16 and S17). Subgroup comparisons are descriptive.

Platform comparisons (Android minus iOS) used the mean AUROC across the five core conditions other than high blood pressure status, in the Online Survey and Digital Health App test cohorts (MSPC enrolled iOS only). Because iOS and Android users differed in composition, we applied overlap weighting \cite{li2018balancing}: for each condition, logistic models of iOS use (age, sex, BMI, the other four conditions and cohort) were fitted separately in cases and controls. When either platform had fewer than 30 participants within a case or control stratum, the model for that stratum included only age, sex and cohort. The propensity score $e$ was defined as the estimated probability of using iOS; iOS participants received weight $1-e$ and Android participants $e$, and weighted AUROC was calculated by weighting each case--control pair by the product of the two participants' weights. Within-participant comparisons used Heart Rate Cohort participants with QC-passing measurements on both platforms. Equal numbers of measurements were sampled from each platform for each participant, predictions were averaged within platform, and AUROCs were averaged over 200 repetitions. Confidence intervals used paired participant bootstrap.

Operating points used the lowest score achieving a false-positive rate of at most 10\%. For Supplementary Table~S12 and the elevated blood pressure analysis, model-specific cutoffs were selected in the validation set and applied unchanged at evaluation. For Supplementary Tables~S13 and S14, cutoffs were selected separately for each model within the population evaluated, so that models were compared at approximately 90\% specificity. The elevated blood pressure analysis included MSPC test participants without a reported hypertension diagnosis and used each model's high blood pressure status scores; enrichment was defined as positive predictive value divided by subgroup prevalence. Sensitivity, specificity and predictive values used 95\% Wilson confidence intervals, treating cutoffs as fixed. For paired sensitivity differences, 95\% percentile CIs were calculated from 2,000 participant-level bootstrap resamples shared across models, recomputing the sensitivity difference within each resample with cutoffs held fixed.

Calibration was assessed using the original PPG probabilities. Calibration plots grouped participants into ten equal-count bins, with Wilson confidence intervals for observed proportions. Calibration intercepts and slopes \cite{vancalster2019calibration} were estimated from individual predictions by logistic regression of the outcome on $\operatorname{logit}(p)$, with the slope fixed at 1 for the intercept and estimated freely for the slope (ideal values 0 and 1), with Wald confidence intervals.

For decision-curve analysis \cite{vickers2006decision}, probabilities were recalibrated using Platt scaling \cite{platt2000probabilistic} fitted separately for each condition and model in the validation set and applied unchanged to the test set. Decision curves used these probabilities at threshold probabilities $p_t$ of 1--30\%, with net benefit $[\mathrm{TP}-\mathrm{FP}\,p_t/(1-p_t)]/N$; incremental net benefit of Demographics + PPG over Demographics was expressed per 100 participants. Pointwise 95\% percentile CIs for incremental net benefit were calculated from 2,000 paired participant-level bootstrap resamples, recalculating the net-benefit difference within each shared resample with the prediction and calibration models and threshold probabilities held fixed.

For the measurement-count analysis, MSPC + Digital Health App included participants with at least ten eligible measurements and the independent test included those with at least five. These minimums were chosen to retain sufficient participants in each test set for the analysis. For each measurement count, measurements were sampled without replacement within each participant over 200 repetitions, predictions were averaged across the selected measurements, and AUROCs were averaged across repetitions and compared with predictions using all available measurements. Confidence intervals were obtained by bootstrapping participants and reselecting measurements within each resample.

Analyses used Python 3.12.10, PyTorch 2.8.0 and scikit-learn 1.7.2.

\subsection{Statistics and reproducibility}\label{sec:statistics-reproducibility}

No sample-size calculation was performed for the present analysis. Sample sizes were determined by the availability of eligible data from the seven source cohorts. Data were partitioned at the participant level, and participants in both test populations were excluded from model training and selection. Exclusions and final sample sizes are reported in Supplementary Fig.~S1 and Supplementary Tables~S2--S3. The six core conditions were prespecified as primary outcomes. AUROCs were calculated at the participant level, with confidence intervals obtained by participant-level bootstrap resampling. Subgroup comparisons were descriptive. Further information on research design is available in the Nature Portfolio Reporting Summary linked to this article.

\backmatter

\bmhead{Supplementary information}

See the accompanying Supplementary Information for additional details and supporting results.

\bmhead{Data availability}
Participant-level smartphone PPG recordings and associated demographic and clinical data are not publicly available because they are subject to privacy protections and data-use agreements. Requests for de-identified data, stating the requester's affiliation, the data requested and the intended use, may be directed to the corresponding author, Dr. Matt Whitehill. Requests will be reviewed by the relevant study teams and data custodians in accordance with participant consent and applicable approvals and agreements; where permitted, access is expected within approximately 3 months and is subject to a data-use agreement. Aggregate results supporting the findings are reported in this article and its Supplementary Information.

\bmhead{Code availability}

Code for the statistical analyses is available at \url{https://github.com/measure-labs/foundation_model_publication_code}. The trained encoder and training code are proprietary and are not publicly available.

\bmhead{Author contributions}

M.W., R.Y., M.F., L.G., and J.M. conceived the study and developed the research strategy. M.W., R.Y., M.F., L.G., and Y.M. performed data engineering and developed the machine learning methods. E.C. and A.T. developed the mobile software and algorithms. S.M. led the general data collection effort. P.F., V.R., and L.W. led data collection for the Duke DReAMS-2 cohort. M.W. drafted the manuscript. 

\bmhead{Competing interests}

M.W., R.Y., M.F., S.M., E.C., Y.M., A.T., J.M., and L.G. are employed by PreemptiveAI, Inc., hold stock in the company, or both. Duke authors declare no competing interests. PreemptiveAI, Inc. funded data collection for all datasets used in this study. The Clinic Cohort was collected at a medical practice managed by PreemptiveAI. The Digital Health App and Employer Health Program cohorts were collected through commercial agreements between PreemptiveAI and the program operators.

\bmhead{Acknowledgements}

We thank Amelia Nathan, Jen Zhou, Lelo Gemtessa, Winta Kassaye, and Marika Bierma for their contributions to the large-scale data collection effort that made this study possible. We are also grateful to the other PreemptiveAI employees for their hard work and dedication in supporting data collection in the field. We also thank Justin Kaufman, Vadim Ahmerov, and Yagiz Senal for their work on the development of the smartphone app, and Charley Crissman for assistance with data and backend engineering review. We thank the users and study participants who contributed to product development and research. We also thank our partner organizations for their support of data collection.

\begingroup
\setlength{\bibsep}{0.5em}
\bibliography{sn-bibliography}
\endgroup

\end{document}


\begin{center}
{\Large Supplementary Information\par}
\smallskip
A Smartphone Photoplethysmography Foundation Model for Multidimensional Health Assessment
\end{center}

\section*{\raggedright Supplementary Methods 1: Cohort descriptions}

MSPC contributed 6,912 retained participants from a multisite, in-person study conducted in the USA, Cameroon and India from June 2021 to November 2022. The study enrolled participants through community and outpatient settings and paired smartphone PPG and pulse-oximetry waveforms with auscultatory reference blood pressure and continuous electrocardiography (ECG). Participants completed a demographic and health-history questionnaire alongside the physiological measurements. Reference blood pressure measurements followed the ISO 81060-2:2018 protocol \maincite{main-iso2018bloodpressure}, with trained operators and independent review of recorded auscultatory readings. Recruitment emphasized demographic, skin-tone and clinical diversity: among retained participants with the corresponding data available, 43.2\% were Black or African American, 41.5\% had Fitzpatrick skin types 5 or 6, and 13.0\% had type 6.

The Online Survey Cohort contributed 53,563 retained participants recruited through a US online survey-respondent platform from July 2023 to October 2024. English-speaking adults completed a brief health questionnaire and one or more smartphone PPG measurements remotely. The Digital Health App Cohort contributed 4,455 retained participants recruited through a US consumer health-research app from April 2025 to September 2026. App members opted in to record daily smartphone PPG measurements and complete health-history surveys remotely. The Employer Health Program Cohort contributed 376 retained participants enrolled in a US employer-sponsored care-management program for hypertension, prediabetes or diabetes from January 2024 to January 2026. Their smartphone PPG recordings were used for pretraining; no health-history labels from this cohort were used to fit downstream predictors. The Clinic Cohort contributed 653 retained patients of a US virtual clinic serving predominantly Medicare-age adults, with recordings collected from August 2025 to September 2026. Clinic EHR health labels had not been mapped and integrated into the data pipeline when the model was developed, so these recordings were used only for pretraining.

Duke DReAMS-2 (Discharge Readmission Analysis and Management in Sepsis; ClinicalTrials.gov identifier NCT06099756) contributed 153 retained participants, with PPG collected at hospital discharge and during follow-up within the Duke University Health System from September 2023 to May 2024. Although DReAMS-2 focused on sepsis, we used its adaptive platform to broaden enrollment to patients with diverse principal diagnoses for hospitalization. Participants were asked to record PPG twice daily for 30 days after discharge using their personal smartphone (iOS or Android). Health labels were obtained from the EHR. Evaluation included all recordings meeting the signal-quality and demographic-completeness criteria described in the main Methods. The Heart Rate Cohort contributed 119 retained participants from the study \textit{Assessment of Heart Rate Measurement Accuracy for the PreemptiveAI SDK in Adults} (ClinicalTrials.gov identifier NCT06696339). Adults were recruited at five sites in California and Washington State during October 3--11, 2024 and August 20--26, 2025. The protocol included eight measurements per participant, with two measurements from each of four smartphones (two iOS and two Android) and simultaneous pulse oximetry and ECG. Health-history questionnaires were completed in person. Together, Duke DReAMS-2 and the Heart Rate Cohort provided the 272 independent-test participants.

Across all sources, cohort-specific eligibility criteria retained 66,231 of 66,425 participants and 607,689 of 676,670 measurements. The training split retained 539,372 of 539,528 measurements and 57,740 of 57,836 participants; 96 participants were excluded because they could not provide a usable pair. Supplementary Fig.~S1 shows participant assignment and exclusions; Supplementary Table~S2 reports retained counts by data source.

\section*{\raggedright Supplementary Methods 2: Additional details on outcome definitions}

This section provides additional details on medication use, cardiac procedure histories and reported pregnancy complications, supplementing the outcome definitions in the main Methods.

Blood pressure medication use was defined as self-reported use of any medication for high blood pressure. The research team classified MSPC medication lists into angiotensin-converting enzyme (ACE) inhibitors, angiotensin receptor blockers (ARBs), beta blockers, calcium-channel blockers and diuretics. Heart surgery history was evaluated only in MSPC. Participants were asked, ``Have you had any heart surgeries or procedures such as bypass surgery, stent placement, or valve replacement?'' Heart surgery and stent placement were scored as separate outcomes. Pacemaker implantation was assessed in a separate question. Pregnancy complications referred to reported complications in past pregnancies.

\vspace{-\baselineskip}
\section*{\raggedright Supplementary Methods 3: Comparison with existing PPG foundation models}

We additionally evaluated PaPaGei-S (reported as PaPaGei) \maincite{main-pillai2025papagei} and Pulse-PPG \maincite{main-saha2025pulse}. PaPaGei-S uses morphology-aware self-supervised learning on clinical and sleep-monitoring PPG, and Pulse-PPG was pretrained on wearable PPG collected during daily life. We used the authors' released \texttt{papagei\_s.pt} checkpoint (Zenodo record 13983110, version 1) and the \texttt{checkpoint\_best.pkl} checkpoint from \texttt{pulseppg\_model\_weights.zip} (Zenodo record 17345536, version 4), respectively. Checkpoint SHA-256 digests were verified, weights were loaded strictly, and all encoder parameters were frozen with inference in evaluation mode. We extracted the 512-dimensional encoder representation from PaPaGei-S and the 512-dimensional temporally max-pooled representation from Pulse-PPG.

Preprocessing was based on the published methods and released reference implementations, with adaptations for smartphone PPG signals. Both baselines used the same 10-second, 120\,Hz windows as the smartphone PPG model, ensuring that encoder comparisons used identical recorded intervals. For both PaPaGei-S and Pulse-PPG, the stored smartphone PPG waveforms were inverted to correct camera-signal polarity.

For PaPaGei-S, we followed the processing order in Section 4.1 of the PaPaGei paper: filtering, 10-second segmentation, segment-level z-scoring and resampling to 125\,Hz \maincite{main-pillai2025papagei}. Filtering and smoothing followed the released GitHub implementation, \texttt{preprocessing/ppg.py}, and its pyPPG dependency. We prioritized this general published sequence over the dataset-specific PPG-BP example notebook, which normalizes before filtering and pads short recordings. Our smartphone adapter used complete benchmark-selected windows without padding and resampled them from 120 to 125\,Hz using polyphase FIR resampling, yielding 1,250 samples per window at the published input sampling rate.

For Pulse-PPG, we followed the authors' GitHub preprocessing scripts for the clinical PPG-BP and sleep-disordered breathing (SDB) datasets, normalizing the full valid recording before filtering and smoothing \maincite{main-saha2025pulse}. We cropped the benchmark-selected 10-second windows before polyphase FIR resampling from 120 to 50\,Hz, producing 500 samples per window. This differed from the upstream SDB script, which resamples the recording before segmentation: cropping first preserved the benchmark's window coordinates in the original 120\,Hz signal, while resampling matched the encoder's 50\,Hz input rate.

Participant representations from each baseline were used alone as features for the same outcome-specific linear-probe fitting procedure, with the same feature aggregation, standardization, regularization grid, development participants and validation-based selection procedure described in the main Methods. Only the downstream probes were fitted on our data, and the fitted pipelines were applied unchanged to both evaluation sets.

\clearpage
\begingroup
\begin{table}[!htb]
\centering
\makebox[\linewidth][c]{\begin{minipage}{185mm}
\setlength{\belowcaptionskip}{6pt}
\caption{Data sources.}\label{tab:data-sources}
\centering\fontsize{9}{10}\selectfont
\setlength{\tabcolsep}{2pt}\renewcommand{\arraystretch}{1.12}
\begin{tabular}{@{}>{\raggedright\arraybackslash}m{32mm}>{\raggedright\arraybackslash}m{27mm}>{\raggedright\arraybackslash}m{17mm}>{\raggedright\arraybackslash}m{22mm}>{\raggedright\arraybackslash}m{\dimexpr\linewidth-119mm-10\tabcolsep\relax}>{\raggedright\arraybackslash}m{21mm}@{}}
\toprule
Dataset & Setting & Country & Collection period & Recruitment and eligibility & Health labels \\
\midrule
\multicolumn{6}{@{}l}{\textbf{Development and test}} \\*
\addlinespace[2pt]
\suppdataset{MSPC} & In-person multisite study & USA, Cameroon, India & Jun 2021--Nov 2022 & Community and outpatient recruitment & Questionnaire \\
\addlinespace[3pt]
\suppdataset{Digital Health App Cohort} & Consumer health-research app & USA & Apr 2025--Sep 2026 & App members who opted in & Questionnaire \\
\addlinespace[3pt]
\suppdataset{Online Survey Cohort} & Online survey-panel recruitment & USA & Jul 2023--Oct 2024 & English-speaking survey respondents & Questionnaire \\
\addlinespace[3pt]
\midrule[0.8pt]
\addlinespace[4pt]
\multicolumn{6}{@{}l}{\textbf{Development-only}} \\*
\addlinespace[2pt]
\suppdataset{Employer Health Program Cohort} & Employer care-management program & USA & Jan 2024--Jan 2026 & Participants with hypertension, prediabetes or diabetes & None \\
\addlinespace[3pt]
\suppdataset{Clinic Cohort} & Virtual clinic, predominantly Medicare-age & USA & Aug 2025--Sep 2026 & Clinic patients & None \\
\addlinespace[3pt]
\midrule[0.8pt]
\addlinespace[4pt]
\multicolumn{6}{@{}l}{\textbf{Independent test}} \\*
\addlinespace[2pt]
\suppdataset{Duke DReAMS-2} & Hospital discharge and follow-up study & USA & Sep 2023--May 2024 & Patients discharged after medical or surgical hospitalization ($\geq48$~h); smartphone users & EHR \\
\addlinespace[3pt]
\suppdataset{Heart Rate Cohort} & In-person, five sites (CA, WA) & USA & Oct 3--11, 2024; Aug 20--26, 2025 & In-person recruitment & Questionnaire \\
\addlinespace[3pt]
\bottomrule\end{tabular}
\par\smallskip
\begin{minipage}{\linewidth}
\fontsize{8.5}{10}\selectfont
All participants were aged $\geq18$ years. MSPC: Multisite Smartphone PPG Cohort; PPG: photoplethysmography. EHR: electronic health records. CA: California; WA: Washington. Employer Health Program and Clinic data were used only for self-supervised pretraining. Split-specific eligibility is shown in Supplementary Fig.~S1.
\end{minipage}
\end{minipage}}\end{table}
\endgroup

\clearpage
\begingroup
\begin{table}[!htb]
\centering\makebox[\linewidth][c]{\begin{minipage}{190mm}
\caption{Participants, sessions and measurements by data source after filtering.}\label{tab:source-counts}
\centering\fontsize{9}{10}\selectfont
\setlength{\tabcolsep}{2pt}\renewcommand{\arraystretch}{1.12}
\begin{tabular}{@{}>{\raggedright\arraybackslash}m{42mm}*{5}{>{\centering\arraybackslash}m{\dimexpr(\linewidth-42mm-10\tabcolsep)/5\relax}}@{}}
\toprule
Dataset & Participants & Sessions & Measurements & \shortstack{Sessions\\per participant,\\median [IQR]} & \shortstack{Measurements\\per participant,\\median [IQR]} \\
\midrule
\multicolumn{6}{@{}l}{\textbf{Development and test}} \\*
\addlinespace[2pt]
\suppdataset{MSPC} & 6,912 & 19,621 & 120,011 & \shortstack{3.0\\{[3.0--3.0]}} & \shortstack{18.0\\{[15.0--21.0]}} \\
\addlinespace[3pt]
\suppdataset{Digital Health App Cohort} & 4,455 & 253,817 & 305,009 & \shortstack{15.0\\{[4.0--69.0]}} & \shortstack{19.0\\{[5.0--83.0]}} \\
\addlinespace[3pt]
\suppdataset{Online Survey Cohort} & 53,563 & 56,024 & 71,694 & \shortstack{1.0\\{[1.0--1.0]}} & \shortstack{1.0\\{[1.0--1.0]}} \\
\addlinespace[3pt]
\midrule[0.8pt]
\addlinespace[4pt]
\multicolumn{6}{@{}l}{\textbf{Development-only}} \\*
\addlinespace[2pt]
\suppdataset{Employer Health Program Cohort} & 376 & 22,827 & 26,191 & \shortstack{37.5\\{[10.8--106.2]}} & \shortstack{42.5\\{[11.8--115.2]}} \\
\addlinespace[3pt]
\suppdataset{Clinic Cohort} & 653 & 72,365 & 80,365 & \shortstack{100.0\\{[51.0--151.0]}} & \shortstack{104.0\\{[54.0--159.0]}} \\
\addlinespace[3pt]
\midrule[0.8pt]
\addlinespace[4pt]
\multicolumn{6}{@{}l}{\textbf{Independent test}} \\*
\addlinespace[2pt]
\suppdataset{Duke DReAMS-2} & 153 & 3,282 & 3,618 & \shortstack{13.0\\{[2.0--33.0]}} & \shortstack{14.0\\{[2.0--35.0]}} \\
\addlinespace[3pt]
\suppdataset{Heart Rate Cohort} & 119 & 800 & 801 & \shortstack{8.0\\{[6.0--8.0]}} & \shortstack{8.0\\{[6.0--8.0]}} \\
\addlinespace[3pt]
\midrule
\addlinespace[2pt]
\textbf{All datasets} & 66,231 & 428,736 & 607,689 & --- & --- \\
\bottomrule\end{tabular}
\par\smallskip
\begin{minipage}{\linewidth}\fontsize{8.5}{10}\selectfont
Counts and per-participant summaries combine retained participants and recordings across splits after split-specific filtering (Supplementary Fig.~S1). MSPC: Multisite Smartphone PPG Cohort; PPG: photoplethysmography. Each participant belongs to one split. IQR denotes the interquartile range (25th--75th percentiles); dashes indicate unreported overall quantiles. A session is an acquisition episode; a measurement is a stored waveform segment within it. MSPC sessions yielded six or seven measurement segments, allowing up to 21 across three sessions. Employer Health Program and Clinic data were used only for self-supervised pretraining.
\end{minipage}\end{minipage}}\end{table}
\endgroup

\clearpage
\begin{figure}[!htb]
\centering
\includegraphics[width=\textwidth]{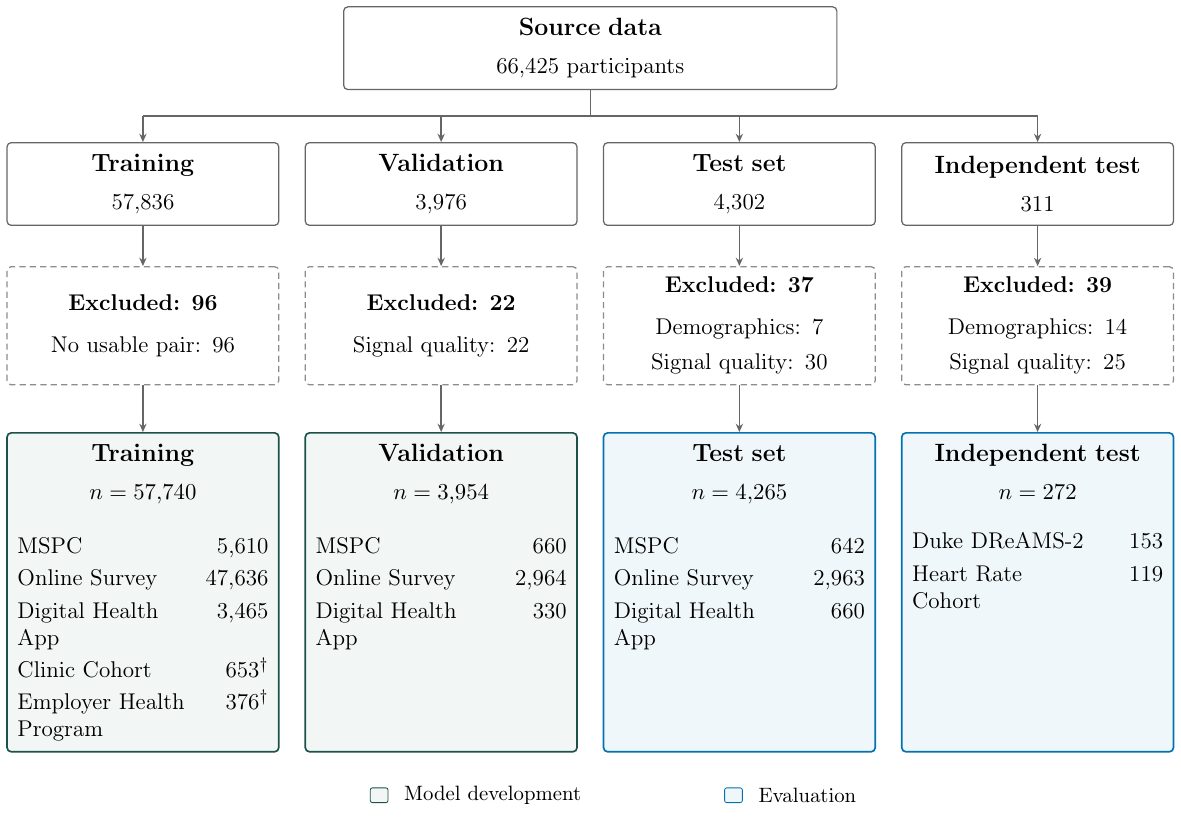}
\caption{Participant flow.
Each participant's recordings remained in one of four splits: training, validation, test or independent test. Training required two measurements or one measurement with two non-overlapping 10-s windows (a usable pair), without signal-quality filtering. Validation and both test populations required at least one window passing the signal-quality filter. Both test populations also required age, sex and BMI so all models were evaluated on the same participants. \textsuperscript{\textdagger}Self-supervised pretraining only. BMI: body mass index; MSPC: Multisite Smartphone PPG Cohort; PPG: photoplethysmography.}
\label{fig:participant-flow}
\end{figure}

\clearpage
\begin{table}[!htb]
\caption{Participant characteristics by dataset split.}\label{tab:participant-characteristics-detailed}
\centering\fontsize{9}{11}\selectfont
\setlength{\tabcolsep}{2pt}
\renewcommand{\arraystretch}{1.0}
\begin{tabular*}{\linewidth}{@{\extracolsep{\fill}}>{\raggedright\arraybackslash}p{42mm}*{4}{>{\centering\arraybackslash}p{\dimexpr(\linewidth-42mm-8\tabcolsep)/4\relax}}@{}}
\toprule
\textbf{Characteristic} & \shortstack{\textbf{Training}\\$N=57{,}740$} & \shortstack{\textbf{Validation}\\$N=3{,}954$} & \shortstack{\textbf{Test set}\\$N=4{,}265$} & \shortstack{\textbf{Independent}\\\textbf{test}\\$N=272$} \\
\midrule
\textbf{Age, years}, $n$ & 55,030 & 3,953 & 4,265 & 272 \\
\raisebox{4pt}{\quad Median [IQR]} & \shortstack{37.0\\{[28.0--48.0]}} & \shortstack{38.0\\{[28.0--51.0]}} & \shortstack{38.0\\{[28.0--52.0]}} & \shortstack{45.5\\{[33.0--59.0]}} \\
\addlinespace[2pt]
\textbf{BMI, kg/m$^2$}, $n$ & 53,554 & 3,951 & 4,265 & 272 \\
\raisebox{4pt}{\quad Median [IQR]} & \shortstack{26.6\\{[22.8--32.2]}} & \shortstack{27.3\\{[23.3--32.6]}} & \shortstack{27.4\\{[23.2--32.7]}} & \shortstack{27.2\\{[23.7--33.6]}} \\
\addlinespace[2pt]
\textbf{Sex}, $n$ & 55,299 & 3,954 & 4,265 & 272 \\
\quad Female & 32,632 (59.0\%) & 2,414 (61.1\%) & 2,645 (62.0\%) & 138 (50.7\%) \\
\quad Male & 22,667 (41.0\%) & 1,540 (38.9\%) & 1,620 (38.0\%) & 134 (49.3\%) \\
\addlinespace[2pt]
\textbf{Race and ethnicity}, $n$ & 54,655 & 3,952 & 4,264 & 268 \\
\quad Black or African American & 12,113 (22.2\%) & 947 (24.0\%) & 972 (22.8\%) & 100 (37.3\%) \\
\quad Hispanic or Latino & 6,701 (12.3\%) & 527 (13.3\%) & 625 (14.7\%) & 18 (6.7\%) \\
\quad South Asian & 1,751 (3.2\%) & 70 (1.8\%) & 37 (0.9\%) & 10 (3.7\%) \\
\quad East Asian & 1,948 (3.6\%) & 207 (5.2\%) & 231 (5.4\%) & 15 (5.6\%) \\
\quad White & 33,245 (60.8\%) & 2,305 (58.3\%) & 2,489 (58.4\%) & 126 (47.0\%) \\
\quad Other/Declined & 3,022 (5.5\%) & 224 (5.7\%) & 278 (6.5\%) & 15 (5.6\%) \\
\addlinespace[2pt]
\textbf{Skin-tone category}, $n$ & 5,606 & 660 & 642 & 266 \\
\quad Fitzpatrick 1 & 236 (4.2\%) & 39 (5.9\%) & 51 (7.9\%) & 58 (21.8\%) \\
\quad Fitzpatrick 2 & 1,134 (20.2\%) & 177 (26.8\%) & 165 (25.7\%) & 72 (27.1\%) \\
\quad Fitzpatrick 3 & 640 (11.4\%) & 86 (13.0\%) & 88 (13.7\%) & 27 (10.2\%) \\
\quad Fitzpatrick 4 & 1,284 (22.9\%) & 60 (9.1\%) & 78 (12.1\%) & 30 (11.3\%) \\
\quad Fitzpatrick 5 & 1,587 (28.3\%) & 195 (29.5\%) & 191 (29.8\%) & 48 (18.0\%) \\
\quad Fitzpatrick 6 & 725 (12.9\%) & 103 (15.6\%) & 69 (10.7\%) & 31 (11.7\%) \\
\addlinespace[2pt]
\textbf{Operating system}, $n$ & 57,147 & 3,954 & 4,265 & 272 \\
\quad iOS & 37,075 (64.9\%) & 2,926 (74.0\%) & 3,194 (74.9\%) & 200 (73.5\%) \\
\quad Android & 20,109 (35.2\%) & 1,031 (26.1\%) & 1,073 (25.2\%) & 178 (65.4\%) \\
\addlinespace[2pt]
\multicolumn{5}{@{}l}{\textbf{Core conditions, positive (\%)}} \\
\quad \raisebox{4pt}{Hypertension} & \shortstack{26.2\%\\{\fontsize{8}{9}\selectfont 14,206/54,316}} & \shortstack{28.5\%\\{\fontsize{8}{9}\selectfont 1,125/3,954}} & \shortstack{27.8\%\\{\fontsize{8}{9}\selectfont 1,184/4,265}} & \shortstack{38.2\%\\{\fontsize{8}{9}\selectfont 104/272}} \\
\addlinespace[2pt]
\quad \raisebox{4pt}{Diabetes} & \shortstack{10.3\%\\{\fontsize{8}{9}\selectfont 5,581/54,436}} & \shortstack{10.0\%\\{\fontsize{8}{9}\selectfont 395/3,954}} & \shortstack{10.2\%\\{\fontsize{8}{9}\selectfont 437/4,265}} & \shortstack{23.9\%\\{\fontsize{8}{9}\selectfont 65/272}} \\
\addlinespace[2pt]
\quad \raisebox{4pt}{Heart disease} & \shortstack{5.1\%\\{\fontsize{8}{9}\selectfont 2,789/54,492}} & \shortstack{4.8\%\\{\fontsize{8}{9}\selectfont 191/3,954}} & \shortstack{5.4\%\\{\fontsize{8}{9}\selectfont 232/4,265}} & \shortstack{21.0\%\\{\fontsize{8}{9}\selectfont 57/272}} \\
\addlinespace[2pt]
\quad \raisebox{4pt}{High cholesterol} & \shortstack{17.4\%\\{\fontsize{8}{9}\selectfont 9,504/54,529}} & \shortstack{18.0\%\\{\fontsize{8}{9}\selectfont 712/3,954}} & \shortstack{18.3\%\\{\fontsize{8}{9}\selectfont 782/4,265}} & \shortstack{28.0\%\\{\fontsize{8}{9}\selectfont 76/271}} \\
\addlinespace[2pt]
\quad \raisebox{4pt}{Kidney disease} & \shortstack{3.0\%\\{\fontsize{8}{9}\selectfont 1,593/53,271}} & \shortstack{2.9\%\\{\fontsize{8}{9}\selectfont 109/3,752}} & \shortstack{2.8\%\\{\fontsize{8}{9}\selectfont 112/4,024}} & \shortstack{12.1\%\\{\fontsize{8}{9}\selectfont 33/272}} \\
\addlinespace[2pt]
\quad \raisebox{4pt}{High BP status} & \shortstack{32.0\%\\{\fontsize{8}{9}\selectfont 1,789/5,596}} & \shortstack{29.9\%\\{\fontsize{8}{9}\selectfont 197/659}} & \shortstack{27.4\%\\{\fontsize{8}{9}\selectfont 175/638}} & --- \\
\addlinespace[2pt]
\bottomrule
\end{tabular*}
\par\smallskip
\begin{minipage}{\linewidth}
\fontsize{8}{9.5}\selectfont
Characteristics are for retained participants after filtering (Supplementary Fig.~S1). BMI: body mass index; BP: blood pressure; IQR: interquartile range; MSPC: Multisite Smartphone PPG Cohort; PPG: photoplethysmography. Age and BMI are median [IQR]; percentages use available-data denominators. Dashes indicate unavailable data.
Condition counts are positive/known, using evaluated labels in both test populations. Race/ethnicity and operating-system categories may overlap. Training, validation and test skin-tone data and High BP status labels are from MSPC only.
\end{minipage}
\end{table}

\clearpage
\noindent\begin{minipage}{\textwidth}
\begingroup
\setlength{\belowcaptionskip}{6pt}
\captionof{table}{Smartphone hardware by operating system.}\label{tab:smartphone-hardware}
\centering\fontsize{9}{11}\selectfont
\setlength{\tabcolsep}{3pt}\renewcommand{\arraystretch}{1.2}
\begin{tabular*}{\linewidth}{@{\extracolsep{\fill}}lrrrrc@{}}
\toprule
OS & Manufacturers & Models & Participants & Measurements & \shortstack{Frame rate\\(fps)} \\
\midrule
iOS & 1 & 44 & 43,327 & 475,162 & 120 \\
Android & 75 & 855 & 21,797 & 130,277 & 30 or 60 \\
\midrule
\textbf{Total} & 76 & 899 & 66,231 & 607,689 & \\
\bottomrule
\end{tabular*}
\par\smallskip
\raggedright\fontsize{8.5}{10}\selectfont
OS-specific counts are based on available smartphone hardware information (64,978 participants; 605,439 measurements); the total row includes all retained study data. Participants using both operating systems contribute to both OS rows. Models are distinct reported smartphone models (e.g., iPhone 13), distinguished by manufacturer and reported device name. OS: operating system.
\par\endgroup

\par\vspace{8mm}
\centering
\includegraphics[width=\linewidth]{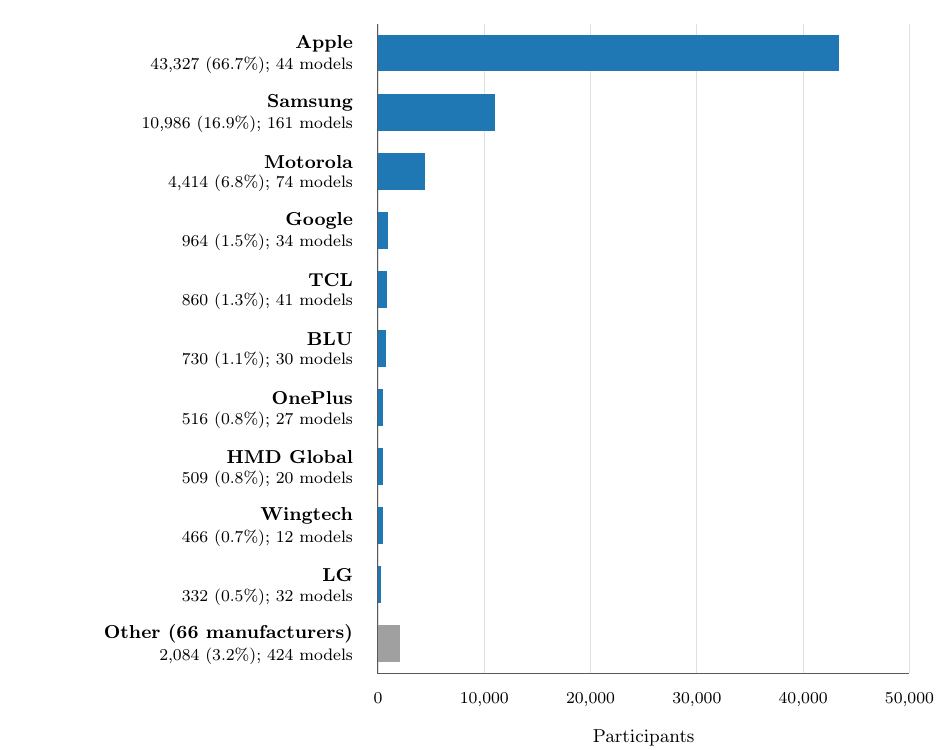}
\captionof{figure}{Smartphone participant counts by manufacturer. Models are distinct reported smartphone models. Percentages use the 64,978 participants with recorded smartphone hardware. Participants who recorded on devices from more than one manufacturer are counted under each, so percentages may sum to more than 100\%. Other sums participant counts across the remaining manufacturers; a participant may contribute more than once within Other.}
\label{fig:smartphone-manufacturers}

\end{minipage}

\clearpage

\clearpage
\begin{table}[!htb]
\caption{Outcome-specific participant counts and prevalence.}\label{tab:target-prevalence}
\centering
\fontsize{9.5}{10.5}\selectfont
\setlength{\tabcolsep}{2pt}
\renewcommand{\arraystretch}{1.02}
\begin{tabular}{@{}>{\raggedright\arraybackslash}m{26mm}>{\raggedright\arraybackslash}m{40mm}*{4}{>{\centering\arraybackslash}m{\dimexpr(\linewidth-66mm-10\tabcolsep)/4\relax}}@{}}
\toprule
& & \multicolumn{2}{c}{\textbf{Test set}} & \multicolumn{2}{c}{\textbf{Independent test}} \\
\cmidrule(lr){3-4}\cmidrule(lr){5-6}
Category & Target & \shortstack{$n$ positive / $n$} & \shortstack{Prevalence\\(\%)} & \shortstack{$n$ positive / $n$} & \shortstack{Prevalence\\(\%)} \\
\midrule
\textbf{Cardiovascular} & Hypertension & 1,184/4,265 & 27.8 & 104/272 & 38.2 \\
 & High BP status & 175/638 & 27.4 & 0/0 & --- \\
 & Heart disease & 232/4,265 & 5.4 & 57/272 & 21.0 \\
 & Coronary artery disease & 61/4,214 & 1.4 & 21/272 & 7.7 \\
 & Myocardial infarction & 41/3,973 & 1.0 & 13/272 & 4.8 \\
 & Cardiomyopathy & 18/3,313 & 0.5 & 1/119\textsuperscript{\fontsize{8}{8}\selectfont a} & 0.8 \\
 & Heart failure & 45/4,214 & 1.1 & 33/272 & 12.1 \\
 & Arrhythmia & 101/4,255 & 2.4 & 34/272 & 12.5 \\
 & Atrial fibrillation & 11/607 & 1.8 & 19/153 & 12.4 \\
 & Pacemaker & 11/645 & 1.7 & 5/272 & 1.8 \\
 & High cholesterol & 782/4,265 & 18.3 & 76/271 & 28.0 \\
 & Stroke & 41/1,302 & 3.1 & 11/153 & 7.2 \\
 & BP medications & 653/3,349 & 19.5 & 25/119 & 21.0 \\
 & ACE inhibitors & 37/332 & 11.1 & 0/0 & --- \\
 & ARBs & 40/335 & 11.9 & 0/0 & --- \\
 & Beta blockers & 31/335 & 9.3 & 0/0 & --- \\
 & Calcium-channel blockers & 52/336 & 15.5 & 0/0 & --- \\
 & Diuretics & 20/333 & 6.0 & 0/0 & --- \\
\midrule
\textbf{Cancer} & Cancer & 67/1,061 & 6.3 & 20/153 & 13.1 \\
\midrule
\textbf{Metabolic} & Diabetes & 437/4,265 & 10.2 & 65/272 & 23.9 \\
 & Hyperthyroidism & 17/1,019 & 1.7 & 0/0 & --- \\
 & Hypothyroidism & 48/1,037 & 4.6 & 0/0 & --- \\
\midrule
\textbf{Mental Health} & ADD/ADHD & 7/397 & 1.8 & 0/0 & --- \\
 & Anxiety & 234/1,048 & 22.3 & 0/0 & --- \\
 & Bipolar disorder & 29/1,024 & 2.8 & 0/0 & --- \\
 & Depression & 212/1,046 & 20.3 & 0/0 & --- \\
 & PTSD & 55/1,029 & 5.3 & 0/0 & --- \\
 & Schizophrenia & 8/1,016 & 0.8 & 0/0 & --- \\
\midrule
\textbf{Pregnancy} & Pregnancy complications & 9/161 & 5.6 & 0/0 & --- \\
\midrule
\textbf{Renal} & Kidney disease & 112/4,024 & 2.8 & 33/272 & 12.1 \\
\midrule
\textbf{Respiratory} & Lung disease & 258/3,846 & 6.7 & 40/272 & 14.7 \\
 & Asthma & 202/3,845 & 5.3 & 28/271 & 10.3 \\
 & COPD & 63/3,845 & 1.6 & 16/271 & 5.9 \\
 & Sleep apnea & 110/1,061 & 10.4 & 30/153 & 19.6 \\
\midrule
\textbf{Surgery} & Heart surgery & 35/401 & 8.7 & 0/0 & --- \\
 & Stent placement & 14/386 & 3.6 & 0/0 & --- \\
\midrule
\textbf{Lifestyle} & Active smoker & 1,122/3,343 & 33.6 & 107/272 & 39.3 \\
\midrule
\textbf{Demographics} & Age $\geq$50 years & 1,205/4,265 & 28.3 & 118/272 & 43.4 \\
 & Sex & 1,620/4,265 & 38.0 & 134/272 & 49.3 \\
 & BMI $\geq$30\,kg/m$^2$ & 1,535/4,265 & 36.0 & 100/272 & 36.8 \\
\bottomrule
\end{tabular}
\par\smallskip
\begin{minipage}{\linewidth}\fontsize{8.5}{9.5}\selectfont
Counts are positive cases / participants with available labels. AUROC: area under the receiver operating characteristic curve; BMI: body mass index; BP: blood pressure. ACE: angiotensin-converting enzyme; ADD: attention-deficit disorder; ADHD: attention-deficit hyperactivity disorder; ARBs: angiotensin receptor blockers; COPD: chronic obstructive pulmonary disease; PTSD: post-traumatic stress disorder. A zero denominator and dashed prevalence indicate unavailable labels. Age $\geq$50 years and BMI $\geq$30\,kg/m$^2$ targets were positive if at least one qualifying recording met the threshold. Male is the positive class for sex prediction.
\par\smallskip
\textsuperscript{\fontsize{8}{8}\selectfont a} Fewer than five positive cases; AUROC is not reported.
\end{minipage}
\end{table}

\clearpage
\begingroup
\fontsize{8.0}{9}\selectfont
\setlength{\tabcolsep}{2pt}
\renewcommand{\arraystretch}{1.10}
\setlength{\aboverulesep}{1pt}
\setlength{\belowrulesep}{1.2pt}
\edef\SPerformanceTableWidth{\the\dimexpr185mm\relax}
\edef\SPerformanceResultWidth{\the\dimexpr(\SPerformanceTableWidth-58mm-12\tabcolsep)/5\relax}
\edef\SPerformanceTableInset{\the\dimexpr(\linewidth-\SPerformanceTableWidth)/2\relax}
\setlength{\LTleft}{\SPerformanceTableInset plus 1fill}
\setlength{\LTright}{\SPerformanceTableInset plus 1fill}
\setlength{\LTcapwidth}{\linewidth}
\setlength{\LTpre}{0pt}
\setlength{\LTpost}{0pt}
\captionsetup{font=normalsize}
\newcommand{\SPerfEstimate}[2]{\shortstack{#1\\[-1pt]{\normalfont\fontsize{8.0}{9}\selectfont(#2)}}}
\begin{longtable}{@{}>{\raggedright\arraybackslash}m{23mm}>{\raggedright\arraybackslash}m{35mm}*{5}{>{\centering\arraybackslash}m{\SPerformanceResultWidth}}@{}}
\caption{Model performance in the test set.}\label{tab:pooled-outcomes} \\
\toprule
Category & Target & Demo & PaPaGei & Pulse-PPG & PPG & Demo + PPG \\
\midrule
\endfirsthead
\caption[]{Model performance in the test set (continued).} \\
\toprule
Category & Target & Demo & PaPaGei & Pulse-PPG & PPG & Demo + PPG \\
\midrule
\endhead
\multicolumn{7}{r}{\normalfont\fontsize{8}{9}\selectfont Continued on next page} \\
\endfoot
\bottomrule
\multicolumn{7}{@{}p{\SPerformanceTableWidth}@{}}{\normalfont\fontsize{8}{9}\selectfont Participant-level AUROC (95\% CI). AUROC: area under the receiver operating characteristic curve; CI: confidence interval; BMI: body mass index; BP: blood pressure; PPG: photoplethysmography. Demo denotes the Demographics model using age, sex and BMI; Demo + PPG denotes the combined Demographics and PPG model. PaPaGei (PaPaGei-S) and Pulse-PPG use frozen public pretrained encoders with the same linear-probe fitting procedure. For the three demographic prediction tasks, dashes in the Demo and Demo + PPG columns indicate that these models are not applicable. Bold indicates the highest AUROC in each row, including ties. Outcome-specific counts are provided in Supplementary Table~\ref{tab:target-prevalence}. ACE: angiotensin-converting enzyme; ADD: attention-deficit disorder; ADHD: attention-deficit hyperactivity disorder; ARBs: angiotensin receptor blockers; COPD: chronic obstructive pulmonary disease; PTSD: post-traumatic stress disorder.} \\
\endlastfoot
\textbf{Cardiovascular} & Hypertension & \SPerfEstimate{0.758}{0.743, 0.774} & \SPerfEstimate{0.697}{0.679, 0.715} & \SPerfEstimate{0.719}{0.702, 0.736} & \SPerfEstimate{0.766}{0.749, 0.781} & \SPerfEstimate{\textbf{0.793}}{0.778, 0.808} \\*
\addlinespace[4pt]
 & High BP status & \SPerfEstimate{0.629}{0.587, 0.670} & \SPerfEstimate{0.722}{0.675, 0.762} & \SPerfEstimate{0.761}{0.721, 0.800} & \SPerfEstimate{0.826}{0.788, 0.860} & \SPerfEstimate{\textbf{0.830}}{0.793, 0.864} \\*
\addlinespace[4pt]
 & Heart disease & \SPerfEstimate{0.720}{0.684, 0.756} & \SPerfEstimate{0.697}{0.661, 0.734} & \SPerfEstimate{0.707}{0.671, 0.744} & \SPerfEstimate{0.743}{0.708, 0.778} & \SPerfEstimate{\textbf{0.757}}{0.721, 0.793} \\*
\addlinespace[4pt]
 & Coronary artery disease & \SPerfEstimate{0.771}{0.712, 0.833} & \SPerfEstimate{0.741}{0.685, 0.798} & \SPerfEstimate{0.741}{0.683, 0.801} & \SPerfEstimate{0.805}{0.742, 0.861} & \SPerfEstimate{\textbf{0.817}}{0.756, 0.871} \\*
\addlinespace[4pt]
 & Myocardial infarction & \SPerfEstimate{0.773}{0.703, 0.841} & \SPerfEstimate{0.663}{0.573, 0.740} & \SPerfEstimate{0.710}{0.629, 0.781} & \SPerfEstimate{0.746}{0.669, 0.813} & \SPerfEstimate{\textbf{0.792}}{0.714, 0.854} \\*
\addlinespace[4pt]
 & Cardiomyopathy & \SPerfEstimate{0.593}{0.418, 0.759} & \SPerfEstimate{0.675}{0.566, 0.779} & \SPerfEstimate{\textbf{0.768}}{0.674, 0.843} & \SPerfEstimate{0.746}{0.606, 0.860} & \SPerfEstimate{0.750}{0.607, 0.866} \\*
\addlinespace[4pt]
 & Heart failure & \SPerfEstimate{0.668}{0.596, 0.744} & \SPerfEstimate{0.681}{0.611, 0.755} & \SPerfEstimate{0.670}{0.586, 0.750} & \SPerfEstimate{0.768}{0.689, 0.836} & \SPerfEstimate{\textbf{0.769}}{0.692, 0.837} \\*
\addlinespace[4pt]
 & Arrhythmia & \SPerfEstimate{0.756}{0.716, 0.796} & \SPerfEstimate{0.746}{0.697, 0.791} & \SPerfEstimate{0.761}{0.715, 0.808} & \SPerfEstimate{0.786}{0.737, 0.831} & \SPerfEstimate{\textbf{0.815}}{0.772, 0.856} \\*
\addlinespace[4pt]
 & Atrial fibrillation & \SPerfEstimate{0.690}{0.559, 0.801} & \SPerfEstimate{0.776}{0.648, 0.899} & \SPerfEstimate{0.720}{0.538, 0.870} & \SPerfEstimate{0.785}{0.650, 0.901} & \SPerfEstimate{\textbf{0.787}}{0.649, 0.903} \\*
\addlinespace[4pt]
 & Pacemaker & \SPerfEstimate{0.762}{0.625, 0.886} & \SPerfEstimate{0.694}{0.539, 0.847} & \SPerfEstimate{0.620}{0.414, 0.831} & \SPerfEstimate{0.867}{0.790, 0.943} & \SPerfEstimate{\textbf{0.874}}{0.804, 0.946} \\*
\addlinespace[4pt]
 & High cholesterol & \SPerfEstimate{0.746}{0.727, 0.765} & \SPerfEstimate{0.683}{0.662, 0.705} & \SPerfEstimate{0.690}{0.669, 0.712} & \SPerfEstimate{0.723}{0.702, 0.743} & \SPerfEstimate{\textbf{0.758}}{0.740, 0.777} \\*
\addlinespace[4pt]
 & Stroke & \SPerfEstimate{0.764}{0.697, 0.821} & \SPerfEstimate{0.649}{0.568, 0.734} & \SPerfEstimate{0.669}{0.594, 0.744} & \SPerfEstimate{0.796}{0.739, 0.855} & \SPerfEstimate{\textbf{0.797}}{0.740, 0.856} \\*
\addlinespace[4pt]
 & BP medications & \SPerfEstimate{0.803}{0.783, 0.822} & \SPerfEstimate{0.709}{0.687, 0.730} & \SPerfEstimate{0.724}{0.704, 0.744} & \SPerfEstimate{0.790}{0.770, 0.809} & \SPerfEstimate{\textbf{0.826}}{0.808, 0.845} \\*
\addlinespace[4pt]
 & ACE inhibitors & \SPerfEstimate{0.678}{0.601, 0.750} & \SPerfEstimate{0.674}{0.582, 0.752} & \SPerfEstimate{0.654}{0.561, 0.727} & \SPerfEstimate{0.708}{0.630, 0.788} & \SPerfEstimate{\textbf{0.719}}{0.646, 0.794} \\*
\addlinespace[4pt]
 & ARBs & \SPerfEstimate{\textbf{0.759}}{0.688, 0.829} & \SPerfEstimate{0.675}{0.596, 0.760} & \SPerfEstimate{0.633}{0.543, 0.726} & \SPerfEstimate{0.695}{0.612, 0.778} & \SPerfEstimate{0.707}{0.627, 0.790} \\*
\addlinespace[4pt]
 & Beta blockers & \SPerfEstimate{0.762}{0.681, 0.837} & \SPerfEstimate{0.745}{0.661, 0.828} & \SPerfEstimate{0.706}{0.611, 0.796} & \SPerfEstimate{0.793}{0.719, 0.864} & \SPerfEstimate{\textbf{0.799}}{0.722, 0.868} \\*
\addlinespace[4pt]
 & Calcium-channel blockers & \SPerfEstimate{0.687}{0.621, 0.748} & \SPerfEstimate{0.576}{0.492, 0.654} & \SPerfEstimate{0.602}{0.521, 0.681} & \SPerfEstimate{0.692}{0.615, 0.767} & \SPerfEstimate{\textbf{0.725}}{0.652, 0.795} \\*
\addlinespace[4pt]
 & Diuretics & \SPerfEstimate{0.659}{0.544, 0.761} & \SPerfEstimate{0.569}{0.461, 0.668} & \SPerfEstimate{0.569}{0.450, 0.688} & \SPerfEstimate{0.729}{0.628, 0.822} & \SPerfEstimate{\textbf{0.776}}{0.680, 0.866} \\
\addlinespace[4pt]
\midrule
\textbf{Cancer} & Cancer & \SPerfEstimate{\textbf{0.757}}{0.698, 0.811} & \SPerfEstimate{0.614}{0.547, 0.677} & \SPerfEstimate{0.617}{0.556, 0.676} & \SPerfEstimate{0.697}{0.642, 0.754} & \SPerfEstimate{0.722}{0.663, 0.781} \\
\addlinespace[4pt]
\midrule
\textbf{Metabolic} & Diabetes & \SPerfEstimate{0.737}{0.714, 0.757} & \SPerfEstimate{0.698}{0.674, 0.723} & \SPerfEstimate{0.692}{0.670, 0.717} & \SPerfEstimate{0.745}{0.722, 0.767} & \SPerfEstimate{\textbf{0.777}}{0.755, 0.798} \\*
\addlinespace[4pt]
 & Hyperthyroidism & \SPerfEstimate{0.524}{0.393, 0.666} & \SPerfEstimate{0.563}{0.433, 0.690} & \SPerfEstimate{0.599}{0.461, 0.744} & \SPerfEstimate{0.634}{0.490, 0.780} & \SPerfEstimate{\textbf{0.645}}{0.500, 0.789} \\*
\addlinespace[4pt]
 & Hypothyroidism & \SPerfEstimate{0.683}{0.617, 0.749} & \SPerfEstimate{0.643}{0.567, 0.709} & \SPerfEstimate{0.681}{0.607, 0.751} & \SPerfEstimate{0.700}{0.620, 0.776} & \SPerfEstimate{\textbf{0.726}}{0.650, 0.803} \\
\addlinespace[4pt]
\midrule
\textbf{Mental Health} & ADD/ADHD & \SPerfEstimate{0.888}{0.805, 0.953} & \SPerfEstimate{0.789}{0.574, 0.970} & \SPerfEstimate{0.858}{0.725, 0.973} & \SPerfEstimate{\textbf{0.913}}{0.825, 0.971} & \SPerfEstimate{0.912}{0.826, 0.970} \\*
\addlinespace[4pt]
 & Anxiety & \SPerfEstimate{0.730}{0.692, 0.769} & \SPerfEstimate{0.655}{0.615, 0.694} & \SPerfEstimate{0.665}{0.625, 0.707} & \SPerfEstimate{0.727}{0.689, 0.764} & \SPerfEstimate{\textbf{0.767}}{0.733, 0.802} \\*
\addlinespace[4pt]
 & Bipolar disorder & \SPerfEstimate{\textbf{0.665}}{0.569, 0.759} & \SPerfEstimate{0.661}{0.567, 0.756} & \SPerfEstimate{0.596}{0.492, 0.701} & \SPerfEstimate{0.622}{0.516, 0.731} & \SPerfEstimate{0.650}{0.547, 0.747} \\*
\addlinespace[4pt]
 & Depression & \SPerfEstimate{0.681}{0.641, 0.721} & \SPerfEstimate{0.620}{0.581, 0.662} & \SPerfEstimate{0.667}{0.631, 0.706} & \SPerfEstimate{0.713}{0.675, 0.753} & \SPerfEstimate{\textbf{0.730}}{0.692, 0.766} \\*
\addlinespace[4pt]
 & PTSD & \SPerfEstimate{0.723}{0.669, 0.775} & \SPerfEstimate{0.656}{0.584, 0.729} & \SPerfEstimate{0.699}{0.627, 0.764} & \SPerfEstimate{0.734}{0.679, 0.786} & \SPerfEstimate{\textbf{0.749}}{0.696, 0.800} \\*
\addlinespace[4pt]
 & Schizophrenia & \SPerfEstimate{0.664}{0.426, 0.829} & \SPerfEstimate{0.524}{0.289, 0.759} & \SPerfEstimate{0.650}{0.395, 0.872} & \SPerfEstimate{0.809}{0.605, 0.937} & \SPerfEstimate{\textbf{0.814}}{0.613, 0.938} \\
\addlinespace[4pt]
\midrule
\textbf{Pregnancy} & Pregnancy complications & \SPerfEstimate{0.543}{0.327, 0.744} & \SPerfEstimate{0.586}{0.407, 0.762} & \SPerfEstimate{0.778}{0.639, 0.912} & \SPerfEstimate{\textbf{0.830}}{0.677, 0.949} & \SPerfEstimate{0.813}{0.673, 0.931} \\
\addlinespace[4pt]
\midrule
\textbf{Renal} & Kidney disease & \SPerfEstimate{0.659}{0.609, 0.707} & \SPerfEstimate{0.746}{0.703, 0.787} & \SPerfEstimate{0.733}{0.687, 0.778} & \SPerfEstimate{0.806}{0.765, 0.845} & \SPerfEstimate{\textbf{0.820}}{0.775, 0.860} \\
\addlinespace[4pt]
\midrule
\textbf{Respiratory} & Lung disease & \SPerfEstimate{0.600}{0.564, 0.637} & \SPerfEstimate{0.577}{0.541, 0.613} & \SPerfEstimate{0.590}{0.553, 0.624} & \SPerfEstimate{0.636}{0.600, 0.672} & \SPerfEstimate{\textbf{0.660}}{0.627, 0.693} \\*
\addlinespace[4pt]
 & Asthma & \SPerfEstimate{0.564}{0.524, 0.607} & \SPerfEstimate{0.579}{0.539, 0.617} & \SPerfEstimate{0.562}{0.522, 0.602} & \SPerfEstimate{0.625}{0.589, 0.664} & \SPerfEstimate{\textbf{0.648}}{0.614, 0.684} \\*
\addlinespace[4pt]
 & COPD & \SPerfEstimate{0.746}{0.682, 0.809} & \SPerfEstimate{0.772}{0.724, 0.823} & \SPerfEstimate{0.801}{0.755, 0.846} & \SPerfEstimate{0.838}{0.802, 0.872} & \SPerfEstimate{\textbf{0.877}}{0.846, 0.906} \\*
\addlinespace[4pt]
 & Sleep apnea & \SPerfEstimate{0.623}{0.573, 0.676} & \SPerfEstimate{0.552}{0.498, 0.604} & \SPerfEstimate{0.520}{0.465, 0.580} & \SPerfEstimate{0.642}{0.588, 0.700} & \SPerfEstimate{\textbf{0.703}}{0.649, 0.755} \\
\addlinespace[4pt]
\midrule
\textbf{Surgery} & Heart surgery & \SPerfEstimate{0.685}{0.594, 0.762} & \SPerfEstimate{0.659}{0.562, 0.761} & \SPerfEstimate{0.650}{0.543, 0.756} & \SPerfEstimate{0.723}{0.631, 0.822} & \SPerfEstimate{\textbf{0.737}}{0.645, 0.834} \\*
\addlinespace[4pt]
 & Stent placement & \SPerfEstimate{0.723}{0.618, 0.818} & \SPerfEstimate{0.622}{0.483, 0.758} & \SPerfEstimate{0.694}{0.544, 0.839} & \SPerfEstimate{\textbf{0.799}}{0.706, 0.871} & \SPerfEstimate{0.798}{0.716, 0.878} \\
\addlinespace[4pt]
\midrule
\textbf{Lifestyle} & Active smoker & \SPerfEstimate{0.555}{0.536, 0.575} & \SPerfEstimate{0.729}{0.710, 0.747} & \SPerfEstimate{0.734}{0.717, 0.752} & \SPerfEstimate{0.779}{0.763, 0.796} & \SPerfEstimate{\textbf{0.788}}{0.772, 0.805} \\
\addlinespace[4pt]
\midrule
\textbf{Demographics} & Age $\geq$50 & --- & \SPerfEstimate{0.840}{0.827, 0.852} & \SPerfEstimate{0.862}{0.850, 0.874} & \SPerfEstimate{\textbf{0.928}}{0.919, 0.936} & --- \\*
\addlinespace[4pt]
 & Sex & --- & \SPerfEstimate{0.690}{0.675, 0.706} & \SPerfEstimate{0.747}{0.732, 0.762} & \SPerfEstimate{\textbf{0.817}}{0.804, 0.830} & --- \\*
\addlinespace[4pt]
 & BMI $\geq$30 & --- & \SPerfEstimate{0.594}{0.576, 0.611} & \SPerfEstimate{0.612}{0.595, 0.628} & \SPerfEstimate{\textbf{0.666}}{0.650, 0.681} & --- \\
\addlinespace[4pt]
\end{longtable}
\endgroup

\clearpage
\begingroup
\fontsize{8.0}{9}\selectfont
\setlength{\tabcolsep}{2pt}
\renewcommand{\arraystretch}{1.10}
\setlength{\aboverulesep}{1pt}
\setlength{\belowrulesep}{1.2pt}
\edef\SPerformanceTableWidth{\the\dimexpr185mm\relax}
\edef\SPerformanceResultWidth{\the\dimexpr(\SPerformanceTableWidth-58mm-12\tabcolsep)/5\relax}
\edef\SPerformanceTableInset{\the\dimexpr(\linewidth-\SPerformanceTableWidth)/2\relax}
\setlength{\LTleft}{\SPerformanceTableInset plus 1fill}
\setlength{\LTright}{\SPerformanceTableInset plus 1fill}
\setlength{\LTcapwidth}{\linewidth}
\setlength{\LTpre}{0pt}
\setlength{\LTpost}{0pt}
\captionsetup{font=normalsize}
\newcommand{\SPerfEstimate}[2]{\shortstack{#1\\[-1pt]{\normalfont\fontsize{8.0}{9}\selectfont(#2)}}}
\begin{longtable}{@{}>{\raggedright\arraybackslash}m{23mm}>{\raggedright\arraybackslash}m{35mm}*{5}{>{\centering\arraybackslash}m{\SPerformanceResultWidth}}@{}}
\caption{Model performance in the independent test set.}\label{tab:independent-outcomes} \\
\toprule
Category & Target & Demo & PaPaGei & Pulse-PPG & PPG & Demo + PPG \\
\midrule
\endfirsthead
\caption[]{Model performance in the independent test set (continued).} \\
\toprule
Category & Target & Demo & PaPaGei & Pulse-PPG & PPG & Demo + PPG \\
\midrule
\endhead
\multicolumn{7}{r}{\normalfont\fontsize{8}{9}\selectfont Continued on next page} \\
\endfoot
\bottomrule
\multicolumn{7}{@{}p{\SPerformanceTableWidth}@{}}{\normalfont\fontsize{8}{9}\selectfont Participant-level AUROC (95\% CI). AUROC: area under the receiver operating characteristic curve; CI: confidence interval; BMI: body mass index; BP: blood pressure; PPG: photoplethysmography. Demo denotes the Demographics model using age, sex and BMI; Demo + PPG denotes the combined Demographics and PPG model. PaPaGei (PaPaGei-S) and Pulse-PPG use frozen public pretrained encoders with the same linear-probe fitting procedure. For the three demographic prediction tasks, dashes in the Demo and Demo + PPG columns indicate that these models are not applicable. Bold indicates the highest AUROC in each row, including ties. Outcome-specific counts are provided in Supplementary Table~\ref{tab:target-prevalence}. COPD: chronic obstructive pulmonary disease.} \\
\endlastfoot
\textbf{Cardiovascular} & Hypertension & \SPerfEstimate{0.729}{0.670, 0.784} & \SPerfEstimate{0.661}{0.593, 0.721} & \SPerfEstimate{0.666}{0.598, 0.727} & \SPerfEstimate{0.723}{0.664, 0.780} & \SPerfEstimate{\textbf{0.766}}{0.710, 0.825} \\*
\addlinespace[4pt]
 & Heart disease & \SPerfEstimate{0.769}{0.702, 0.838} & \SPerfEstimate{0.712}{0.637, 0.788} & \SPerfEstimate{0.706}{0.633, 0.782} & \SPerfEstimate{0.807}{0.743, 0.869} & \SPerfEstimate{\textbf{0.825}}{0.764, 0.884} \\*
\addlinespace[4pt]
 & Coronary artery disease & \SPerfEstimate{0.504}{0.403, 0.612} & \SPerfEstimate{\textbf{0.825}}{0.754, 0.892} & \SPerfEstimate{0.696}{0.571, 0.821} & \SPerfEstimate{0.798}{0.730, 0.867} & \SPerfEstimate{0.811}{0.745, 0.874} \\*
\addlinespace[4pt]
 & Myocardial infarction & \SPerfEstimate{0.564}{0.417, 0.726} & \SPerfEstimate{0.780}{0.660, 0.886} & \SPerfEstimate{0.747}{0.612, 0.883} & \SPerfEstimate{\textbf{0.850}}{0.767, 0.932} & \SPerfEstimate{0.830}{0.727, 0.929} \\*
\addlinespace[4pt]
 & Heart failure & \SPerfEstimate{0.626}{0.526, 0.725} & \SPerfEstimate{0.588}{0.485, 0.695} & \SPerfEstimate{0.580}{0.478, 0.689} & \SPerfEstimate{0.754}{0.663, 0.832} & \SPerfEstimate{\textbf{0.767}}{0.677, 0.844} \\*
\addlinespace[4pt]
 & Arrhythmia & \SPerfEstimate{0.810}{0.733, 0.880} & \SPerfEstimate{0.775}{0.679, 0.857} & \SPerfEstimate{0.694}{0.600, 0.793} & \SPerfEstimate{0.801}{0.705, 0.885} & \SPerfEstimate{\textbf{0.837}}{0.762, 0.904} \\*
\addlinespace[4pt]
 & Atrial fibrillation & \SPerfEstimate{\textbf{0.743}}{0.634, 0.855} & \SPerfEstimate{0.695}{0.558, 0.831} & \SPerfEstimate{0.683}{0.553, 0.803} & \SPerfEstimate{0.646}{0.498, 0.795} & \SPerfEstimate{0.667}{0.527, 0.809} \\*
\addlinespace[4pt]
 & Pacemaker & \SPerfEstimate{0.642}{0.282, 0.977} & \SPerfEstimate{0.554}{0.360, 0.791} & \SPerfEstimate{0.771}{0.636, 0.911} & \SPerfEstimate{0.802}{0.629, 0.977} & \SPerfEstimate{\textbf{0.803}}{0.632, 0.980} \\*
\addlinespace[4pt]
 & High cholesterol & \SPerfEstimate{0.770}{0.703, 0.836} & \SPerfEstimate{0.665}{0.588, 0.740} & \SPerfEstimate{0.678}{0.603, 0.747} & \SPerfEstimate{0.741}{0.674, 0.805} & \SPerfEstimate{\textbf{0.795}}{0.732, 0.851} \\*
\addlinespace[4pt]
 & Stroke & \SPerfEstimate{0.659}{0.481, 0.815} & \SPerfEstimate{\textbf{0.745}}{0.573, 0.889} & \SPerfEstimate{0.697}{0.529, 0.843} & \SPerfEstimate{0.645}{0.466, 0.831} & \SPerfEstimate{0.641}{0.462, 0.823} \\*
\addlinespace[4pt]
 & BP medications & \SPerfEstimate{0.757}{0.639, 0.862} & \SPerfEstimate{0.656}{0.530, 0.778} & \SPerfEstimate{0.654}{0.538, 0.770} & \SPerfEstimate{0.727}{0.617, 0.831} & \SPerfEstimate{\textbf{0.786}}{0.673, 0.884} \\
\addlinespace[4pt]
\midrule
\textbf{Cancer} & Cancer & \SPerfEstimate{\textbf{0.748}}{0.652, 0.832} & \SPerfEstimate{0.460}{0.322, 0.590} & \SPerfEstimate{0.494}{0.353, 0.636} & \SPerfEstimate{0.623}{0.499, 0.737} & \SPerfEstimate{0.632}{0.488, 0.774} \\
\addlinespace[4pt]
\midrule
\textbf{Metabolic} & Diabetes & \SPerfEstimate{0.684}{0.613, 0.753} & \SPerfEstimate{0.644}{0.571, 0.717} & \SPerfEstimate{0.668}{0.597, 0.741} & \SPerfEstimate{0.751}{0.693, 0.805} & \SPerfEstimate{\textbf{0.784}}{0.726, 0.840} \\
\addlinespace[4pt]
\midrule
\textbf{Renal} & Kidney disease & \SPerfEstimate{0.482}{0.377, 0.594} & \SPerfEstimate{0.586}{0.477, 0.693} & \SPerfEstimate{0.646}{0.538, 0.742} & \SPerfEstimate{\textbf{0.728}}{0.640, 0.808} & \SPerfEstimate{0.701}{0.613, 0.790} \\
\addlinespace[4pt]
\midrule
\textbf{Respiratory} & Lung disease & \SPerfEstimate{\textbf{0.672}}{0.571, 0.766} & \SPerfEstimate{0.584}{0.479, 0.683} & \SPerfEstimate{0.567}{0.465, 0.667} & \SPerfEstimate{0.558}{0.451, 0.656} & \SPerfEstimate{0.661}{0.559, 0.755} \\*
\addlinespace[4pt]
 & Asthma & \SPerfEstimate{\textbf{0.627}}{0.508, 0.733} & \SPerfEstimate{0.545}{0.429, 0.658} & \SPerfEstimate{0.449}{0.329, 0.570} & \SPerfEstimate{0.550}{0.425, 0.666} & \SPerfEstimate{0.607}{0.492, 0.713} \\*
\addlinespace[4pt]
 & COPD & \SPerfEstimate{0.772}{0.661, 0.876} & \SPerfEstimate{0.653}{0.504, 0.795} & \SPerfEstimate{0.695}{0.538, 0.847} & \SPerfEstimate{0.707}{0.613, 0.805} & \SPerfEstimate{\textbf{0.812}}{0.711, 0.901} \\*
\addlinespace[4pt]
 & Sleep apnea & \SPerfEstimate{0.697}{0.601, 0.793} & \SPerfEstimate{0.624}{0.508, 0.734} & \SPerfEstimate{0.632}{0.542, 0.727} & \SPerfEstimate{0.770}{0.685, 0.850} & \SPerfEstimate{\textbf{0.866}}{0.797, 0.930} \\
\addlinespace[4pt]
\midrule
\textbf{Lifestyle} & Active smoker & \SPerfEstimate{0.450}{0.380, 0.516} & \SPerfEstimate{0.612}{0.545, 0.675} & \SPerfEstimate{0.611}{0.549, 0.677} & \SPerfEstimate{0.660}{0.594, 0.724} & \SPerfEstimate{\textbf{0.671}}{0.605, 0.736} \\
\addlinespace[4pt]
\midrule
\textbf{Demographics} & Age $\geq$50 & --- & \SPerfEstimate{0.760}{0.703, 0.815} & \SPerfEstimate{0.762}{0.707, 0.817} & \SPerfEstimate{\textbf{0.859}}{0.816, 0.900} & --- \\*
\addlinespace[4pt]
 & Sex & --- & \SPerfEstimate{0.745}{0.683, 0.805} & \SPerfEstimate{0.791}{0.739, 0.844} & \SPerfEstimate{\textbf{0.830}}{0.776, 0.876} & --- \\*
\addlinespace[4pt]
 & BMI $\geq$30 & --- & \SPerfEstimate{0.576}{0.503, 0.646} & \SPerfEstimate{0.608}{0.537, 0.674} & \SPerfEstimate{\textbf{0.641}}{0.571, 0.707} & --- \\
\addlinespace[4pt]
\end{longtable}
\endgroup

\clearpage
\begingroup
\fontsize{8.0}{9}\selectfont
\setlength{\tabcolsep}{2pt}
\renewcommand{\arraystretch}{1.10}
\setlength{\aboverulesep}{1pt}
\setlength{\belowrulesep}{1.2pt}
\edef\SPerformanceTableWidth{\the\dimexpr185mm\relax}
\edef\SPerformanceResultWidth{\the\dimexpr(\SPerformanceTableWidth-58mm-12\tabcolsep)/5\relax}
\edef\SPerformanceTableInset{\the\dimexpr(\linewidth-\SPerformanceTableWidth)/2\relax}
\setlength{\LTleft}{\SPerformanceTableInset plus 1fill}
\setlength{\LTright}{\SPerformanceTableInset plus 1fill}
\setlength{\LTcapwidth}{\linewidth}
\setlength{\LTpre}{0pt}
\setlength{\LTpost}{0pt}
\captionsetup{font=normalsize}
\newcommand{\SIndividualEstimate}[2]{\shortstack{#1\\[-1pt]{\normalfont\fontsize{8.0}{9}\selectfont(#2)}}}
\begin{longtable}{@{}>{\raggedright\arraybackslash}m{23mm}>{\raggedright\arraybackslash}m{35mm}*{5}{>{\centering\arraybackslash}m{\SPerformanceResultWidth}}@{}}
\caption{PPG discrimination by cohort.}\label{tab:independent-cohorts} \\
\toprule
Category & Target & MSPC & \shortstack{Online\\Survey} & \shortstack{Digital Health\\App} & \shortstack{Duke\\DReAMS-2} & \shortstack{Heart Rate\\Cohort} \\
\midrule
\endfirsthead
\caption[]{PPG discrimination by cohort (continued).} \\
\toprule
Category & Target & MSPC & \shortstack{Online\\Survey} & \shortstack{Digital Health\\App} & \shortstack{Duke\\DReAMS-2} & \shortstack{Heart Rate\\Cohort} \\
\midrule
\endhead
\multicolumn{7}{r}{\normalfont\fontsize{8}{9}\selectfont Continued on next page} \\
\endfoot
\bottomrule
\multicolumn{7}{@{}p{\SPerformanceTableWidth}@{}}{\normalfont\fontsize{8}{9}\selectfont Participant-level AUROC (95\% CI). AUROC: area under the receiver operating characteristic curve; CI: confidence interval; BMI: body mass index; BP: blood pressure; PPG: photoplethysmography. ACE: angiotensin-converting enzyme; ADD: attention-deficit disorder; ADHD: attention-deficit hyperactivity disorder; ARBs: angiotensin receptor blockers; COPD: chronic obstructive pulmonary disease; PTSD: post-traumatic stress disorder. Dashes: unavailable AUROC or fewer than five positives. MSPC: Multisite Smartphone PPG Cohort.} \\
\endlastfoot
\textbf{Cardiovascular} & Hypertension & \SIndividualEstimate{0.753}{0.716, 0.792} & \SIndividualEstimate{0.725}{0.704, 0.747} & \SIndividualEstimate{0.771}{0.730, 0.807} & \SIndividualEstimate{0.735}{0.655, 0.807} & \SIndividualEstimate{0.744}{0.641, 0.835} \\*
\addlinespace[4pt]
 & High BP status & \SIndividualEstimate{0.826}{0.790, 0.860} & --- & --- & --- & --- \\*
\addlinespace[4pt]
 & Heart disease & \SIndividualEstimate{0.772}{0.714, 0.830} & \SIndividualEstimate{0.737}{0.685, 0.782} & \SIndividualEstimate{0.666}{0.589, 0.748} & \SIndividualEstimate{0.767}{0.680, 0.850} & \SIndividualEstimate{0.891}{0.777, 0.983} \\*
\addlinespace[4pt]
 & Coronary artery disease & \SIndividualEstimate{0.789}{0.696, 0.878} & \SIndividualEstimate{0.749}{0.645, 0.850} & \SIndividualEstimate{0.742}{0.590, 0.872} & \SIndividualEstimate{0.847}{0.768, 0.919} & --- \\*
\addlinespace[4pt]
 & Myocardial infarction & \SIndividualEstimate{0.741}{0.591, 0.891} & \SIndividualEstimate{0.723}{0.636, 0.807} & \SIndividualEstimate{0.803}{0.624, 0.953} & \SIndividualEstimate{0.843}{0.742, 0.937} & --- \\*
\addlinespace[4pt]
 & Cardiomyopathy & --- & \SIndividualEstimate{0.727}{0.588, 0.850} & --- & --- & --- \\*
\addlinespace[4pt]
 & Heart failure & \SIndividualEstimate{0.563}{0.388, 0.737} & \SIndividualEstimate{0.791}{0.690, 0.872} & --- & \SIndividualEstimate{0.757}{0.661, 0.842} & --- \\*
\addlinespace[4pt]
 & Arrhythmia & \SIndividualEstimate{0.697}{0.617, 0.773} & \SIndividualEstimate{0.635}{0.499, 0.761} & \SIndividualEstimate{0.731}{0.626, 0.828} & \SIndividualEstimate{0.684}{0.555, 0.802} & \SIndividualEstimate{0.953}{0.857, 1.000} \\*
\addlinespace[4pt]
 & Atrial fibrillation & \SIndividualEstimate{0.785}{0.640, 0.911} & --- & --- & \SIndividualEstimate{0.646}{0.495, 0.793} & --- \\*
\addlinespace[4pt]
 & Pacemaker & \SIndividualEstimate{0.866}{0.783, 0.944} & --- & --- & --- & --- \\*
\addlinespace[4pt]
 & High cholesterol & \SIndividualEstimate{0.712}{0.671, 0.750} & \SIndividualEstimate{0.705}{0.680, 0.730} & \SIndividualEstimate{0.729}{0.662, 0.782} & \SIndividualEstimate{0.732}{0.649, 0.815} & \SIndividualEstimate{0.748}{0.632, 0.855} \\*
\addlinespace[4pt]
 & Stroke & \SIndividualEstimate{0.698}{0.628, 0.768} & --- & --- & \SIndividualEstimate{0.645}{0.456, 0.828} & --- \\*
\addlinespace[4pt]
 & BP medications & \SIndividualEstimate{0.805}{0.764, 0.842} & \SIndividualEstimate{0.753}{0.730, 0.777} & --- & --- & \SIndividualEstimate{0.727}{0.615, 0.840} \\*
\addlinespace[4pt]
 & ACE inhibitors & \SIndividualEstimate{0.708}{0.631, 0.776} & --- & --- & --- & --- \\*
\addlinespace[4pt]
 & ARBs & \SIndividualEstimate{0.695}{0.611, 0.776} & --- & --- & --- & --- \\*
\addlinespace[4pt]
 & Beta blockers & \SIndividualEstimate{0.793}{0.725, 0.856} & --- & --- & --- & --- \\*
\addlinespace[4pt]
 & Calcium-channel blockers & \SIndividualEstimate{0.692}{0.611, 0.765} & --- & --- & --- & --- \\*
\addlinespace[4pt]
 & Diuretics & \SIndividualEstimate{0.729}{0.632, 0.817} & --- & --- & --- & --- \\
\addlinespace[4pt]
\midrule
\textbf{Cancer} & Cancer & \SIndividualEstimate{0.646}{0.553, 0.735} & --- & \SIndividualEstimate{0.725}{0.641, 0.798} & \SIndividualEstimate{0.623}{0.507, 0.734} & --- \\
\addlinespace[4pt]
\midrule
\textbf{Metabolic} & Diabetes & \SIndividualEstimate{0.749}{0.706, 0.788} & \SIndividualEstimate{0.701}{0.665, 0.733} & \SIndividualEstimate{0.759}{0.691, 0.821} & \SIndividualEstimate{0.709}{0.626, 0.791} & \SIndividualEstimate{0.827}{0.718, 0.914} \\*
\addlinespace[4pt]
 & Hyperthyroidism & \SIndividualEstimate{0.642}{0.344, 0.909} & --- & \SIndividualEstimate{0.630}{0.451, 0.815} & --- & --- \\*
\addlinespace[4pt]
 & Hypothyroidism & \SIndividualEstimate{0.537}{0.223, 0.857} & --- & \SIndividualEstimate{0.685}{0.605, 0.765} & --- & --- \\
\addlinespace[4pt]
\midrule
\textbf{Mental Health} & ADD/ADHD & \SIndividualEstimate{0.913}{0.814, 0.971} & --- & --- & --- & --- \\*
\addlinespace[4pt]
 & Anxiety & \SIndividualEstimate{0.469}{0.334, 0.606} & --- & \SIndividualEstimate{0.652}{0.606, 0.697} & --- & --- \\*
\addlinespace[4pt]
 & Bipolar disorder & \SIndividualEstimate{0.650}{0.461, 0.818} & --- & \SIndividualEstimate{0.604}{0.454, 0.746} & --- & --- \\*
\addlinespace[4pt]
 & Depression & \SIndividualEstimate{0.557}{0.455, 0.661} & --- & \SIndividualEstimate{0.665}{0.617, 0.710} & --- & --- \\*
\addlinespace[4pt]
 & PTSD & --- & --- & \SIndividualEstimate{0.630}{0.563, 0.695} & --- & --- \\*
\addlinespace[4pt]
 & Schizophrenia & \SIndividualEstimate{0.756}{0.585, 0.935} & --- & --- & --- & --- \\
\addlinespace[4pt]
\midrule
\textbf{Pregnancy} & Pregnancy complications & --- & --- & \SIndividualEstimate{0.830}{0.693, 0.941} & --- & --- \\
\addlinespace[4pt]
\midrule
\textbf{Renal} & Kidney disease & \SIndividualEstimate{0.819}{0.741, 0.880} & \SIndividualEstimate{0.765}{0.694, 0.825} & \SIndividualEstimate{0.683}{0.560, 0.809} & \SIndividualEstimate{0.727}{0.619, 0.824} & --- \\
\addlinespace[4pt]
\midrule
\textbf{Respiratory} & Lung disease & \SIndividualEstimate{0.573}{0.467, 0.677} & \SIndividualEstimate{0.662}{0.608, 0.714} & \SIndividualEstimate{0.446}{0.384, 0.503} & \SIndividualEstimate{0.535}{0.422, 0.627} & \SIndividualEstimate{0.745}{0.534, 0.965} \\*
\addlinespace[4pt]
 & Asthma & \SIndividualEstimate{0.562}{0.447, 0.665} & \SIndividualEstimate{0.588}{0.519, 0.654} & \SIndividualEstimate{0.444}{0.382, 0.508} & \SIndividualEstimate{0.597}{0.482, 0.706} & --- \\*
\addlinespace[4pt]
 & COPD & \SIndividualEstimate{0.573}{0.417, 0.740} & \SIndividualEstimate{0.856}{0.810, 0.894} & \SIndividualEstimate{0.834}{0.715, 0.934} & \SIndividualEstimate{0.684}{0.569, 0.787} & --- \\*
\addlinespace[4pt]
 & Sleep apnea & \SIndividualEstimate{0.559}{0.473, 0.644} & --- & \SIndividualEstimate{0.686}{0.616, 0.757} & \SIndividualEstimate{0.770}{0.682, 0.845} & --- \\
\addlinespace[4pt]
\midrule
\textbf{Surgery} & Heart surgery & \SIndividualEstimate{0.723}{0.617, 0.817} & --- & --- & --- & --- \\*
\addlinespace[4pt]
 & Stent placement & \SIndividualEstimate{0.799}{0.716, 0.872} & --- & --- & --- & --- \\
\addlinespace[4pt]
\midrule
\textbf{Lifestyle} & Active smoker & \SIndividualEstimate{0.792}{0.745, 0.836} & \SIndividualEstimate{0.777}{0.759, 0.795} & --- & \SIndividualEstimate{0.534}{0.435, 0.617} & \SIndividualEstimate{0.793}{0.704, 0.886} \\
\addlinespace[4pt]
\midrule
\textbf{Demographics} & Age $\geq$50 & \SIndividualEstimate{0.914}{0.890, 0.939} & \SIndividualEstimate{0.889}{0.873, 0.902} & \SIndividualEstimate{0.956}{0.939, 0.971} & \SIndividualEstimate{0.811}{0.746, 0.874} & \SIndividualEstimate{0.905}{0.843, 0.954} \\*
\addlinespace[4pt]
 & Sex & \SIndividualEstimate{0.792}{0.758, 0.826} & \SIndividualEstimate{0.812}{0.796, 0.829} & \SIndividualEstimate{0.865}{0.839, 0.893} & \SIndividualEstimate{0.813}{0.734, 0.882} & \SIndividualEstimate{0.756}{0.652, 0.858} \\*
\addlinespace[4pt]
 & BMI $\geq$30 & \SIndividualEstimate{0.632}{0.586, 0.675} & \SIndividualEstimate{0.667}{0.646, 0.684} & \SIndividualEstimate{0.697}{0.660, 0.734} & \SIndividualEstimate{0.575}{0.482, 0.663} & \SIndividualEstimate{0.716}{0.620, 0.808} \\
\addlinespace[4pt]
\end{longtable}
\endgroup

\clearpage
\begingroup
\begin{table}[!htb]
\centering
\makebox[\textwidth][c]{%
\begin{minipage}{193mm}
\centering\fontsize{8.5}{10}\selectfont
\setlength{\tabcolsep}{1pt}
\renewcommand{\arraystretch}{1.08}
\caption{Pooled and cohort-stratified AUROC.}\label{tab:cohort-stratified-performance}
\begin{tabular}{@{}>{\raggedright\arraybackslash}m{32mm}>{\centering\arraybackslash}m{12.5mm}>{\centering\arraybackslash}m{18mm}*{4}{>{\centering\arraybackslash}m{13mm}}*{2}{>{\centering\arraybackslash}m{36mm}}@{}}
\toprule
Outcome & \shortstack{Cohorts\\($\geq$5 pos.)} & Pos. / $n$ & \multicolumn{2}{c}{PPG} & \multicolumn{2}{c}{Demo} & \multicolumn{2}{c}{$\Delta$ PPG $-$ Demo (95\% CI)} \\
\cmidrule(lr){4-5}\cmidrule(lr){6-7}\cmidrule(l){8-9}
 & & & Pooled & Stratified & Pooled & Stratified & Pooled & Stratified \\
\midrule
\multicolumn{9}{@{}l}{\textbf{Test set: core conditions}} \\*
\addlinespace[2pt]
Hypertension & 3 & 1,184 / 4,265 & 0.766 & 0.738 & 0.758 & 0.735 & {\fontsize{8}{9}\selectfont $+0.008\;(-0.003,\,0.019)$} & {\fontsize{8}{9}\selectfont $+0.003\;(-0.011,\,0.017)$} \\
\addlinespace[0.8pt]
Diabetes & 3 & 437 / 4,265 & 0.745 & 0.723 & 0.737 & 0.695 & {\fontsize{8}{9}\selectfont $+0.008\;(-0.012,\,0.029)$} & {\fontsize{8}{9}\selectfont $+0.028\;(0.002,\,0.053)$} \\
\addlinespace[0.8pt]
Heart disease & 3 & 232 / 4,265 & 0.743 & 0.724 & 0.720 & 0.684 & {\fontsize{8}{9}\selectfont $+0.023\;(-0.002,\,0.047)$} & {\fontsize{8}{9}\selectfont $+0.040\;(0.013,\,0.069)$} \\
\addlinespace[0.8pt]
High cholesterol & 3 & 782 / 4,265 & 0.723 & 0.709 & 0.746 & 0.740 & {\fontsize{8}{9}\selectfont $-0.023\;(-0.035,\,-0.011)$} & {\fontsize{8}{9}\selectfont $-0.031\;(-0.047,\,-0.015)$} \\
\addlinespace[0.8pt]
Kidney disease & 3 & 112 / 4,024 & 0.806 & 0.774 & 0.659 & 0.594 & {\fontsize{8}{9}\selectfont $+0.147\;(0.098,\,0.196)$} & {\fontsize{8}{9}\selectfont $+0.179\;(0.125,\,0.235)$} \\
\addlinespace[0.8pt]
High BP status & 1 & 175 / 638 & 0.826 & 0.826 & 0.629 & 0.629 & {\fontsize{8}{9}\selectfont $+0.197\;(0.151,\,0.242)$} & {\fontsize{8}{9}\selectfont $+0.197\;(0.153,\,0.244)$} \\
\addlinespace[0.8pt]
\midrule
\textbf{Core average} &  &  & 0.768 & 0.749 & 0.708 & 0.680 & {\fontsize{8}{9}\selectfont $+0.060\;(0.047,\,0.074)$} & {\fontsize{8}{9}\selectfont $+0.069\;(0.055,\,0.085)$} \\
\addlinespace[3pt]
\midrule[0.8pt]
\multicolumn{9}{@{}l}{\textbf{Test set: secondary outcomes}} \\*
\addlinespace[2pt]
Coronary artery disease\textsuperscript{$\ddagger$} & 3 & 61 / 4,214 & 0.805 & 0.762 & 0.771 & 0.731 & {\fontsize{8}{9}\selectfont $+0.034\;(-0.031,\,0.100)$} & {\fontsize{8}{9}\selectfont $+0.031\;(-0.038,\,0.101)$} \\
\addlinespace[0.8pt]
Myocardial infarction & 3 & 41 / 3,973 & 0.746 & 0.740 & 0.773 & 0.768 & {\fontsize{8}{9}\selectfont $-0.027\;(-0.096,\,0.042)$} & {\fontsize{8}{9}\selectfont $-0.028\;(-0.099,\,0.047)$} \\
\addlinespace[0.8pt]
Cardiomyopathy\textsuperscript{$\ddagger$} & 1 of 2 & 18 / 3,313 & 0.746 & 0.743 & 0.593 & 0.578 & {\fontsize{8}{9}\selectfont $+0.152\;(-0.014,\,0.318)$} & {\fontsize{8}{9}\selectfont $+0.165\;(0.026,\,0.340)$} \\
\addlinespace[0.8pt]
Heart failure & 2 of 3 & 45 / 4,214 & 0.768 & 0.735 & 0.668 & 0.660 & {\fontsize{8}{9}\selectfont $+0.101\;(0.018,\,0.183)$} & {\fontsize{8}{9}\selectfont $+0.074\;(-0.008,\,0.154)$} \\
\addlinespace[0.8pt]
Arrhythmia\textsuperscript{$\ddagger$} & 3 & 101 / 4,255 & 0.786 & 0.694 & 0.756 & 0.653 & {\fontsize{8}{9}\selectfont $+0.030\;(-0.009,\,0.069)$} & {\fontsize{8}{9}\selectfont $+0.041\;(-0.020,\,0.099)$} \\
\addlinespace[0.8pt]
Atrial fibrillation & 1 & 11 / 607 & 0.785 & 0.785 & 0.690 & 0.690 & {\fontsize{8}{9}\selectfont $+0.095\;(-0.057,\,0.246)$} & {\fontsize{8}{9}\selectfont $+0.095\;(-0.050,\,0.250)$} \\
\addlinespace[0.8pt]
Pacemaker\textsuperscript{$\ddagger$} & 1 of 2 & 11 / 645 & 0.867 & 0.866 & 0.762 & 0.761 & {\fontsize{8}{9}\selectfont $+0.105\;(-0.051,\,0.261)$} & {\fontsize{8}{9}\selectfont $+0.105\;(-0.044,\,0.256)$} \\
\addlinespace[0.8pt]
Stroke\textsuperscript{$\ddagger$} & 1 of 2 & 41 / 1,302 & 0.796 & 0.682 & 0.764 & 0.702 & {\fontsize{8}{9}\selectfont $+0.032\;(-0.041,\,0.105)$} & {\fontsize{8}{9}\selectfont $-0.019\;(-0.107,\,0.068)$} \\
\addlinespace[0.8pt]
BP medications & 2 & 653 / 3,349 & 0.790 & 0.767 & 0.803 & 0.773 & {\fontsize{8}{9}\selectfont $-0.013\;(-0.028,\,0.002)$} & {\fontsize{8}{9}\selectfont $-0.006\;(-0.023,\,0.012)$} \\
\addlinespace[0.8pt]
ACE inhibitors & 1 & 37 / 332 & 0.708 & 0.708 & 0.678 & 0.678 & {\fontsize{8}{9}\selectfont $+0.030\;(-0.051,\,0.112)$} & {\fontsize{8}{9}\selectfont $+0.030\;(-0.053,\,0.114)$} \\
\addlinespace[0.8pt]
ARBs & 1 & 40 / 335 & 0.695 & 0.695 & 0.759 & 0.759 & {\fontsize{8}{9}\selectfont $-0.063\;(-0.133,\,0.006)$} & {\fontsize{8}{9}\selectfont $-0.063\;(-0.138,\,0.008)$} \\
\addlinespace[0.8pt]
Beta blockers & 1 & 31 / 335 & 0.793 & 0.793 & 0.762 & 0.762 & {\fontsize{8}{9}\selectfont $+0.031\;(-0.056,\,0.118)$} & {\fontsize{8}{9}\selectfont $+0.031\;(-0.059,\,0.120)$} \\
\addlinespace[0.8pt]
Calcium-channel blockers & 1 & 52 / 336 & 0.692 & 0.692 & 0.687 & 0.687 & {\fontsize{8}{9}\selectfont $+0.005\;(-0.068,\,0.077)$} & {\fontsize{8}{9}\selectfont $+0.005\;(-0.067,\,0.073)$} \\
\addlinespace[0.8pt]
Diuretics & 1 & 20 / 333 & 0.729 & 0.729 & 0.659 & 0.659 & {\fontsize{8}{9}\selectfont $+0.070\;(-0.061,\,0.201)$} & {\fontsize{8}{9}\selectfont $+0.070\;(-0.075,\,0.198)$} \\
\addlinespace[0.8pt]
Cancer & 2 & 67 / 1,061 & 0.697 & 0.692 & 0.757 & 0.753 & {\fontsize{8}{9}\selectfont $-0.060\;(-0.105,\,-0.015)$} & {\fontsize{8}{9}\selectfont $-0.061\;(-0.109,\,-0.009)$} \\
\addlinespace[0.8pt]
Hyperthyroidism & 2 & 17 / 1,019 & 0.634 & 0.634 & 0.524 & 0.541 & {\fontsize{8}{9}\selectfont $+0.109\;(-0.043,\,0.262)$} & {\fontsize{8}{9}\selectfont $+0.093\;(-0.067,\,0.242)$} \\
\addlinespace[0.8pt]
Hypothyroidism\textsuperscript{$\ddagger$} & 2 & 48 / 1,037 & 0.700 & 0.661 & 0.683 & 0.706 & {\fontsize{8}{9}\selectfont $+0.017\;(-0.069,\,0.102)$} & {\fontsize{8}{9}\selectfont $-0.045\;(-0.130,\,0.036)$} \\
\addlinespace[0.8pt]
ADD/ADHD & 1 & 7 / 397 & 0.913 & 0.913 & 0.888 & 0.888 & {\fontsize{8}{9}\selectfont $+0.024\;(-0.013,\,0.062)$} & {\fontsize{8}{9}\selectfont $+0.024\;(-0.018,\,0.063)$} \\
\addlinespace[0.8pt]
Anxiety\textsuperscript{$\ddagger$} & 2 & 234 / 1,048 & 0.727 & 0.633 & 0.730 & 0.706 & {\fontsize{8}{9}\selectfont $-0.003\;(-0.037,\,0.031)$} & {\fontsize{8}{9}\selectfont $-0.073\;(-0.112,\,-0.033)$} \\
\addlinespace[0.8pt]
Bipolar disorder & 2 & 29 / 1,024 & 0.622 & 0.622 & 0.665 & 0.681 & {\fontsize{8}{9}\selectfont $-0.043\;(-0.179,\,0.092)$} & {\fontsize{8}{9}\selectfont $-0.059\;(-0.193,\,0.068)$} \\
\addlinespace[0.8pt]
Depression\textsuperscript{$\ddagger$} & 2 & 212 / 1,046 & 0.713 & 0.648 & 0.681 & 0.657 & {\fontsize{8}{9}\selectfont $+0.032\;(-0.007,\,0.071)$} & {\fontsize{8}{9}\selectfont $-0.009\;(-0.054,\,0.037)$} \\
\addlinespace[0.8pt]
PTSD\textsuperscript{$\ddagger$} & 1 of 2 & 55 / 1,029 & 0.734 & 0.630 & 0.723 & 0.669 & {\fontsize{8}{9}\selectfont $+0.011\;(-0.049,\,0.071)$} & {\fontsize{8}{9}\selectfont $-0.039\;(-0.105,\,0.033)$} \\
\addlinespace[0.8pt]
Schizophrenia\textsuperscript{$\ddagger$} & 1 of 2 & 8 / 1,016 & 0.809 & 0.732 & 0.664 & 0.627 & {\fontsize{8}{9}\selectfont $+0.145\;(-0.015,\,0.306)$} & {\fontsize{8}{9}\selectfont $+0.105\;(-0.106,\,0.332)$} \\
\addlinespace[0.8pt]
Pregnancy complications & 1 & 9 / 161 & 0.830 & 0.830 & 0.543 & 0.543 & {\fontsize{8}{9}\selectfont $+0.287\;(0.002,\,0.573)$} & {\fontsize{8}{9}\selectfont $+0.287\;(0.001,\,0.597)$} \\
\addlinespace[0.8pt]
Lung disease & 3 & 258 / 3,846 & 0.636 & 0.550 & 0.600 & 0.559 & {\fontsize{8}{9}\selectfont $+0.036\;(-0.006,\,0.078)$} & {\fontsize{8}{9}\selectfont $-0.010\;(-0.055,\,0.036)$} \\
\addlinespace[0.8pt]
Asthma\textsuperscript{$\ddagger$} & 3 & 202 / 3,845 & 0.625 & 0.509 & 0.564 & 0.524 & {\fontsize{8}{9}\selectfont $+0.061\;(0.005,\,0.118)$} & {\fontsize{8}{9}\selectfont $-0.015\;(-0.074,\,0.047)$} \\
\addlinespace[0.8pt]
COPD & 3 & 63 / 3,845 & 0.838 & 0.812 & 0.746 & 0.749 & {\fontsize{8}{9}\selectfont $+0.092\;(0.026,\,0.157)$} & {\fontsize{8}{9}\selectfont $+0.063\;(-0.001,\,0.125)$} \\
\addlinespace[0.8pt]
Sleep apnea & 2 & 110 / 1,061 & 0.642 & 0.642 & 0.623 & 0.630 & {\fontsize{8}{9}\selectfont $+0.019\;(-0.033,\,0.072)$} & {\fontsize{8}{9}\selectfont $+0.013\;(-0.032,\,0.065)$} \\
\addlinespace[0.8pt]
Heart surgery & 1 & 35 / 401 & 0.723 & 0.723 & 0.685 & 0.685 & {\fontsize{8}{9}\selectfont $+0.038\;(-0.079,\,0.155)$} & {\fontsize{8}{9}\selectfont $+0.038\;(-0.082,\,0.160)$} \\
\addlinespace[0.8pt]
Stent placement & 1 & 14 / 386 & 0.799 & 0.799 & 0.723 & 0.723 & {\fontsize{8}{9}\selectfont $+0.075\;(-0.039,\,0.190)$} & {\fontsize{8}{9}\selectfont $+0.075\;(-0.034,\,0.203)$} \\
\addlinespace[0.8pt]
Active smoker & 2 & 1,122 / 3,343 & 0.779 & 0.779 & 0.555 & 0.568 & {\fontsize{8}{9}\selectfont $+0.224\;(0.199,\,0.249)$} & {\fontsize{8}{9}\selectfont $+0.211\;(0.189,\,0.235)$} \\
\addlinespace[0.8pt]
\midrule
\textbf{Mean, 37 outcomes} &  &  & 0.750 & 0.721 & 0.695 & 0.680 &  &  \\
\addlinespace[3pt]
\bottomrule\end{tabular}
\par\smallskip
{\raggedright\fontsize{8}{9.5}\selectfont Values are participant-level AUROCs; paired differences include 95\% CIs. AUROC: area under the receiver operating characteristic curve; CI: confidence interval; BMI: body mass index; BP: blood pressure; PPG: photoplethysmography. ACE: angiotensin-converting enzyme; ADD: attention-deficit disorder; ADHD: attention-deficit hyperactivity disorder; ARBs: angiotensin receptor blockers; COPD: chronic obstructive pulmonary disease; PTSD: post-traumatic stress disorder. Demo uses age, sex and BMI. Cohort-stratified AUROC combines within-cohort AUROCs weighted by positive counts. Cohorts without both classes contribute nothing; cohorts with 1--4 positives contribute to stratification. The cohort column counts labeled cohorts with at least five positives. Dashes indicate unavailable estimates or fewer than five positives in the evaluation set. Difference CIs use paired participant bootstrap resampling stratified by cohort. An outcome measured in only one cohort has identical pooled and stratified point estimates. Core averages use six conditions in the test set and five in the independent test; overall means use the 37 and 19 reportable non-demographic outcomes, respectively. \textsuperscript{$\ddagger$}Pooled PPG AUROC exceeds every reportable cohort-level PPG AUROC in Supplementary Table~\ref{tab:independent-cohorts}.\par}
\end{minipage}}
\end{table}
\clearpage
\begin{table}[!htb]
\ContinuedFloat
\centering
\makebox[\textwidth][c]{%
\begin{minipage}{193mm}
\centering\fontsize{8.5}{10}\selectfont
\setlength{\tabcolsep}{1pt}
\renewcommand{\arraystretch}{1.08}
\caption[]{Pooled and cohort-stratified AUROC (continued).}
\begin{tabular}{@{}>{\raggedright\arraybackslash}m{32mm}>{\centering\arraybackslash}m{12.5mm}>{\centering\arraybackslash}m{18mm}*{4}{>{\centering\arraybackslash}m{13mm}}*{2}{>{\centering\arraybackslash}m{36mm}}@{}}
\toprule
Outcome & \shortstack{Cohorts\\($\geq$5 pos.)} & Pos. / $n$ & \multicolumn{2}{c}{PPG} & \multicolumn{2}{c}{Demo} & \multicolumn{2}{c}{$\Delta$ PPG $-$ Demo (95\% CI)} \\
\cmidrule(lr){4-5}\cmidrule(lr){6-7}\cmidrule(l){8-9}
 & & & Pooled & Stratified & Pooled & Stratified & Pooled & Stratified \\
\midrule
\multicolumn{9}{@{}l}{\textbf{Independent test: core conditions}} \\*
\addlinespace[2pt]
Hypertension & 2 & 104 / 272 & 0.723 & 0.737 & 0.729 & 0.748 & {\fontsize{8}{9}\selectfont $-0.006\;(-0.054,\,0.043)$} & {\fontsize{8}{9}\selectfont $-0.011\;(-0.070,\,0.044)$} \\
\addlinespace[0.8pt]
Diabetes & 2 & 65 / 272 & 0.751 & 0.733 & 0.684 & 0.705 & {\fontsize{8}{9}\selectfont $+0.067\;(0.002,\,0.132)$} & {\fontsize{8}{9}\selectfont $+0.028\;(-0.044,\,0.095)$} \\
\addlinespace[0.8pt]
Heart disease & 2 & 57 / 272 & 0.807 & 0.806 & 0.769 & 0.790 & {\fontsize{8}{9}\selectfont $+0.038\;(-0.026,\,0.102)$} & {\fontsize{8}{9}\selectfont $+0.016\;(-0.052,\,0.087)$} \\
\addlinespace[0.8pt]
High cholesterol & 2 & 76 / 271 & 0.741 & 0.738 & 0.770 & 0.773 & {\fontsize{8}{9}\selectfont $-0.029\;(-0.086,\,0.028)$} & {\fontsize{8}{9}\selectfont $-0.034\;(-0.094,\,0.022)$} \\
\addlinespace[0.8pt]
Kidney disease\textsuperscript{$\ddagger$} & 1 of 2 & 33 / 272 & 0.728 & 0.753 & 0.482 & 0.555 & {\fontsize{8}{9}\selectfont $+0.246\;(0.135,\,0.357)$} & {\fontsize{8}{9}\selectfont $+0.198\;(0.082,\,0.323)$} \\
\addlinespace[0.8pt]
High BP status & --- & 0 / 0 & --- & --- & --- & --- & --- & --- \\
\addlinespace[0.8pt]
\midrule
\textbf{Core average} &  &  & 0.750 & 0.753 & 0.687 & 0.714 & {\fontsize{8}{9}\selectfont $+0.063\;(0.018,\,0.106)$} & {\fontsize{8}{9}\selectfont $+0.039\;(-0.007,\,0.084)$} \\
\addlinespace[3pt]
\midrule[0.8pt]
\multicolumn{9}{@{}l}{\textbf{Independent test: secondary outcomes}} \\*
\addlinespace[2pt]
Coronary artery disease & 1 of 2 & 21 / 272 & 0.798 & 0.829 & 0.504 & 0.620 & {\fontsize{8}{9}\selectfont $+0.294\;(0.171,\,0.418)$} & {\fontsize{8}{9}\selectfont $+0.209\;(0.085,\,0.342)$} \\
\addlinespace[0.8pt]
Myocardial infarction\textsuperscript{$\ddagger$} & 1 of 2 & 13 / 272 & 0.850 & 0.864 & 0.564 & 0.597 & {\fontsize{8}{9}\selectfont $+0.286\;(0.161,\,0.411)$} & {\fontsize{8}{9}\selectfont $+0.267\;(0.131,\,0.391)$} \\
\addlinespace[0.8pt]
Cardiomyopathy & 0 of 1 & 1 / 119 & --- & --- & --- & --- & --- & --- \\
\addlinespace[0.8pt]
Heart failure & 1 of 2 & 33 / 272 & 0.754 & 0.763 & 0.626 & 0.711 & {\fontsize{8}{9}\selectfont $+0.128\;(0.012,\,0.244)$} & {\fontsize{8}{9}\selectfont $+0.051\;(-0.073,\,0.163)$} \\
\addlinespace[0.8pt]
Arrhythmia & 2 & 34 / 272 & 0.801 & 0.802 & 0.810 & 0.825 & {\fontsize{8}{9}\selectfont $-0.009\;(-0.101,\,0.084)$} & {\fontsize{8}{9}\selectfont $-0.023\;(-0.123,\,0.077)$} \\
\addlinespace[0.8pt]
Atrial fibrillation & 1 & 19 / 153 & 0.646 & 0.646 & 0.743 & 0.743 & {\fontsize{8}{9}\selectfont $-0.097\;(-0.269,\,0.076)$} & {\fontsize{8}{9}\selectfont $-0.097\;(-0.278,\,0.084)$} \\
\addlinespace[0.8pt]
Pacemaker & 0 of 2 & 5 / 272 & 0.802 & 0.800 & 0.642 & 0.633 & {\fontsize{8}{9}\selectfont $+0.160\;(-0.172,\,0.493)$} & {\fontsize{8}{9}\selectfont $+0.167\;(-0.070,\,0.495)$} \\
\addlinespace[0.8pt]
Stroke & 1 & 11 / 153 & 0.645 & 0.645 & 0.659 & 0.659 & {\fontsize{8}{9}\selectfont $-0.013\;(-0.166,\,0.139)$} & {\fontsize{8}{9}\selectfont $-0.013\;(-0.170,\,0.158)$} \\
\addlinespace[0.8pt]
BP medications & 1 & 25 / 119 & 0.727 & 0.727 & 0.757 & 0.757 & {\fontsize{8}{9}\selectfont $-0.030\;(-0.113,\,0.052)$} & {\fontsize{8}{9}\selectfont $-0.030\;(-0.122,\,0.043)$} \\
\addlinespace[0.8pt]
ACE inhibitors & --- & 0 / 0 & --- & --- & --- & --- & --- & --- \\
\addlinespace[0.8pt]
ARBs & --- & 0 / 0 & --- & --- & --- & --- & --- & --- \\
\addlinespace[0.8pt]
Beta blockers & --- & 0 / 0 & --- & --- & --- & --- & --- & --- \\
\addlinespace[0.8pt]
Calcium-channel blockers & --- & 0 / 0 & --- & --- & --- & --- & --- & --- \\
\addlinespace[0.8pt]
Diuretics & --- & 0 / 0 & --- & --- & --- & --- & --- & --- \\
\addlinespace[0.8pt]
Cancer & 1 & 20 / 153 & 0.623 & 0.623 & 0.748 & 0.748 & {\fontsize{8}{9}\selectfont $-0.125\;(-0.242,\,-0.008)$} & {\fontsize{8}{9}\selectfont $-0.125\;(-0.240,\,-0.010)$} \\
\addlinespace[0.8pt]
Hyperthyroidism & --- & 0 / 0 & --- & --- & --- & --- & --- & --- \\
\addlinespace[0.8pt]
Hypothyroidism & --- & 0 / 0 & --- & --- & --- & --- & --- & --- \\
\addlinespace[0.8pt]
ADD/ADHD & --- & 0 / 0 & --- & --- & --- & --- & --- & --- \\
\addlinespace[0.8pt]
Anxiety & --- & 0 / 0 & --- & --- & --- & --- & --- & --- \\
\addlinespace[0.8pt]
Bipolar disorder & --- & 0 / 0 & --- & --- & --- & --- & --- & --- \\
\addlinespace[0.8pt]
Depression & --- & 0 / 0 & --- & --- & --- & --- & --- & --- \\
\addlinespace[0.8pt]
PTSD & --- & 0 / 0 & --- & --- & --- & --- & --- & --- \\
\addlinespace[0.8pt]
Schizophrenia & --- & 0 / 0 & --- & --- & --- & --- & --- & --- \\
\addlinespace[0.8pt]
Pregnancy complications & --- & 0 / 0 & --- & --- & --- & --- & --- & --- \\
\addlinespace[0.8pt]
Lung disease & 2 & 40 / 272 & 0.558 & 0.567 & 0.672 & 0.626 & {\fontsize{8}{9}\selectfont $-0.114\;(-0.205,\,-0.023)$} & {\fontsize{8}{9}\selectfont $-0.059\;(-0.158,\,0.037)$} \\
\addlinespace[0.8pt]
Asthma & 1 of 2 & 28 / 271 & 0.550 & 0.599 & 0.627 & 0.554 & {\fontsize{8}{9}\selectfont $-0.077\;(-0.214,\,0.060)$} & {\fontsize{8}{9}\selectfont $+0.045\;(-0.098,\,0.194)$} \\
\addlinespace[0.8pt]
COPD\textsuperscript{$\ddagger$} & 1 of 2 & 16 / 271 & 0.707 & 0.682 & 0.772 & 0.749 & {\fontsize{8}{9}\selectfont $-0.065\;(-0.162,\,0.032)$} & {\fontsize{8}{9}\selectfont $-0.067\;(-0.168,\,0.047)$} \\
\addlinespace[0.8pt]
Sleep apnea & 1 & 30 / 153 & 0.770 & 0.770 & 0.697 & 0.697 & {\fontsize{8}{9}\selectfont $+0.073\;(-0.036,\,0.181)$} & {\fontsize{8}{9}\selectfont $+0.073\;(-0.038,\,0.180)$} \\
\addlinespace[0.8pt]
Heart surgery & --- & 0 / 0 & --- & --- & --- & --- & --- & --- \\
\addlinespace[0.8pt]
Stent placement & --- & 0 / 0 & --- & --- & --- & --- & --- & --- \\
\addlinespace[0.8pt]
Active smoker & 2 & 107 / 272 & 0.660 & 0.616 & 0.450 & 0.514 & {\fontsize{8}{9}\selectfont $+0.210\;(0.111,\,0.309)$} & {\fontsize{8}{9}\selectfont $+0.102\;(0.001,\,0.201)$} \\
\addlinespace[0.8pt]
\midrule
\textbf{Mean, 19 outcomes} &  &  & 0.718 & 0.721 & 0.669 & 0.684 &  &  \\
\addlinespace[3pt]
\bottomrule\end{tabular}
\par\smallskip
{\raggedright\fontsize{8}{9.5}\selectfont Values are participant-level AUROCs; paired differences include 95\% CIs. AUROC: area under the receiver operating characteristic curve; CI: confidence interval; BMI: body mass index; BP: blood pressure; PPG: photoplethysmography. ACE: angiotensin-converting enzyme; ADD: attention-deficit disorder; ADHD: attention-deficit hyperactivity disorder; ARBs: angiotensin receptor blockers; COPD: chronic obstructive pulmonary disease; PTSD: post-traumatic stress disorder. Demo uses age, sex and BMI. Cohort-stratified AUROC combines within-cohort AUROCs weighted by positive counts. Cohorts without both classes contribute nothing; cohorts with 1--4 positives contribute to stratification. The cohort column counts labeled cohorts with at least five positives. Dashes indicate unavailable estimates or fewer than five positives in the evaluation set. Difference CIs use paired participant bootstrap resampling stratified by cohort. An outcome measured in only one cohort has identical pooled and stratified point estimates. Core averages use six conditions in the test set and five in the independent test; overall means use the 37 and 19 reportable non-demographic outcomes, respectively. \textsuperscript{$\ddagger$}Pooled PPG AUROC exceeds every reportable cohort-level PPG AUROC in Supplementary Table~\ref{tab:independent-cohorts}.\par}
\end{minipage}}
\end{table}
\endgroup

\clearpage
\begingroup
\begin{table}[!htb]
\caption{Within-group AUROC among participants stratified by age, sex and BMI.}\label{tab:within-group-performance}
\centering
\fontsize{9}{10}\selectfont
\setlength{\tabcolsep}{2pt}
\renewcommand{\arraystretch}{1.12}
\begin{tabular}{@{}>{\raggedright\arraybackslash}m{27mm}*{3}{>{\centering\arraybackslash}m{\dimexpr(\linewidth-85mm-10\tabcolsep)/3\relax}}>{\centering\arraybackslash}m{22mm}>{\centering\arraybackslash}m{36mm}@{}}
\toprule
Condition & Demo & PPG & Demo + PPG & \multicolumn{2}{c}{$\Delta$ AUROC} \\
 & & & & \mbox{PPG $-$ Demo} & \mbox{Demo + PPG $-$ Demo} \\
\midrule
\multicolumn{6}{@{}l}{\textbf{Test set}} \\*
\addlinespace[2pt]
\quad Hypertension & $0.530$ & $0.615$ & $\mathbf{0.629}$ & $+0.085$ & $+0.099$ \\*
 & {\footnotesize $(0.505,\,0.554)$} & {\footnotesize $(0.592,\,0.642)$} & {\footnotesize $(0.604,\,0.653)$} & {\footnotesize $(0.054,\,0.115)$} & {\footnotesize $(0.070,\,0.128)$} \\
\addlinespace[3pt]
\quad Diabetes & $0.529$ & $0.618$ & $\mathbf{0.628}$ & $+0.089$ & $+0.099$ \\*
 & {\footnotesize $(0.497,\,0.559)$} & {\footnotesize $(0.588,\,0.647)$} & {\footnotesize $(0.599,\,0.658)$} & {\footnotesize $(0.049,\,0.127)$} & {\footnotesize $(0.063,\,0.136)$} \\
\addlinespace[3pt]
\quad Heart disease & $0.499$ & $0.630$ & $\mathbf{0.637}$ & $+0.131$ & $+0.138$ \\*
 & {\footnotesize $(0.462,\,0.539)$} & {\footnotesize $(0.586,\,0.671)$} & {\footnotesize $(0.592,\,0.678)$} & {\footnotesize $(0.076,\,0.184)$} & {\footnotesize $(0.086,\,0.190)$} \\
\addlinespace[3pt]
\quad High cholesterol & $0.505$ & $0.535$ & $\mathbf{0.557}$ & $+0.031$ & $+0.052$ \\*
 & {\footnotesize $(0.479,\,0.531)$} & {\footnotesize $(0.509,\,0.561)$} & {\footnotesize $(0.530,\,0.584)$} & {\footnotesize $(-0.005,\,0.065)$} & {\footnotesize $(0.023,\,0.081)$} \\
\addlinespace[3pt]
\quad Kidney disease & $0.529$ & $\mathbf{0.709}$ & $0.707$ & $+0.181$ & $+0.179$ \\*
 & {\footnotesize $(0.471,\,0.588)$} & {\footnotesize $(0.648,\,0.764)$} & {\footnotesize $(0.646,\,0.765)$} & {\footnotesize $(0.102,\,0.262)$} & {\footnotesize $(0.100,\,0.255)$} \\
\addlinespace[3pt]
\quad High BP status & $0.536$ & $0.804$ & $\mathbf{0.809}$ & $+0.268$ & $+0.273$ \\*
 & {\footnotesize $(0.466,\,0.600)$} & {\footnotesize $(0.752,\,0.853)$} & {\footnotesize $(0.759,\,0.859)$} & {\footnotesize $(0.188,\,0.342)$} & {\footnotesize $(0.193,\,0.349)$} \\
\addlinespace[3pt]
\addlinespace[2pt]
\midrule
\addlinespace[2pt]
\quad \textbf{Average} & $0.521$ & $0.652$ & $\mathbf{0.661}$ & $+0.131$ & $+0.140$ \\*
 & {\footnotesize $(0.501,\,0.542)$} & {\footnotesize $(0.633,\,0.670)$} & {\footnotesize $(0.644,\,0.678)$} & {\footnotesize $(0.104,\,0.156)$} & {\footnotesize $(0.115,\,0.163)$} \\
\addlinespace[3pt]
\midrule[0.8pt]
\addlinespace[4pt]
\multicolumn{6}{@{}l}{\textbf{Independent test}} \\*
\addlinespace[2pt]
\quad Hypertension & $0.464$ & $0.537$ & $\mathbf{0.574}$ & $+0.074$ & $+0.110$ \\*
 & {\footnotesize $(0.353,\,0.591)$} & {\footnotesize $(0.413,\,0.653)$} & {\footnotesize $(0.470,\,0.703)$} & {\footnotesize $(-0.126,\,0.234)$} & {\footnotesize $(-0.027,\,0.255)$} \\
\addlinespace[3pt]
\quad Diabetes & $0.408$ & $\mathbf{0.649}$ & $0.615$ & $+0.242$ & $+0.208$ \\*
 & {\footnotesize $(0.271,\,0.538)$} & {\footnotesize $(0.539,\,0.809)$} & {\footnotesize $(0.497,\,0.784)$} & {\footnotesize $(0.087,\,0.486)$} & {\footnotesize $(0.066,\,0.443)$} \\
\addlinespace[3pt]
\quad Heart disease & $0.571$ & $\mathbf{0.800}$ & $\mathbf{0.800}$ & $+0.229$ & $+0.229$ \\*
 & {\footnotesize $(0.431,\,0.728)$} & {\footnotesize $(0.643,\,0.905)$} & {\footnotesize $(0.648,\,0.918)$} & {\footnotesize $(0.029,\,0.397)$} & {\footnotesize $(0.046,\,0.398)$} \\
\addlinespace[3pt]
\quad High cholesterol & $\mathbf{0.537}$ & $0.536$ & $0.525$ & $-0.001$ & $-0.013$ \\*
 & {\footnotesize $(0.390,\,0.672)$} & {\footnotesize $(0.408,\,0.689)$} & {\footnotesize $(0.390,\,0.670)$} & {\footnotesize $(-0.205,\,0.213)$} & {\footnotesize $(-0.162,\,0.183)$} \\
\addlinespace[3pt]
\quad Kidney disease & $0.562$ & $\mathbf{0.654}$ & $0.651$ & $+0.092$ & $+0.090$ \\*
 & {\footnotesize $(0.382,\,0.732)$} & {\footnotesize $(0.493,\,0.826)$} & {\footnotesize $(0.494,\,0.819)$} & {\footnotesize $(-0.136,\,0.354)$} & {\footnotesize $(-0.128,\,0.337)$} \\
\addlinespace[3pt]
\quad High BP status & --- & --- & --- & --- & --- \\
\addlinespace[3pt]
\addlinespace[2pt]
\midrule
\addlinespace[2pt]
\quad \textbf{Average} & $0.508$ & $\mathbf{0.635}$ & $0.633$ & $+0.127$ & $+0.125$ \\*
 & {\footnotesize $(0.418,\,0.598)$} & {\footnotesize $(0.557,\,0.723)$} & {\footnotesize $(0.572,\,0.716)$} & {\footnotesize $(0.012,\,0.248)$} & {\footnotesize $(0.032,\,0.234)$} \\
\addlinespace[3pt]
\bottomrule
\end{tabular}
\par\smallskip
\begin{minipage}{\linewidth}\fontsize{8.5}{10}\selectfont
AUROC and paired differences (95\% CI). AUROC: area under the receiver operating characteristic curve; CI: confidence interval; BMI: body mass index; BP: blood pressure; PPG: photoplethysmography. Demo uses age, sex and BMI. AUROCs within joint age $\times$ sex $\times$ BMI groups containing both classes are weighted by positive-case counts. CIs use 2,000 participant bootstrap resamples, recomputing group AUROCs and weights; difference CIs are paired. Average is the unweighted mean across six core conditions in the test set and five in the independent test. Bold indicates the highest model AUROC in each row, including ties. Dashes indicate unavailable data.
\end{minipage}
\end{table}
\endgroup

\clearpage
\begingroup
\begin{table}[!htb]
\caption{Partial ROC area and average precision for the core conditions.}\label{tab:core-pauc-auprc}
\centering
\fontsize{9}{10}\selectfont
\setlength{\tabcolsep}{1pt}
\renewcommand{\arraystretch}{1.12}
\begin{tabular}{@{}>{\raggedright\arraybackslash}m{27mm}>{\centering\arraybackslash}m{16mm}*{6}{>{\centering\arraybackslash}m{\dimexpr(\linewidth-43mm-14\tabcolsep)/6\relax}}@{}}
\toprule
Condition & Prevalence (\%) & \multicolumn{3}{c}{pAUC} & \multicolumn{3}{c}{AP} \\
\cmidrule(lr){3-5}\cmidrule(l){6-8}
 & & {\fontsize{8}{9}\selectfont Demo} & {\fontsize{8}{9}\selectfont PPG} & {\fontsize{8}{9}\selectfont Demo + PPG} & {\fontsize{8}{9}\selectfont Demo} & {\fontsize{8}{9}\selectfont PPG} & {\fontsize{8}{9}\selectfont Demo + PPG} \\
\midrule
\multicolumn{8}{@{}l}{\textbf{Test set}} \\*
\addlinespace[2pt]
\quad Hypertension & $27.8$ & $0.577$ & $0.595$ & $\mathbf{0.622}$ & $0.535$ & $0.551$ & $\mathbf{0.601}$ \\*
 &  & {\fontsize{8}{9}\selectfont $(0.563,\,0.593)$} & {\fontsize{8}{9}\selectfont $(0.582,\,0.611)$} & {\fontsize{8}{9}\selectfont $(0.606,\,0.639)$} & {\fontsize{8}{9}\selectfont $(0.507,\,0.567)$} & {\fontsize{8}{9}\selectfont $(0.521,\,0.582)$} & {\fontsize{8}{9}\selectfont $(0.572,\,0.633)$} \\
\addlinespace[3pt]
\quad Diabetes & $10.2$ & $0.547$ & $0.585$ & $\mathbf{0.594}$ & $0.210$ & $0.260$ & $\mathbf{0.287}$ \\*
 &  & {\fontsize{8}{9}\selectfont $(0.531,\,0.563)$} & {\fontsize{8}{9}\selectfont $(0.565,\,0.602)$} & {\fontsize{8}{9}\selectfont $(0.574,\,0.613)$} & {\fontsize{8}{9}\selectfont $(0.186,\,0.239)$} & {\fontsize{8}{9}\selectfont $(0.227,\,0.300)$} & {\fontsize{8}{9}\selectfont $(0.250,\,0.330)$} \\
\addlinespace[3pt]
\quad Heart disease & $5.4$ & $0.579$ & $0.605$ & $\mathbf{0.616}$ & $0.147$ & $0.193$ & $\mathbf{0.208}$ \\*
 &  & {\fontsize{8}{9}\selectfont $(0.556,\,0.603)$} & {\fontsize{8}{9}\selectfont $(0.579,\,0.634)$} & {\fontsize{8}{9}\selectfont $(0.588,\,0.647)$} & {\fontsize{8}{9}\selectfont $(0.120,\,0.191)$} & {\fontsize{8}{9}\selectfont $(0.151,\,0.253)$} & {\fontsize{8}{9}\selectfont $(0.168,\,0.276)$} \\
\addlinespace[3pt]
\quad High cholesterol & $18.3$ & $0.570$ & $0.573$ & $\mathbf{0.586}$ & $0.386$ & $0.371$ & $\mathbf{0.411}$ \\*
 &  & {\fontsize{8}{9}\selectfont $(0.556,\,0.587)$} & {\fontsize{8}{9}\selectfont $(0.559,\,0.587)$} & {\fontsize{8}{9}\selectfont $(0.572,\,0.602)$} & {\fontsize{8}{9}\selectfont $(0.352,\,0.422)$} & {\fontsize{8}{9}\selectfont $(0.340,\,0.411)$} & {\fontsize{8}{9}\selectfont $(0.379,\,0.446)$} \\
\addlinespace[3pt]
\quad Kidney disease & $2.8$ & $0.554$ & $0.660$ & $\mathbf{0.666}$ & $0.073$ & $0.193$ & $\mathbf{0.201}$ \\*
 &  & {\fontsize{8}{9}\selectfont $(0.526,\,0.585)$} & {\fontsize{8}{9}\selectfont $(0.617,\,0.702)$} & {\fontsize{8}{9}\selectfont $(0.624,\,0.708)$} & {\fontsize{8}{9}\selectfont $(0.045,\,0.124)$} & {\fontsize{8}{9}\selectfont $(0.133,\,0.278)$} & {\fontsize{8}{9}\selectfont $(0.137,\,0.286)$} \\
\addlinespace[3pt]
\quad High BP status & $27.4$ & $0.510$ & $0.638$ & $\mathbf{0.659}$ & $0.352$ & $0.644$ & $\mathbf{0.662}$ \\*
 &  & {\fontsize{8}{9}\selectfont $(0.493,\,0.533)$} & {\fontsize{8}{9}\selectfont $(0.593,\,0.691)$} & {\fontsize{8}{9}\selectfont $(0.616,\,0.707)$} & {\fontsize{8}{9}\selectfont $(0.297,\,0.421)$} & {\fontsize{8}{9}\selectfont $(0.566,\,0.718)$} & {\fontsize{8}{9}\selectfont $(0.583,\,0.733)$} \\
\addlinespace[3pt]
\midrule[0.8pt]
\addlinespace[4pt]
\multicolumn{8}{@{}l}{\textbf{Independent test}} \\*
\addlinespace[2pt]
\quad Hypertension & $38.2$ & $0.528$ & $0.545$ & $\mathbf{0.566}$ & $0.557$ & $0.571$ & $\mathbf{0.632}$ \\*
 &  & {\fontsize{8}{9}\selectfont $(0.492,\,0.589)$} & {\fontsize{8}{9}\selectfont $(0.507,\,0.600)$} & {\fontsize{8}{9}\selectfont $(0.518,\,0.634)$} & {\fontsize{8}{9}\selectfont $(0.475,\,0.672)$} & {\fontsize{8}{9}\selectfont $(0.478,\,0.682)$} & {\fontsize{8}{9}\selectfont $(0.538,\,0.736)$} \\
\addlinespace[3pt]
\quad Diabetes & $23.9$ & $0.490$ & $0.558$ & $\mathbf{0.562}$ & $0.338$ & $0.464$ & $\mathbf{0.476}$ \\*
 &  & {\fontsize{8}{9}\selectfont $(0.475,\,0.526)$} & {\fontsize{8}{9}\selectfont $(0.515,\,0.607)$} & {\fontsize{8}{9}\selectfont $(0.510,\,0.630)$} & {\fontsize{8}{9}\selectfont $(0.264,\,0.443)$} & {\fontsize{8}{9}\selectfont $(0.359,\,0.574)$} & {\fontsize{8}{9}\selectfont $(0.372,\,0.601)$} \\
\addlinespace[3pt]
\quad Heart disease & $21.0$ & $0.613$ & $0.657$ & $\mathbf{0.683}$ & $0.519$ & $0.600$ & $\mathbf{0.639}$ \\*
 &  & {\fontsize{8}{9}\selectfont $(0.562,\,0.678)$} & {\fontsize{8}{9}\selectfont $(0.598,\,0.729)$} & {\fontsize{8}{9}\selectfont $(0.624,\,0.753)$} & {\fontsize{8}{9}\selectfont $(0.397,\,0.643)$} & {\fontsize{8}{9}\selectfont $(0.474,\,0.721)$} & {\fontsize{8}{9}\selectfont $(0.521,\,0.749)$} \\
\addlinespace[3pt]
\quad High cholesterol & $28.0$ & $\mathbf{0.618}$ & $0.590$ & $0.597$ & $\mathbf{0.574}$ & $0.547$ & $0.569$ \\*
 &  & {\fontsize{8}{9}\selectfont $(0.556,\,0.681)$} & {\fontsize{8}{9}\selectfont $(0.540,\,0.656)$} & {\fontsize{8}{9}\selectfont $(0.542,\,0.669)$} & {\fontsize{8}{9}\selectfont $(0.463,\,0.692)$} & {\fontsize{8}{9}\selectfont $(0.436,\,0.665)$} & {\fontsize{8}{9}\selectfont $(0.463,\,0.699)$} \\
\addlinespace[3pt]
\quad Kidney disease & $12.1$ & $0.521$ & $\mathbf{0.554}$ & $0.551$ & $0.184$ & $\mathbf{0.276}$ & $0.266$ \\*
 &  & {\fontsize{8}{9}\selectfont $(0.480,\,0.576)$} & {\fontsize{8}{9}\selectfont $(0.499,\,0.626)$} & {\fontsize{8}{9}\selectfont $(0.502,\,0.622)$} & {\fontsize{8}{9}\selectfont $(0.095,\,0.309)$} & {\fontsize{8}{9}\selectfont $(0.170,\,0.430)$} & {\fontsize{8}{9}\selectfont $(0.162,\,0.415)$} \\
\addlinespace[3pt]
\quad High BP status & --- & --- & --- & --- & --- & --- & --- \\
\addlinespace[3pt]
\bottomrule
\end{tabular}
\par\smallskip
\begin{minipage}{\linewidth}\fontsize{8.5}{10}\selectfont
Participant-level estimates (95\% CI). CI: confidence interval; BMI: body mass index; BP: blood pressure; PPG: photoplethysmography. pAUC is McClish-standardized partial ROC area at 90--100\% specificity (0.5, chance; 1, perfect discrimination), with CIs from 2,000 participant bootstrap resamples. AP: average precision. ROC: receiver operating characteristic. Prevalence uses participants with available labels. Demo uses age, sex and BMI. Bold indicates the highest estimate for each metric in each row, including ties. Dashes indicate unavailable estimates or fewer than five positive cases.
\end{minipage}
\end{table}
\endgroup

\clearpage
\begingroup
\begin{table}[!htb]
\caption{PPG performance at validation-selected cutoffs targeting 90\% specificity.}\label{tab:validation-operating-points}
\centering
\fontsize{9}{10}\selectfont
\setlength{\tabcolsep}{2pt}
\renewcommand{\arraystretch}{1.05}
\begin{tabular}{@{}>{\raggedright\arraybackslash}m{29mm}>{\centering\arraybackslash}m{18mm}*{4}{>{\centering\arraybackslash}m{\dimexpr(\linewidth-47mm-10\tabcolsep)/4\relax}}@{}}
\toprule
Condition & \shortstack{Prevalence\\(\%)} & \shortstack{Sensitivity\\(\%)\\(95\% CI)} & \shortstack{Specificity\\(\%)\\(95\% CI)} & \shortstack{PPV\\(\%)\\(95\% CI)} & \shortstack{NPV\\(\%)\\(95\% CI)} \\
\midrule
\multicolumn{6}{@{}l}{\textbf{Test set}} \\*
\addlinespace[2pt]
\quad Hypertension & 27.8 & $40.7$ & $88.7$ & $58.1$ & $79.6$ \\*
 &  & {\fontsize{8}{9}\selectfont $(37.9,\,43.5)$} & {\fontsize{8}{9}\selectfont $(87.5,\,89.8)$} & {\fontsize{8}{9}\selectfont $(54.7,\,61.4)$} & {\fontsize{8}{9}\selectfont $(78.2,\,80.9)$} \\
\addlinespace[2pt]
\quad Diabetes & 10.2 & $34.3$ & $89.6$ & $27.4$ & $92.3$ \\*
 &  & {\fontsize{8}{9}\selectfont $(30.0,\,38.9)$} & {\fontsize{8}{9}\selectfont $(88.6,\,90.5)$} & {\fontsize{8}{9}\selectfont $(23.8,\,31.3)$} & {\fontsize{8}{9}\selectfont $(91.4,\,93.1)$} \\
\addlinespace[2pt]
\quad Heart disease & 5.4 & $36.2$ & $90.5$ & $17.9$ & $96.1$ \\*
 &  & {\fontsize{8}{9}\selectfont $(30.3,\,42.6)$} & {\fontsize{8}{9}\selectfont $(89.5,\,91.3)$} & {\fontsize{8}{9}\selectfont $(14.7,\,21.6)$} & {\fontsize{8}{9}\selectfont $(95.4,\,96.7)$} \\
\addlinespace[2pt]
\quad High cholesterol & 18.3 & $31.2$ & $89.8$ & $40.7$ & $85.3$ \\*
 &  & {\fontsize{8}{9}\selectfont $(28.1,\,34.5)$} & {\fontsize{8}{9}\selectfont $(88.8,\,90.8)$} & {\fontsize{8}{9}\selectfont $(36.9,\,44.7)$} & {\fontsize{8}{9}\selectfont $(84.1,\,86.4)$} \\
\addlinespace[2pt]
\quad Kidney disease & 2.8 & $49.1$ & $89.0$ & $11.3$ & $98.4$ \\*
 &  & {\fontsize{8}{9}\selectfont $(40.0,\,58.2)$} & {\fontsize{8}{9}\selectfont $(88.0,\,89.9)$} & {\fontsize{8}{9}\selectfont $(8.8,\,14.4)$} & {\fontsize{8}{9}\selectfont $(97.9,\,98.8)$} \\
\addlinespace[2pt]
\quad High BP & 27.4 & $46.3$ & $92.0$ & $68.6$ & $81.9$ \\*
 &  & {\fontsize{8}{9}\selectfont $(39.1,\,53.7)$} & {\fontsize{8}{9}\selectfont $(89.2,\,94.1)$} & {\fontsize{8}{9}\selectfont $(59.8,\,76.3)$} & {\fontsize{8}{9}\selectfont $(78.4,\,85.0)$} \\
\addlinespace[2pt]
\midrule
\addlinespace[2pt]
\multicolumn{6}{@{}l}{\textbf{Independent test}} \\*
\addlinespace[2pt]
\quad Hypertension & 38.2 & $35.6$ & $83.3$ & $56.9$ & $67.6$ \\*
 &  & {\fontsize{8}{9}\selectfont $(27.0,\,45.1)$} & {\fontsize{8}{9}\selectfont $(77.0,\,88.2)$} & {\fontsize{8}{9}\selectfont $(44.8,\,68.2)$} & {\fontsize{8}{9}\selectfont $(61.0,\,73.6)$} \\
\addlinespace[2pt]
\quad Diabetes & 23.9 & $26.2$ & $87.9$ & $40.5$ & $79.1$ \\*
 &  & {\fontsize{8}{9}\selectfont $(17.0,\,38.0)$} & {\fontsize{8}{9}\selectfont $(82.8,\,91.7)$} & {\fontsize{8}{9}\selectfont $(27.0,\,55.5)$} & {\fontsize{8}{9}\selectfont $(73.4,\,83.9)$} \\
\addlinespace[2pt]
\quad Heart disease & 21.0 & $42.1$ & $90.7$ & $54.5$ & $85.5$ \\*
 &  & {\fontsize{8}{9}\selectfont $(30.2,\,55.0)$} & {\fontsize{8}{9}\selectfont $(86.1,\,93.9)$} & {\fontsize{8}{9}\selectfont $(40.1,\,68.3)$} & {\fontsize{8}{9}\selectfont $(80.4,\,89.5)$} \\
\addlinespace[2pt]
\quad High cholesterol & 28.0 & $32.9$ & $90.3$ & $56.8$ & $77.5$ \\*
 &  & {\fontsize{8}{9}\selectfont $(23.4,\,44.1)$} & {\fontsize{8}{9}\selectfont $(85.3,\,93.7)$} & {\fontsize{8}{9}\selectfont $(42.2,\,70.3)$} & {\fontsize{8}{9}\selectfont $(71.7,\,82.5)$} \\
\addlinespace[2pt]
\quad Kidney disease & 12.1 & $39.4$ & $87.9$ & $31.0$ & $91.3$ \\*
 &  & {\fontsize{8}{9}\selectfont $(24.7,\,56.3)$} & {\fontsize{8}{9}\selectfont $(83.1,\,91.4)$} & {\fontsize{8}{9}\selectfont $(19.1,\,46.0)$} & {\fontsize{8}{9}\selectfont $(87.0,\,94.3)$} \\
\addlinespace[2pt]
\bottomrule
\end{tabular}
\par\smallskip
\begin{minipage}{\linewidth}\fontsize{8}{9.5}\selectfont
Percentages with 95\% Wilson CIs, treating cutoffs as fixed. CI: confidence interval; BP: blood pressure; MSPC: Multisite Smartphone PPG Cohort; PPG: photoplethysmography. Condition-specific cutoffs selected for 90\% specificity in validation were applied unchanged to both test populations. PPV (positive predictive value) and NPV (negative predictive value) reflect each population\textquotesingle s observed prevalence. Prevalence uses participants with available labels. Measured high-BP status was available only in MSPC.
\end{minipage}
\end{table}
\endgroup

\clearpage
\begingroup
\begin{table}[!htb]
\caption{Model performance at test-selected 90\% specificity cutoffs.}\label{tab:test-threshold-models}
\centering
\fontsize{8}{9}\selectfont
\setlength{\tabcolsep}{1pt}
\renewcommand{\arraystretch}{1.12}
\begin{tabular}{@{}>{\raggedright\arraybackslash}m{23mm}*{9}{>{\centering\arraybackslash}m{\dimexpr(\linewidth-23mm-18\tabcolsep)/9\relax}}@{}}
\toprule
Condition & \multicolumn{3}{c}{Demographics} & \multicolumn{3}{c}{PPG} & \multicolumn{3}{c}{Demographics + PPG} \\
\cmidrule(lr){2-4}\cmidrule(lr){5-7}\cmidrule(l){8-10}
 & Sens (\%) & PPV (\%) & NPV (\%) & Sens (\%) & PPV (\%) & NPV (\%) & Sens (\%) & PPV (\%) & NPV (\%) \\
\midrule
\multicolumn{10}{@{}l}{\textbf{Test set}} \\*
\addlinespace[2pt]
\quad Hypertension & $35.7$ & $57.9$ & $78.5$ & $38.3$ & $59.5$ & $79.1$ & $43.3$ & $62.5$ & $80.5$ \\*
 & {\fontsize{8}{9}\selectfont $(33.0,38.5)$} & {\fontsize{8}{9}\selectfont $(54.3,61.4)$} & {\fontsize{8}{9}\selectfont $(77.1,79.8)$} & {\fontsize{8}{9}\selectfont $(35.5,41.1)$} & {\fontsize{8}{9}\selectfont $(56.0,63.0)$} & {\fontsize{8}{9}\selectfont $(77.8,80.5)$} & {\fontsize{8}{9}\selectfont $(40.5,46.2)$} & {\fontsize{8}{9}\selectfont $(59.1,65.7)$} & {\fontsize{8}{9}\selectfont $(79.2,81.8)$} \\
\addlinespace[3pt]
\quad Diabetes & $25.9$ & $22.8$ & $91.4$ & $33.9$ & $27.9$ & $92.3$ & $39.6$ & $31.2$ & $92.9$ \\*
 & {\fontsize{8}{9}\selectfont $(22.0,30.2)$} & {\fontsize{8}{9}\selectfont $(19.3,26.7)$} & {\fontsize{8}{9}\selectfont $(90.5,92.3)$} & {\fontsize{8}{9}\selectfont $(29.6,38.4)$} & {\fontsize{8}{9}\selectfont $(24.3,31.9)$} & {\fontsize{8}{9}\selectfont $(91.4,93.1)$} & {\fontsize{8}{9}\selectfont $(35.1,44.2)$} & {\fontsize{8}{9}\selectfont $(27.5,35.1)$} & {\fontsize{8}{9}\selectfont $(92.0,93.7)$} \\
\addlinespace[3pt]
\quad Heart disease & $32.3$ & $15.7$ & $95.9$ & $36.2$ & $17.2$ & $96.1$ & $40.5$ & $18.9$ & $96.3$ \\*
 & {\fontsize{8}{9}\selectfont $(26.6,38.6)$} & {\fontsize{8}{9}\selectfont $(12.7,19.2)$} & {\fontsize{8}{9}\selectfont $(95.2,96.4)$} & {\fontsize{8}{9}\selectfont $(30.3,42.6)$} & {\fontsize{8}{9}\selectfont $(14.2,20.9)$} & {\fontsize{8}{9}\selectfont $(95.4,96.7)$} & {\fontsize{8}{9}\selectfont $(34.4,46.9)$} & {\fontsize{8}{9}\selectfont $(15.7,22.6)$} & {\fontsize{8}{9}\selectfont $(95.7,96.9)$} \\
\addlinespace[3pt]
\quad High cholesterol & $32.0$ & $41.8$ & $85.5$ & $31.1$ & $41.1$ & $85.3$ & $35.3$ & $44.2$ & $86.1$ \\*
 & {\fontsize{8}{9}\selectfont $(28.8,35.3)$} & {\fontsize{8}{9}\selectfont $(37.9,45.8)$} & {\fontsize{8}{9}\selectfont $(84.3,86.6)$} & {\fontsize{8}{9}\selectfont $(27.9,34.4)$} & {\fontsize{8}{9}\selectfont $(37.2,45.1)$} & {\fontsize{8}{9}\selectfont $(84.1,86.4)$} & {\fontsize{8}{9}\selectfont $(32.0,38.7)$} & {\fontsize{8}{9}\selectfont $(40.4,48.2)$} & {\fontsize{8}{9}\selectfont $(84.9,87.2)$} \\
\addlinespace[3pt]
\quad Kidney disease & $25.0$ & $6.7$ & $97.7$ & $47.3$ & $11.9$ & $98.4$ & $50.9$ & $12.7$ & $98.5$ \\*
 & {\fontsize{8}{9}\selectfont $(17.9,33.8)$} & {\fontsize{8}{9}\selectfont $(4.7,9.5)$} & {\fontsize{8}{9}\selectfont $(97.1,98.1)$} & {\fontsize{8}{9}\selectfont $(38.3,56.5)$} & {\fontsize{8}{9}\selectfont $(9.2,15.3)$} & {\fontsize{8}{9}\selectfont $(97.9,98.7)$} & {\fontsize{8}{9}\selectfont $(41.8,60.0)$} & {\fontsize{8}{9}\selectfont $(10.0,16.1)$} & {\fontsize{8}{9}\selectfont $(98.0,98.8)$} \\
\addlinespace[3pt]
\quad High BP status & $14.9$ & $36.1$ & $73.7$ & $53.7$ & $67.1$ & $83.7$ & $52.0$ & $66.4$ & $83.2$ \\*
 & {\fontsize{8}{9}\selectfont $(10.3,20.9)$} & {\fontsize{8}{9}\selectfont $(26.0,47.6)$} & {\fontsize{8}{9}\selectfont $(69.9,77.1)$} & {\fontsize{8}{9}\selectfont $(46.3,60.9)$} & {\fontsize{8}{9}\selectfont $(59.0,74.4)$} & {\fontsize{8}{9}\selectfont $(80.2,86.7)$} & {\fontsize{8}{9}\selectfont $(44.6,59.3)$} & {\fontsize{8}{9}\selectfont $(58.2,73.8)$} & {\fontsize{8}{9}\selectfont $(79.7,86.2)$} \\
\addlinespace[3pt]
\midrule[0.8pt]
\addlinespace[4pt]
\multicolumn{10}{@{}l}{\textbf{Independent test}} \\*
\addlinespace[2pt]
\quad Hypertension & $22.1$ & $59.0$ & $65.2$ & $26.0$ & $62.8$ & $66.4$ & $39.4$ & $71.9$ & $70.7$ \\*
 & {\fontsize{8}{9}\selectfont $(15.2,31.0)$} & {\fontsize{8}{9}\selectfont $(43.4,72.9)$} & {\fontsize{8}{9}\selectfont $(58.9,71.1)$} & {\fontsize{8}{9}\selectfont $(18.5,35.1)$} & {\fontsize{8}{9}\selectfont $(47.9,75.6)$} & {\fontsize{8}{9}\selectfont $(60.0,72.2)$} & {\fontsize{8}{9}\selectfont $(30.6,49.0)$} & {\fontsize{8}{9}\selectfont $(59.2,81.9)$} & {\fontsize{8}{9}\selectfont $(64.3,76.4)$} \\
\addlinespace[3pt]
\quad Diabetes & $10.8$ & $25.9$ & $76.3$ & $26.2$ & $45.9$ & $79.6$ & $33.8$ & $52.4$ & $81.3$ \\*
 & {\fontsize{8}{9}\selectfont $(5.3,20.6)$} & {\fontsize{8}{9}\selectfont $(13.2,44.7)$} & {\fontsize{8}{9}\selectfont $(70.6,81.2)$} & {\fontsize{8}{9}\selectfont $(17.0,38.0)$} & {\fontsize{8}{9}\selectfont $(31.0,61.6)$} & {\fontsize{8}{9}\selectfont $(74.0,84.2)$} & {\fontsize{8}{9}\selectfont $(23.5,46.0)$} & {\fontsize{8}{9}\selectfont $(37.7,66.6)$} & {\fontsize{8}{9}\selectfont $(75.8,85.8)$} \\
\addlinespace[3pt]
\quad Heart disease & $36.8$ & $50.0$ & $84.3$ & $45.6$ & $55.3$ & $86.2$ & $52.6$ & $58.8$ & $87.8$ \\*
 & {\fontsize{8}{9}\selectfont $(25.5,49.8)$} & {\fontsize{8}{9}\selectfont $(35.5,64.5)$} & {\fontsize{8}{9}\selectfont $(79.1,88.5)$} & {\fontsize{8}{9}\selectfont $(33.4,58.4)$} & {\fontsize{8}{9}\selectfont $(41.2,68.6)$} & {\fontsize{8}{9}\selectfont $(81.1,90.1)$} & {\fontsize{8}{9}\selectfont $(39.9,65.0)$} & {\fontsize{8}{9}\selectfont $(45.2,71.2)$} & {\fontsize{8}{9}\selectfont $(82.8,91.5)$} \\
\addlinespace[3pt]
\quad High cholesterol & $44.7$ & $64.2$ & $80.7$ & $34.2$ & $57.8$ & $77.9$ & $43.4$ & $63.5$ & $80.4$ \\*
 & {\fontsize{8}{9}\selectfont $(34.1,55.9)$} & {\fontsize{8}{9}\selectfont $(50.7,75.7)$} & {\fontsize{8}{9}\selectfont $(75.0,85.4)$} & {\fontsize{8}{9}\selectfont $(24.5,45.4)$} & {\fontsize{8}{9}\selectfont $(43.3,71.0)$} & {\fontsize{8}{9}\selectfont $(72.0,82.8)$} & {\fontsize{8}{9}\selectfont $(32.9,54.6)$} & {\fontsize{8}{9}\selectfont $(49.9,75.2)$} & {\fontsize{8}{9}\selectfont $(74.6,85.1)$} \\
\addlinespace[3pt]
\quad Kidney disease & $12.1$ & $14.8$ & $88.2$ & $27.3$ & $28.1$ & $90.0$ & $27.3$ & $28.1$ & $90.0$ \\*
 & {\fontsize{8}{9}\selectfont $(4.8,27.3)$} & {\fontsize{8}{9}\selectfont $(5.9,32.5)$} & {\fontsize{8}{9}\selectfont $(83.5,91.6)$} & {\fontsize{8}{9}\selectfont $(15.1,44.2)$} & {\fontsize{8}{9}\selectfont $(15.6,45.4)$} & {\fontsize{8}{9}\selectfont $(85.6,93.2)$} & {\fontsize{8}{9}\selectfont $(15.1,44.2)$} & {\fontsize{8}{9}\selectfont $(15.6,45.4)$} & {\fontsize{8}{9}\selectfont $(85.6,93.2)$} \\
\addlinespace[3pt]
\quad High BP status & --- & --- & --- & --- & --- & --- & --- & --- & --- \\
\addlinespace[3pt]
\bottomrule
\end{tabular}
\par\smallskip
\begin{minipage}{\linewidth}\fontsize{8.5}{10}\selectfont
Percentages (95\% CI). CI: confidence interval; BP: blood pressure; PPG: photoplethysmography. Sens: sensitivity; PPV: positive predictive value; NPV: negative predictive value. Demographics uses age, sex and body mass index (BMI). Achieved specificity was 90.0--90.1\% (test set) and 90.2--90.5\% (independent test). The lowest cutoff achieving at least 90\% specificity was selected and evaluated within each condition, model and evaluation population. These are descriptive operating-point analyses; the thresholds were selected and evaluated in the same population and were not independently validated. Wilson CIs treat cutoffs as fixed. Sensitivity estimates require at least five positive participants per outcome and evaluation population. Dashes indicate unavailable or suppressed estimates.
\end{minipage}
\end{table}
\endgroup

\clearpage
\begin{figure}[!htb]
\centering
\makebox[0.5\linewidth][c]{\small\textbf{Test set}}%
\makebox[0.5\linewidth][c]{\small\textbf{Independent test}}\\[2pt]
\newcommand{\highbpnotavailable}{\textcolor[RGB]{101,117,139}{\fontfamily{phv}\fontsize{6\unitlength}{7.2\unitlength}\selectfont No high-BP labels in independent test.}}
\begin{overpic}[trim={0 0 0 49.75bp},clip,width=\linewidth,height=0.88\textheight,keepaspectratio]{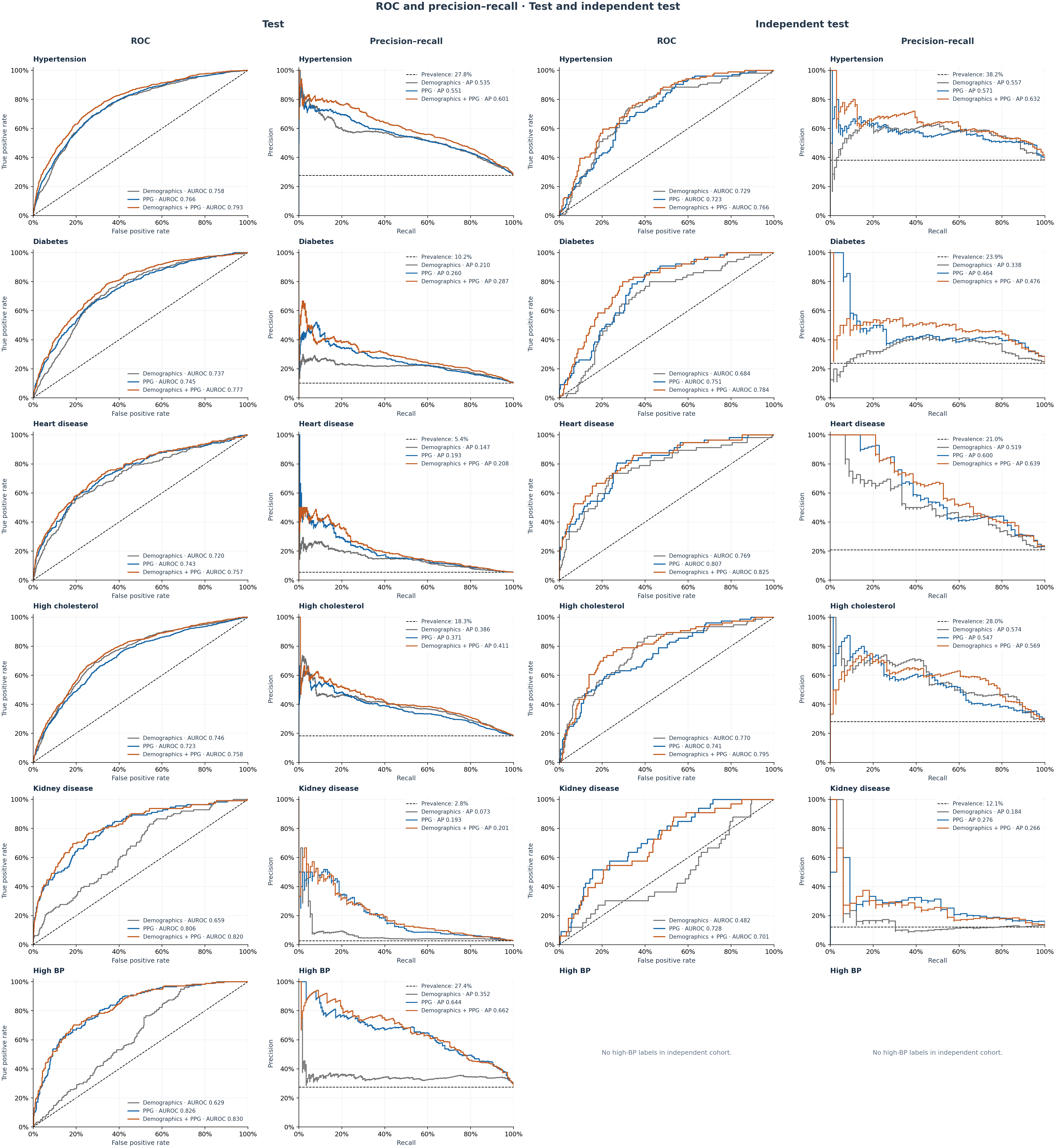}
\put(537,80){\color{white}\rule{121\unitlength}{12\unitlength}}
\put(780,80){\color{white}\rule{121\unitlength}{12\unitlength}}
\put(597.3,85.2){\makebox(0,0){\highbpnotavailable}}
\put(840.0,85.2){\makebox(0,0){\highbpnotavailable}}
\end{overpic}
\caption{ROC and precision--recall curves in the test set and independent test.
Participant-level performance for the core conditions. Dashed lines indicate chance performance: the ROC diagonal and outcome prevalence for precision--recall. High-BP labels were available only in the MSPC test subset. AP: average precision; AUROC: area under the receiver operating characteristic curve; ROC: receiver operating characteristic; BP: blood pressure; MSPC: Multisite Smartphone PPG Cohort; PPG: photoplethysmography.}
\label{fig:roc-pr-test-comparison}
\end{figure}

\clearpage
\begingroup
\begin{table}[!htb]
\caption{PPG sensitivity at cohort-specific 90\% specificity cutoffs.}\label{tab:test-threshold-datasets}
\centering
\fontsize{9}{10}\selectfont
\setlength{\tabcolsep}{2pt}
\renewcommand{\arraystretch}{1.12}
\begin{tabular}{@{}>{\raggedright\arraybackslash}m{29mm}*{5}{>{\centering\arraybackslash}m{\dimexpr(\linewidth-29mm-10\tabcolsep)/5\relax}}@{}}
\toprule
Condition & \multicolumn{5}{c}{Sensitivity (\%)} \\
\cmidrule(l){2-6}
 & \shortstack{MSPC} & \shortstack{Online\\Survey} & \shortstack{Digital\\Health App} & \shortstack{Duke\\DReAMS-2} & \shortstack{Heart Rate\\Cohort} \\
\midrule
Hypertension & $23.2$ & $32.1$ & $28.4$ & $29.9$ & $33.3$ \\*
 & {\footnotesize $(18.9,\,28.0)$} & {\footnotesize $(28.7,\,35.6)$} & {\footnotesize $(21.7,\,36.1)$} & {\footnotesize $(20.8,\,40.8)$} & {\footnotesize $(18.6,\,52.2)$} \\
\addlinespace[3pt]
Diabetes & $33.3$ & $29.4$ & $33.3$ & $25.0$ & $30.8$ \\*
 & {\footnotesize $(25.9,\,41.6)$} & {\footnotesize $(24.1,\,35.4)$} & {\footnotesize $(22.2,\,46.6)$} & {\footnotesize $(15.2,\,38.2)$} & {\footnotesize $(12.7,\,57.6)$} \\
\addlinespace[3pt]
Heart disease & $39.3$ & $35.2$ & $33.8$ & $33.3$ & $77.8$ \\*
 & {\footnotesize $(27.6,\,52.4)$} & {\footnotesize $(26.8,\,44.7)$} & {\footnotesize $(23.9,\,45.4)$} & {\footnotesize $(20.6,\,49.0)$} & {\footnotesize $(54.8,\,91.0)$} \\
\addlinespace[3pt]
High cholesterol & $26.3$ & $31.0$ & $29.9$ & $37.5$ & $42.9$ \\*
 & {\footnotesize $(20.8,\,32.7)$} & {\footnotesize $(27.2,\,35.2)$} & {\footnotesize $(20.2,\,41.7)$} & {\footnotesize $(25.2,\,51.6)$} & {\footnotesize $(26.5,\,60.9)$} \\
\addlinespace[3pt]
Kidney disease & $57.4$ & $23.9$ & $26.3$ & $44.8$ & --- \\*
 & {\footnotesize $(43.3,\,70.5)$} & {\footnotesize $(13.9,\,37.9)$} & {\footnotesize $(11.8,\,48.8)$} & {\footnotesize $(28.4,\,62.5)$} & {\footnotesize ---} \\
\addlinespace[3pt]
High BP status & $53.7$ & --- & --- & --- & --- \\*
 & {\footnotesize $(46.3,\,60.9)$} & {\footnotesize ---} & {\footnotesize ---} & {\footnotesize ---} & {\footnotesize ---} \\
\addlinespace[3pt]
\bottomrule
\end{tabular}
\par\smallskip
\begin{minipage}{\linewidth}\fontsize{8.5}{10}\selectfont
Percentages (95\% CI). CI: confidence interval; BP: blood pressure; PPG: photoplethysmography. Achieved specificity was 90.0--90.8\%. The lowest cutoff achieving at least 90\% specificity was selected and evaluated within each condition and cohort. These are descriptive operating-point analyses; the thresholds were selected and evaluated in the same population and were not independently validated. Wilson CIs treat cutoffs as fixed. MSPC: Multisite Smartphone PPG Cohort. Sensitivity estimates require at least five positive participants per outcome and evaluation population. Dashes indicate unavailable or suppressed estimates.
\end{minipage}
\end{table}
\endgroup

\clearpage
\begin{figure}[!htb]
\centering
\makebox[\linewidth][c]{\includegraphics[width=185mm,height=0.80\textheight,keepaspectratio]{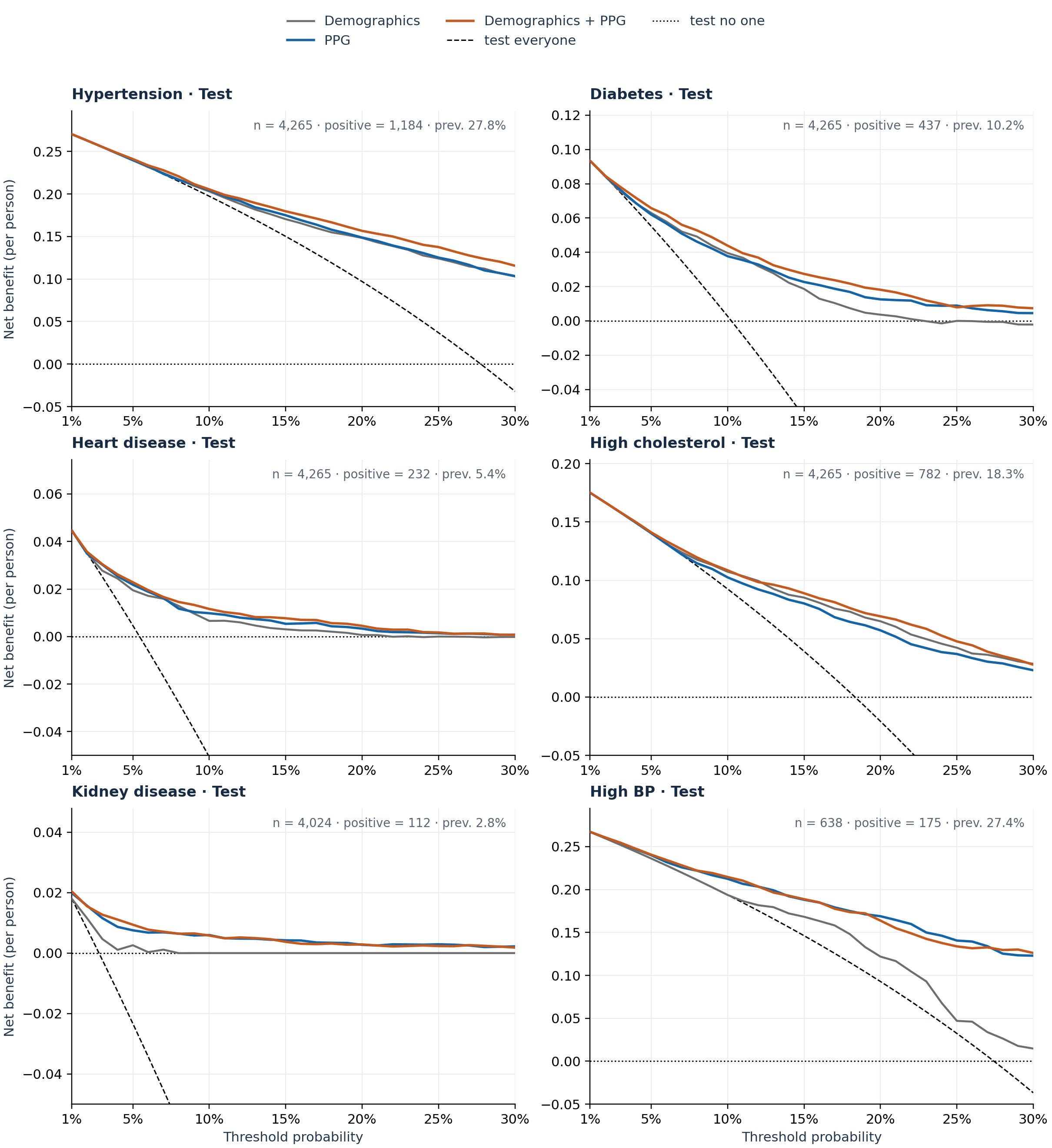}}
\caption{Decision curves for the six core conditions in the test set.
Probabilities were recalibrated using Platt scaling fitted in the validation set. Net benefit is true positives per participant minus false positives per participant weighted by $p_t/(1-p_t)$, where $p_t$ is the risk threshold for further testing. High-BP labels were available only in MSPC. prev.: prevalence. BP: blood pressure; MSPC: Multisite Smartphone PPG Cohort; PPG: photoplethysmography.}
\label{fig:decision-curves}
\end{figure}

\clearpage
\begingroup
\begin{table}[!htb]
\caption{Elevated blood pressure in participants without a self-reported hypertension diagnosis.}\label{tab:elevated-bp-no-prior-hypertension}
\centering
\fontsize{9}{10}\selectfont
\setlength{\tabcolsep}{2pt}
\renewcommand{\arraystretch}{1.12}
\begin{tabular}{@{}>{\raggedright\arraybackslash}m{24mm}*{5}{>{\centering\arraybackslash}m{\dimexpr(\linewidth-24mm-10\tabcolsep)/5\relax}}@{}}
\toprule
Model & \shortstack{AUROC\\(95\% CI)} & \shortstack{Sensitivity (\%)\\(95\% CI)} & \shortstack{PPV (\%)\\(95\% CI)} & \shortstack{NPV (\%)\\(95\% CI)} & \shortstack{Enrichment ($\times$)\\(95\% CI)} \\
\midrule
Demo & $0.728$ & $8.9$ & $28.6$ & $86.1$ & $1.97$ \\*
 & {\footnotesize $(0.662,\,0.789)$} & {\footnotesize $(3.5,\,20.7)$} & {\footnotesize $(11.7,\,54.6)$} & {\footnotesize $(81.7,\,89.6)$} & {\footnotesize $(0.49,\,3.74)$} \\
\addlinespace[3pt]
PPG & $0.829$ & $55.6$ & $46.3$ & $92.2$ & $3.19$ \\*
 & {\footnotesize $(0.757,\,0.890)$} & {\footnotesize $(41.2,\,69.1)$} & {\footnotesize $(33.7,\,59.4)$} & {\footnotesize $(88.2,\,94.9)$} & {\footnotesize $(2.45,\,4.13)$} \\
\addlinespace[3pt]
Demo + PPG & $0.839$ & $51.1$ & $45.1$ & $91.5$ & $3.11$ \\*
 & {\footnotesize $(0.768,\,0.895)$} & {\footnotesize $(37.0,\,65.0)$} & {\footnotesize $(32.3,\,58.6)$} & {\footnotesize $(87.5,\,94.3)$} & {\footnotesize $(2.35,\,4.00)$} \\
\addlinespace[3pt]
\bottomrule
\end{tabular}
\par\smallskip
\begin{minipage}{\linewidth}\fontsize{8.5}{10}\selectfont
Among 310 eligible MSPC test participants, 45 (14.5\%) had elevated BP: mean reference systolic BP $\geq140$\,mmHg or diastolic BP $\geq90$\,mmHg across eligible visit measurements. Model-specific thresholds targeting 90\% specificity were selected in the validation set and applied unchanged to this subgroup (achieved specificity: Demo, 96.2\%; PPG, 89.1\%; Demo + PPG, 89.4\%). Enrichment is PPV divided by prevalence. AUROC: area under the receiver operating characteristic curve; CI: confidence interval; BMI: body mass index; BP: blood pressure; MSPC: Multisite Smartphone PPG Cohort; PPG: photoplethysmography. Demo uses age, sex and BMI. PPV: positive predictive value; NPV: negative predictive value. Estimates have 95\% CIs (Wilson for sensitivity, PPV and NPV; bootstrap for AUROC and enrichment). Paired sensitivity differences versus Demo, in percentage points, were PPG: +46.7 (95\% CI, 32.5, 61.7); Demo + PPG: +42.2 (95\% CI, 27.9, 57.4). Difference CIs used 2,000 paired, nonparametric bootstrap resamples of all 310 participants (2.5th and 97.5th percentiles), with validation-selected cutoffs fixed.
\end{minipage}
\end{table}
\endgroup

\clearpage
\clearpage
\begingroup
\begin{table}[!htb]
\caption{PPG discrimination by subgroup and core condition in the test set.}\label{tab:subgroups-test}
\centering
\makebox[\linewidth][c]{%
\begin{minipage}{185mm}
\footnotesize
\setlength{\tabcolsep}{2pt}
\renewcommand{\arraystretch}{1.12}
\begin{tabular*}{\linewidth}{@{\extracolsep{\fill}}l r c c *{6}{c}@{}}
\toprule
Subgroup & $n$ & Mean AUROC (95\% CI) & $\Delta$ vs ref (95\% CI) & HTN & Diabetes & Heart dis. & High chol. & Kidney & High BP \\
\midrule
\textbf{Overall}\textsuperscript{\scriptsize a} & 4,265 & $0.768\,(0.754,0.781)$ & --- & $0.766$ & $0.745$ & $0.743$ & $0.723$ & $0.806$ & $0.826$ \\
\addlinespace[2pt]
\multicolumn{10}{@{}l}{\textbf{Age (years)}\textsuperscript{\scriptsize b}} \\*
\quad $[18,35)$ (ref) & 1,713 & $0.598\,(0.540,0.650)$ & ref & $0.646$ & $0.629$ & $0.491$ & $0.529$ & $0.696$\textsuperscript{\fontsize{8}{8}\selectfont\textdagger} & --- \\
\quad $[35,50)$ & 1,351 & $0.655\,(0.627,0.683)$ & $+0.057\,(-0.003,0.121)$ & $0.669$ & $0.651$ & $0.647$ & $0.586$ & $0.721$ & $0.840$ \\
\quad $[50,65)$ & 804 & $0.643\,(0.613,0.672)$ & $+0.045\,(-0.014,0.113)$ & $0.603$ & $0.632$ & $0.642$ & $0.570$ & $0.770$ & $0.787$ \\
\quad $[65,\infty)$ & 397 & $0.635\,(0.597,0.672)$ & $+0.037\,(-0.024,0.103)$ & $0.645$ & $0.620$ & $0.693$ & $0.572$ & $0.644$ & $0.824$ \\
\addlinespace[2pt]
\multicolumn{10}{@{}l}{\textbf{BMI (kg/m\textsuperscript{\scriptsize 2})}\textsuperscript{\scriptsize a}} \\*
\quad $[0,25)$ (ref) & 1,558 & $0.769\,(0.738,0.799)$ & ref & $0.751$ & $0.699$ & $0.740$ & $0.750$ & $0.822$ & $0.853$ \\
\quad $[25,30)$ & 1,174 & $0.776\,(0.750,0.800)$ & $+0.007\,(-0.033,0.045)$ & $0.766$ & $0.783$ & $0.748$ & $0.714$ & $0.814$ & $0.835$ \\
\quad $[30,\infty)$ & 1,533 & $0.743\,(0.722,0.761)$ & $-0.026\,(-0.063,0.011)$ & $0.759$ & $0.714$ & $0.725$ & $0.679$ & $0.779$ & $0.803$ \\
\addlinespace[2pt]
\multicolumn{10}{@{}l}{\textbf{Sex}\textsuperscript{\scriptsize a}} \\*
\quad Female (ref) & 2,645 & $0.763\,(0.747,0.781)$ & ref & $0.769$ & $0.744$ & $0.716$ & $0.720$ & $0.798$ & $0.833$ \\
\quad Male & 1,620 & $0.779\,(0.754,0.800)$ & $+0.016\,(-0.014,0.044)$ & $0.759$ & $0.747$ & $0.783$ & $0.728$ & $0.829$ & $0.829$ \\
\addlinespace[2pt]
\multicolumn{10}{@{}l}{\textbf{Race/ethnicity}\textsuperscript{\scriptsize a}} \\*
\quad White (ref) & 2,489 & $0.744\,(0.726,0.764)$ & ref & $0.740$ & $0.705$ & $0.712$ & $0.722$ & $0.749$ & $0.839$ \\
\quad Black & 972 & $0.789\,(0.756,0.820)$ & $+0.045\,(0.005,0.079)$ & $0.785$ & $0.770$ & $0.827$ & $0.750$ & $0.826$\textsuperscript{\fontsize{8}{8}\selectfont\textdagger} & $0.779$ \\
\quad Hispanic & 625 & $0.812\,(0.781,0.839)$ & $+0.067\,(0.030,0.100)$ & $0.804$ & $0.827$ & $0.802$ & $0.675$ & $0.896$ & $0.864$ \\
\quad Asian & 268 & $0.829\,(0.774,0.875)$ & $+0.085\,(0.025,0.133)$ & $0.864$ & $0.784$ & $0.812$\textsuperscript{\fontsize{8}{8}\selectfont\textdagger} & $0.795$ & $0.779$\textsuperscript{\fontsize{8}{8}\selectfont\textdagger} & $0.941$\textsuperscript{\fontsize{8}{8}\selectfont\textdagger} \\
\quad Other & 278 & $0.749\,(0.691,0.799)$ & $+0.004\,(-0.056,0.058)$ & $0.747$ & $0.777$ & $0.633$\textsuperscript{\fontsize{8}{8}\selectfont\textdagger} & $0.757$ & $0.771$\textsuperscript{\fontsize{8}{8}\selectfont\textdagger} & $0.806$ \\
\addlinespace[2pt]
\multicolumn{10}{@{}l}{\textbf{Skin tone}\textsuperscript{\scriptsize a}} \\*
\quad 1--2 (ref) & 216 & $0.776\,(0.726,0.819)$ & ref & $0.791$ & $0.738$ & $0.803$\textsuperscript{\fontsize{8}{8}\selectfont\textdagger} & $0.714$ & $0.758$\textsuperscript{\fontsize{8}{8}\selectfont\textdagger} & $0.850$ \\
\quad 3--4 & 166 & $0.762\,(0.719,0.808)$ & $-0.013\,(-0.076,0.052)$ & $0.739$ & $0.788$ & $0.706$\textsuperscript{\fontsize{8}{8}\selectfont\textdagger} & $0.756$ & $0.772$\textsuperscript{\fontsize{8}{8}\selectfont\textdagger} & $0.813$ \\
\quad 5--6 & 260 & $0.764\,(0.723,0.802)$ & $-0.012\,(-0.067,0.047)$ & $0.710$ & $0.719$ & $0.785$ & $0.684$ & $0.876$ & $0.809$ \\
\bottomrule
\end{tabular*}
\par\medskip
\footnotesize
\textsuperscript{\scriptsize a}Mean of HTN, Diabetes, Heart dis., High chol., Kidney, High BP. \textsuperscript{\scriptsize b}Mean of HTN, Diabetes, Heart dis., High chol., Kidney.
\par\smallskip
Means are unweighted across the indicated condition sets, fixed within each subgroup axis. AUROC: area under the receiver operating characteristic curve; CI: confidence interval; BMI: body mass index; PPG: photoplethysmography. $\Delta$ is the subgroup minus its reference (ref); 95\% CIs use 2,000 stratified participant bootstrap resamples. Comparisons are descriptive. AUROC requires at least five positives; \textdagger: 5--19 positives. Means require at least four shared eligible conditions. Dashes indicate unavailable or ineligible estimates. Age and BMI subgroups were assigned using each participant's mean demographic values across selected 10-second windows. Age and BMI intervals include the lower but exclude the upper bound. HTN: hypertension; Heart dis.: heart disease; High chol.: high cholesterol; Kidney: kidney disease. BP: blood pressure. Black: Black or African American; Hispanic: Hispanic or Latino; Asian: South and East Asian.
\end{minipage}}
\end{table}
\endgroup
\clearpage
\clearpage
\begingroup
\begin{table}[!htb]
\caption{PPG discrimination by subgroup and core condition in the independent test.}\label{tab:subgroups-independent}
\centering
\makebox[\linewidth][c]{%
\begin{minipage}{185mm}
\footnotesize
\setlength{\tabcolsep}{2pt}
\renewcommand{\arraystretch}{1.12}
\begin{tabular*}{\linewidth}{@{\extracolsep{\fill}}l r c c *{5}{c}@{}}
\toprule
Subgroup & $n$ & Mean AUROC (95\% CI) & $\Delta$ vs ref (95\% CI) & HTN & Diabetes & Heart dis. & High chol. & Kidney \\
\midrule
\textbf{Overall}\textsuperscript{\scriptsize a} & 272 & $0.750\,(0.711,0.788)$ & --- & $0.723$ & $0.751$ & $0.807$ & $0.741$ & $0.728$ \\
\addlinespace[2pt]
\multicolumn{9}{@{}l}{\textbf{Age (years)}\textsuperscript{\scriptsize a}} \\*
\quad $[18,35)$ (ref) & 80 & $0.760\,(0.659,0.851)$ & ref & $0.722$\textsuperscript{\fontsize{8}{8}\selectfont\textdagger} & $0.790$\textsuperscript{\fontsize{8}{8}\selectfont\textdagger} & $0.795$\textsuperscript{\fontsize{8}{8}\selectfont\textdagger} & $0.693$\textsuperscript{\fontsize{8}{8}\selectfont\textdagger} & $0.800$\textsuperscript{\fontsize{8}{8}\selectfont\textdagger} \\
\quad $[35,50)$ & 74 & $0.758\,(0.649,0.842)$ & $-0.002\,(-0.143,0.126)$ & $0.648$ & $0.792$\textsuperscript{\fontsize{8}{8}\selectfont\textdagger} & $0.810$\textsuperscript{\fontsize{8}{8}\selectfont\textdagger} & $0.746$\textsuperscript{\fontsize{8}{8}\selectfont\textdagger} & $0.795$\textsuperscript{\fontsize{8}{8}\selectfont\textdagger} \\
\quad $[50,65)$ & 79 & $0.631\,(0.545,0.713)$ & $-0.129\,(-0.264,0.004)$ & $0.589$ & $0.694$ & $0.624$ & $0.552$ & $0.695$\textsuperscript{\fontsize{8}{8}\selectfont\textdagger} \\
\quad $[65,\infty)$ & 39 & $0.548\,(0.429,0.659)$ & $-0.212\,(-0.360,-0.063)$ & $0.421$ & $0.519$\textsuperscript{\fontsize{8}{8}\selectfont\textdagger} & $0.775$ & $0.515$ & $0.509$\textsuperscript{\fontsize{8}{8}\selectfont\textdagger} \\
\addlinespace[2pt]
\multicolumn{9}{@{}l}{\textbf{BMI (kg/m\textsuperscript{\scriptsize 2})}\textsuperscript{\scriptsize a}} \\*
\quad $[0,25)$ (ref) & 92 & $0.810\,(0.743,0.867)$ & ref & $0.801$ & $0.798$\textsuperscript{\fontsize{8}{8}\selectfont\textdagger} & $0.865$\textsuperscript{\fontsize{8}{8}\selectfont\textdagger} & $0.880$\textsuperscript{\fontsize{8}{8}\selectfont\textdagger} & $0.707$\textsuperscript{\fontsize{8}{8}\selectfont\textdagger} \\
\quad $[25,30)$ & 80 & $0.756\,(0.678,0.832)$ & $-0.054\,(-0.150,0.043)$ & $0.705$ & $0.772$\textsuperscript{\fontsize{8}{8}\selectfont\textdagger} & $0.851$\textsuperscript{\fontsize{8}{8}\selectfont\textdagger} & $0.719$ & $0.732$\textsuperscript{\fontsize{8}{8}\selectfont\textdagger} \\
\quad $[30,\infty)$ & 100 & $0.696\,(0.624,0.761)$ & $-0.114\,(-0.210,-0.020)$ & $0.660$ & $0.715$ & $0.718$ & $0.645$ & $0.744$\textsuperscript{\fontsize{8}{8}\selectfont\textdagger} \\
\addlinespace[2pt]
\multicolumn{9}{@{}l}{\textbf{Sex}\textsuperscript{\scriptsize a}} \\*
\quad Female (ref) & 138 & $0.761\,(0.706,0.812)$ & ref & $0.763$ & $0.718$ & $0.819$ & $0.799$ & $0.705$ \\
\quad Male & 134 & $0.745\,(0.684,0.799)$ & $-0.016\,(-0.096,0.063)$ & $0.684$ & $0.788$ & $0.791$ & $0.679$ & $0.780$\textsuperscript{\fontsize{8}{8}\selectfont\textdagger} \\
\addlinespace[2pt]
\multicolumn{9}{@{}l}{\textbf{Race/ethnicity}\textsuperscript{\scriptsize b}} \\*
\quad White (ref) & 126 & $0.759\,(0.688,0.824)$ & ref & $0.728$ & $0.747$ & $0.824$ & $0.726$ & $0.621$\textsuperscript{\fontsize{8}{8}\selectfont\textdagger} \\
\quad Black & 100 & $0.727\,(0.646,0.804)$ & $-0.032\,(-0.130,0.072)$ & $0.696$ & $0.753$ & $0.707$ & $0.779$ & $0.793$\textsuperscript{\fontsize{8}{8}\selectfont\textdagger} \\
\quad Hispanic & 18 & $0.826\,(0.632,0.945)$ & $+0.067\,(-0.147,0.209)$ & $0.800$\textsuperscript{\fontsize{8}{8}\selectfont\textdagger} & --- & $0.892$\textsuperscript{\fontsize{8}{8}\selectfont\textdagger} & $0.785$\textsuperscript{\fontsize{8}{8}\selectfont\textdagger} & --- \\
\quad Asian & 24 & --- & --- & $0.713$\textsuperscript{\fontsize{8}{8}\selectfont\textdagger} & --- & --- & $0.756$\textsuperscript{\fontsize{8}{8}\selectfont\textdagger} & --- \\
\addlinespace[2pt]
\multicolumn{9}{@{}l}{\textbf{Skin tone}\textsuperscript{\scriptsize a}} \\*
\quad 1--2 (ref) & 130 & $0.726\,(0.667,0.785)$ & ref & $0.758$ & $0.731$ & $0.808$ & $0.712$ & $0.620$\textsuperscript{\fontsize{8}{8}\selectfont\textdagger} \\
\quad 3--4 & 57 & $0.783\,(0.683,0.865)$ & $+0.058\,(-0.062,0.152)$ & $0.709$\textsuperscript{\fontsize{8}{8}\selectfont\textdagger} & $0.748$\textsuperscript{\fontsize{8}{8}\selectfont\textdagger} & $0.954$\textsuperscript{\fontsize{8}{8}\selectfont\textdagger} & $0.757$\textsuperscript{\fontsize{8}{8}\selectfont\textdagger} & $0.750$\textsuperscript{\fontsize{8}{8}\selectfont\textdagger} \\
\quad 5--6 & 79 & $0.758\,(0.675,0.830)$ & $+0.032\,(-0.068,0.129)$ & $0.687$ & $0.806$ & $0.677$\textsuperscript{\fontsize{8}{8}\selectfont\textdagger} & $0.781$\textsuperscript{\fontsize{8}{8}\selectfont\textdagger} & $0.838$\textsuperscript{\fontsize{8}{8}\selectfont\textdagger} \\
\bottomrule
\end{tabular*}
\par\medskip
\footnotesize
\textsuperscript{\scriptsize a}Mean of HTN, Diabetes, Heart dis., High chol., Kidney. \textsuperscript{\scriptsize b}Mean of HTN, Heart dis., High chol.
\par\smallskip
Means are unweighted across the indicated condition sets, fixed within each subgroup axis. AUROC: area under the receiver operating characteristic curve; CI: confidence interval; BMI: body mass index; PPG: photoplethysmography. $\Delta$ is the subgroup minus its reference (ref); 95\% CIs use 2,000 stratified participant bootstrap resamples. Comparisons are descriptive. AUROC requires at least five positives; \textdagger: 5--19 positives. Means require at least three shared eligible conditions. Dashes indicate unavailable or ineligible estimates. The Other race/ethnicity row ($n=15$ in main Table~3) is omitted because every available core condition had fewer than five positive participants. No condition-specific AUROC or subgroup mean was reportable. Age and BMI intervals include the lower but exclude the upper bound. HTN: hypertension; Heart dis.: heart disease; High chol.: high cholesterol; Kidney: kidney disease. Black: Black or African American; Hispanic: Hispanic or Latino; Asian: South and East Asian.
\end{minipage}}
\end{table}
\endgroup
\clearpage

\clearpage
\begin{table}[!htb]
\caption{Participant characteristics by smartphone platform.}\label{tab:platform-characteristics}
\centering\fontsize{9}{11}\selectfont
\setlength{\tabcolsep}{2pt}
\renewcommand{\arraystretch}{1.0}
\begin{tabular*}{\linewidth}{@{\extracolsep{\fill}}>{\raggedright\arraybackslash}p{42mm}*{4}{>{\centering\arraybackslash}p{\dimexpr(\linewidth-42mm-8\tabcolsep)/4\relax}}@{}}
\toprule
\textbf{Characteristic} & \multicolumn{2}{c}{\shortstack{\textbf{Online Survey +}\\\textbf{Digital Health App}}} & \multicolumn{2}{c}{\textbf{Duke DReAMS-2}\textsuperscript{a}} \\
\cmidrule(lr){2-3}\cmidrule(l){4-5}
 & \shortstack{\textbf{iOS}\\$N=2{,}552$} & \shortstack{\textbf{Android}\\$N=1{,}073$} & \shortstack{\textbf{iOS}\\$N=84$} & \shortstack{\textbf{Android}\\$N=69$} \\
\midrule
\textbf{Age, years}, $n$ & 2,552 & 1,073 & 84 & 69 \\
\raisebox{4pt}{\quad Median [IQR]} & \shortstack{33.0\\{[24.0--44.0]}} & \shortstack{42.0\\{[35.0--50.0]}} & \shortstack{43.5\\{[30.0--54.0]}} & \shortstack{51.0\\{[39.0--61.0]}} \\
\addlinespace[2pt]
\textbf{BMI, kg/m$^2$}, $n$ & 2,552 & 1,073 & 84 & 69 \\
\raisebox{4pt}{\quad Median [IQR]} & \shortstack{27.0\\{[23.0--32.6]}} & \shortstack{27.9\\{[23.6--32.8]}} & \shortstack{26.9\\{[22.7--32.2]}} & \shortstack{31.9\\{[26.4--41.5]}} \\
\addlinespace[2pt]
\textbf{Sex}, $n$ & 2,552 & 1,073 & 84 & 69 \\
\quad Female & 1,659 (65.0\%) & 631 (58.8\%) & 57 (67.9\%) & 45 (65.2\%) \\
\quad Male & 893 (35.0\%) & 442 (41.2\%) & 27 (32.1\%) & 24 (34.8\%) \\
\addlinespace[2pt]
\multicolumn{5}{@{}l}{\textbf{Core conditions, positive (\%)}} \\
\quad \raisebox{4pt}{Hypertension} & \shortstack{20.1\%\\{\fontsize{8}{9}\selectfont 512/2,552}} & \shortstack{32.2\%\\{\fontsize{8}{9}\selectfont 345/1,073}} & \shortstack{36.9\%\\{\fontsize{8}{9}\selectfont 31/84}} & \shortstack{66.7\%\\{\fontsize{8}{9}\selectfont 46/69}} \\
\addlinespace[2pt]
\quad \raisebox{4pt}{Diabetes} & \shortstack{7.3\%\\{\fontsize{8}{9}\selectfont 187/2,552}} & \shortstack{10.8\%\\{\fontsize{8}{9}\selectfont 116/1,073}} & \shortstack{23.8\%\\{\fontsize{8}{9}\selectfont 20/84}} & \shortstack{46.4\%\\{\fontsize{8}{9}\selectfont 32/69}} \\
\addlinespace[2pt]
\quad \raisebox{4pt}{Heart disease} & \shortstack{4.7\%\\{\fontsize{8}{9}\selectfont 119/2,552}} & \shortstack{5.4\%\\{\fontsize{8}{9}\selectfont 58/1,073}} & \shortstack{16.7\%\\{\fontsize{8}{9}\selectfont 14/84}} & \shortstack{36.2\%\\{\fontsize{8}{9}\selectfont 25/69}} \\
\addlinespace[2pt]
\quad \raisebox{4pt}{High cholesterol} & \shortstack{14.0\%\\{\fontsize{8}{9}\selectfont 357/2,552}} & \shortstack{20.2\%\\{\fontsize{8}{9}\selectfont 217/1,073}} & \shortstack{22.6\%\\{\fontsize{8}{9}\selectfont 19/84}} & \shortstack{42.0\%\\{\fontsize{8}{9}\selectfont 29/69}} \\
\addlinespace[2pt]
\quad \raisebox{4pt}{Kidney disease} & \shortstack{1.6\%\\{\fontsize{8}{9}\selectfont 41/2,552}} & \shortstack{2.2\%\\{\fontsize{8}{9}\selectfont 24/1,073}} & \shortstack{16.7\%\\{\fontsize{8}{9}\selectfont 14/84}} & \shortstack{21.7\%\\{\fontsize{8}{9}\selectfont 15/69}} \\
\addlinespace[2pt]
\bottomrule
\end{tabular*}
\par\smallskip
\begin{minipage}{\linewidth}\fontsize{8}{9.5}\selectfont
The test comparison combines the Online Survey and Digital Health App cohorts. MSPC was excluded because it enrolled iOS users only, precluding a within-cohort iOS--Android comparison. BMI: body mass index; IQR: interquartile range; MSPC: Multisite Smartphone PPG Cohort; PPG: photoplethysmography; QC: quality control. Age and BMI are median [IQR]. Percentages use available-data denominators; condition counts are positive/known using evaluated labels. Participants who used both platforms contribute to both columns.
\par\smallskip\noindent\textsuperscript{a}\,For the independent test, only Duke DReAMS-2 is shown because the Heart Rate Cohort acquisition protocol included recordings on both platforms for every participant. The separate matched Heart Rate Cohort analysis required at least one QC-passing measurement on each platform, available outcome labels and the independent-test demographic criteria (main Table~\ref*{main-tab:platform-performance-main} and Supplementary Table~S20).
\end{minipage}
\end{table}

\clearpage
\clearpage
\begin{table}[!htb]
\centering
\footnotesize
\setlength{\tabcolsep}{1pt}
\renewcommand{\arraystretch}{1.12}
\makebox[\linewidth][c]{\begin{minipage}{187mm}
\caption{PPG discrimination by smartphone platform in the Online Survey and Digital Health App test cohorts.}
\label{tab:platform-discrimination}
\begin{tabular*}{\linewidth}{@{\extracolsep{\fill}}lrrcccccc@{}}
\toprule
Condition & \multicolumn{2}{c}{Prevalence, \%} & \multicolumn{3}{c}{Pooled AUROC (95\% CI)} & \multicolumn{3}{c}{Overlap-weighted AUROC (95\% CI)} \\
\cmidrule(lr){2-3}\cmidrule(lr){4-6}\cmidrule(lr){7-9}
 & iOS & Android & iOS & Android & $\Delta$ & iOS & Android & $\Delta$ \\
 & & & {\fontsize{8}{9}\selectfont ($n=2{,}552$)} & {\fontsize{8}{9}\selectfont ($n=1{,}073$)} & & {\fontsize{8}{9}\selectfont ($n=2{,}552$)} & {\fontsize{8}{9}\selectfont ($n=1{,}073$)} & \\
\midrule
Hypertension & 20.1 & 32.2 & $0.740$ & $0.672$ & $-0.068$ & $0.696$ & $0.687$ & $-0.009$ \\
 &  &  & {\fontsize{8}{9}\selectfont $(0.713,\,0.765)$} & {\fontsize{8}{9}\selectfont $(0.637,\,0.702)$} & {\fontsize{8}{9}\selectfont $(-0.112,\,-0.026)$} & {\fontsize{8}{9}\selectfont $(0.672,\,0.723)$} & {\fontsize{8}{9}\selectfont $(0.656,\,0.721)$} & {\fontsize{8}{9}\selectfont $(-0.044,\,0.029)$} \\
\addlinespace[3pt]
Diabetes & 7.3 & 10.8 & $0.734$ & $0.647$ & $-0.086$ & $0.704$ & $0.658$ & $-0.046$ \\
 &  &  & {\fontsize{8}{9}\selectfont $(0.700,\,0.770)$} & {\fontsize{8}{9}\selectfont $(0.595,\,0.701)$} & {\fontsize{8}{9}\selectfont $(-0.154,\,-0.019)$} & {\fontsize{8}{9}\selectfont $(0.660,\,0.746)$} & {\fontsize{8}{9}\selectfont $(0.603,\,0.711)$} & {\fontsize{8}{9}\selectfont $(-0.114,\,0.018)$} \\
\addlinespace[3pt]
Heart disease & 4.7 & 5.4 & $0.719$ & $0.733$ & $+0.014$ & $0.695$ & $0.748$ & $+0.053$ \\
 &  &  & {\fontsize{8}{9}\selectfont $(0.661,\,0.768)$} & {\fontsize{8}{9}\selectfont $(0.672,\,0.792)$} & {\fontsize{8}{9}\selectfont $(-0.064,\,0.098)$} & {\fontsize{8}{9}\selectfont $(0.637,\,0.747)$} & {\fontsize{8}{9}\selectfont $(0.688,\,0.803)$} & {\fontsize{8}{9}\selectfont $(-0.016,\,0.122)$} \\
\addlinespace[3pt]
High cholesterol & 14.0 & 20.2 & $0.690$ & $0.690$ & $+0.000$ & $0.679$ & $0.710$ & $+0.030$ \\
 &  &  & {\fontsize{8}{9}\selectfont $(0.659,\,0.722)$} & {\fontsize{8}{9}\selectfont $(0.654,\,0.724)$} & {\fontsize{8}{9}\selectfont $(-0.047,\,0.045)$} & {\fontsize{8}{9}\selectfont $(0.649,\,0.708)$} & {\fontsize{8}{9}\selectfont $(0.674,\,0.744)$} & {\fontsize{8}{9}\selectfont $(-0.007,\,0.067)$} \\
\addlinespace[3pt]
Kidney disease & 1.6 & 2.2 & $0.744$ & $0.746$ & $+0.002$ & $0.706$ & $0.783$ & $+0.077$ \\
 &  &  & {\fontsize{8}{9}\selectfont $(0.661,\,0.817)$} & {\fontsize{8}{9}\selectfont $(0.686,\,0.798)$} & {\fontsize{8}{9}\selectfont $(-0.085,\,0.109)$} & {\fontsize{8}{9}\selectfont $(0.581,\,0.811)$} & {\fontsize{8}{9}\selectfont $(0.725,\,0.825)$} & {\fontsize{8}{9}\selectfont $(-0.037,\,0.217)$} \\
\addlinespace[3pt]
\addlinespace[2pt]
\midrule
\addlinespace[2pt]
Mean (5 conditions) & --- & --- & $0.725$ & $0.698$ & $-0.028$ & $0.696$ & $0.717$ & $+0.021$ \\
 &  &  & {\fontsize{8}{9}\selectfont $(0.700,\,0.749)$} & {\fontsize{8}{9}\selectfont $(0.671,\,0.724)$} & {\fontsize{8}{9}\selectfont $(-0.062,\,0.009)$} & {\fontsize{8}{9}\selectfont $(0.663,\,0.725)$} & {\fontsize{8}{9}\selectfont $(0.692,\,0.740)$} & {\fontsize{8}{9}\selectfont $(-0.015,\,0.057)$} \\
\addlinespace[3pt]
\bottomrule
\end{tabular*}
\par\smallskip
\begin{minipage}{\linewidth}
\fontsize{8.5}{10}\selectfont\raggedright
AUROC: area under the receiver operating characteristic curve; CI: confidence interval; BMI: body mass index; OS: operating system; PPG: photoplethysmography. The iOS and Android groups contained 2,552 and 1,073 participants, respectively, including two participants represented in both groups (3,623 unique participants). Each participant contributed one mean prediction per platform used. Complete-case requirements excluded no participants for the five conditions, so unweighted and overlap-weighted counts are identical. $n$ denotes contributors per platform, not the effective sample size. Unknown-OS recordings were excluded; participants who used both platforms were retained. Bootstrap resampling kept each participant's platform observations together. Prevalence uses available labels. $\Delta=\mathrm{Android}-\mathrm{iOS}$. Mean is the unweighted average across the five conditions; comparisons are descriptive. Pooled AUROCs combine participants without within-cohort weighting. Overlap weights are $1-e$ for iOS and $e$ for Android, where $e$ is iOS propensity from condition-specific logistic models fitted separately in positive and negative participants. Covariates are age, sex, BMI, the other four conditions and cohort; models use age, sex and cohort only when either platform has fewer than 30 participants in a stratum.
\end{minipage}
\end{minipage}}
\end{table}
\clearpage

\clearpage
\begingroup
\begin{table}[!htb]
\centering
\caption{Within-participant comparison of PPG discrimination between smartphone platforms in the Heart Rate Cohort.}
\label{tab:platform-matched}
\fontsize{9}{11}\selectfont
\setlength{\tabcolsep}{3pt}\renewcommand{\arraystretch}{1.12}
\begin{tabular*}{\linewidth}{@{\extracolsep{\fill}}lrrccc@{}}
\toprule
Condition & $n$ & \shortstack{Prevalence,\\\%} & \shortstack{iOS AUROC\\(95\% CI)} & \shortstack{Android AUROC\\(95\% CI)} & \shortstack{$\Delta$ Android $-$ iOS\\(95\% CI)} \\
\midrule
Hypertension & 106 & 21.7 & $0.767$ & $0.722$ & $-0.045$ \\*
 &  &  & {\fontsize{8}{9}\selectfont $(0.665,\,0.864)$} & {\fontsize{8}{9}\selectfont $(0.617,\,0.826)$} & {\fontsize{8}{9}\selectfont $(-0.120,\,0.018)$} \\
\addlinespace[3pt]
Diabetes & 106 & 9.4 & $0.754$ & $0.774$ & $+0.021$ \\*
 &  &  & {\fontsize{8}{9}\selectfont $(0.606,\,0.878)$} & {\fontsize{8}{9}\selectfont $(0.643,\,0.893)$} & {\fontsize{8}{9}\selectfont $(-0.112,\,0.174)$} \\
\addlinespace[3pt]
Heart disease & 106 & 13.2 & $0.881$ & $0.812$ & $-0.069$ \\*
 &  &  & {\fontsize{8}{9}\selectfont $(0.753,\,0.991)$} & {\fontsize{8}{9}\selectfont $(0.654,\,0.945)$} & {\fontsize{8}{9}\selectfont $(-0.118,\,-0.026)$} \\
\addlinespace[3pt]
High cholesterol & 105 & 22.9 & $0.709$ & $0.714$ & $+0.005$ \\*
 &  &  & {\fontsize{8}{9}\selectfont $(0.574,\,0.824)$} & {\fontsize{8}{9}\selectfont $(0.575,\,0.834)$} & {\fontsize{8}{9}\selectfont $(-0.065,\,0.076)$} \\
\addlinespace[3pt]
Kidney disease & 106 & 0.9 & --- & --- & --- \\
\addlinespace[3pt]
\midrule
Mean (4 conditions) & 105--106 & --- & $0.778$ & $0.755$ & $-0.022$ \\*
 &  &  & {\fontsize{8}{9}\selectfont $(0.711,\,0.837)$} & {\fontsize{8}{9}\selectfont $(0.689,\,0.821)$} & {\fontsize{8}{9}\selectfont $(-0.075,\,0.032)$} \\
\bottomrule
\end{tabular*}
\par\smallskip
\begin{minipage}{\linewidth}\fontsize{8.5}{10}\selectfont\raggedright
The same participants were compared on iOS and Android. AUROC: area under the receiver operating characteristic curve; CI: confidence interval; PPG: photoplethysmography; QC: quality control. Eligibility required at least one QC-passing measurement on each platform, an available outcome label and the independent-test demographic criteria. $n$ and prevalence are shared by both platforms and vary with outcome availability. For each participant, equal numbers of measurements were sampled without replacement from the two platforms, using the smaller available count. Predictions were averaged within platform and participant, and AUROCs were averaged over 200 repetitions. $\Delta=\mathrm{Android}-\mathrm{iOS}$; 95\% CIs use 2,000 paired participant bootstrap resamples. Mean is the unweighted average across hypertension, diabetes, heart disease and high cholesterol. Kidney disease had one positive participant and was excluded from the mean; its AUROC estimates are dashed because fewer than five participants were positive. Comparisons are descriptive.
\end{minipage}
\end{table}
\endgroup

\clearpage
\begingroup
\begin{table}[!htb]
\centering
\makebox[\linewidth][c]{\begin{minipage}{193mm}
\caption{PPG discrimination by number of measurements.}\label{tab:measurement-count-performance}
\fontsize{8.5}{10}\selectfont
\setlength{\tabcolsep}{2.25pt}
\renewcommand{\arraystretch}{1.12}
\begin{tabular}{@{}l*{8}{c}@{}}
\toprule
 & & & All measurements & \multicolumn{5}{c}{$\Delta$ AUROC vs all measurements (95\% CI)} \\
\cmidrule(lr){5-9}
Cohort & $n$ & \begin{tabular}[b]{@{}c@{}}Min.\\measurements\end{tabular} & AUROC (95\% CI) & $k = 1$ & $k = 2$ & $k = 3$ & $k = 5$ & $k = 10$ \\
\midrule
\multicolumn{9}{@{}l}{\textbf{MSPC + Digital Health App}} \\
\addlinespace[2pt]
\quad MSPC & 517 & 10 & $\phantom{-}0.768$ & $-0.034$ & $-0.017$ & $-0.011$ & $-0.006$ & $-0.002$ \\*
 &  &  & {\fontsize{8}{9}\selectfont $(0.740,0.794)$} & {\fontsize{8}{9}\selectfont $(-0.051,-0.017)$} & {\fontsize{8}{9}\selectfont $(-0.031,-0.006)$} & {\fontsize{8}{9}\selectfont $(-0.022,-0.002)$} & {\fontsize{8}{9}\selectfont $(-0.013,0.002)$} & {\fontsize{8}{9}\selectfont $(-0.006,0.003)$} \\
\addlinespace[3pt]
\quad Digital Health App & 419 & 10 & $\phantom{-}0.722$ & $-0.037$ & $-0.021$ & $-0.014$ & $-0.009$ & $-0.004$ \\*
 &  &  & {\fontsize{8}{9}\selectfont $(0.680,0.764)$} & {\fontsize{8}{9}\selectfont $(-0.067,-0.010)$} & {\fontsize{8}{9}\selectfont $(-0.045,\phantom{-}0.003)$} & {\fontsize{8}{9}\selectfont $(-0.035,\phantom{-}0.005)$} & {\fontsize{8}{9}\selectfont $(-0.024,0.007)$} & {\fontsize{8}{9}\selectfont $(-0.015,0.007)$} \\
\addlinespace[3pt]
\midrule
\addlinespace[4pt]
\multicolumn{9}{@{}l}{\textbf{Independent test}} \\
\addlinespace[2pt]
\quad Duke DReAMS-2 & 103 & 5 & $\phantom{-}0.721$ & $-0.045$ & $-0.023$ & $-0.014$ & $-0.008$ & --- \\*
 &  &  & {\fontsize{8}{9}\selectfont $(0.651,0.789)$} & {\fontsize{8}{9}\selectfont $(-0.095,\phantom{-}0.006)$} & {\fontsize{8}{9}\selectfont $(-0.063,\phantom{-}0.017)$} & {\fontsize{8}{9}\selectfont $(-0.048,\phantom{-}0.016)$} & {\fontsize{8}{9}\selectfont $(-0.033,0.013)$} &  \\
\addlinespace[3pt]
\quad Heart Rate Cohort & 104 & 5 & $\phantom{-}0.775$ & $-0.022$ & $-0.008$ & $-0.002$ & $+0.002$ & --- \\*
 &  &  & {\fontsize{8}{9}\selectfont $(0.703,0.838)$} & {\fontsize{8}{9}\selectfont $(-0.063,\phantom{-}0.015)$} & {\fontsize{8}{9}\selectfont $(-0.035,\phantom{-}0.018)$} & {\fontsize{8}{9}\selectfont $(-0.022,\phantom{-}0.018)$} & {\fontsize{8}{9}\selectfont $(-0.010,0.014)$} &  \\
\addlinespace[3pt]
\bottomrule
\end{tabular}
\par\smallskip
\fontsize{8.5}{10}\selectfont\raggedright
Mean AUROC and paired differences (95\% CI). AUROC: area under the receiver operating characteristic curve; CI: confidence interval; BP: blood pressure; MSPC: Multisite Smartphone PPG Cohort; PPG: photoplethysmography. Participants have at least 10 eligible measurements in MSPC and Digital Health App and 5 in the independent test; the same participants and conditions are compared across measurement counts. $n$ is the largest condition-specific participant count. $\Delta=\mathrm{AUROC}(k\ \mathrm{measurements})-\mathrm{AUROC}(\mathrm{all\ eligible\ measurements})$. MSPC averages six conditions (hypertension, diabetes, heart disease, high cholesterol, kidney disease and high BP); Digital Health App and Duke DReAMS-2 average the first five; Heart Rate Cohort averages the first four. The Online Survey Cohort was excluded because most participants had only one or two measurements. Participant bootstrap resamples reselect measurements; difference CIs are paired. Dashes indicate measurement counts not evaluated.
\end{minipage}}
\end{table}
\endgroup